\PassOptionsToPackage{normalem}{ulem}
\PassOptionsToPackage{headheight=40pt,headsep=13pt}{geometry}
\AddToHook{package/parskip/before}{\RequirePackage[subfigure]{tocloft}}
\documentclass[10pt,letterpaper]{sensenova}

\usepackage{amsmath,amsfonts,amssymb}
\usepackage{enumitem}
\usepackage{xurl}
\usepackage[toc,page,header]{appendix}
\newcommand{\mediatoken}[1]{\textcolor{black!85}{\textnormal{\small\usefont{T1}{DejaVuSansMono-TLF}{m}{n}#1}}}
\setlist[itemize]{noitemsep,leftmargin=1.5em,topsep=0em}

\renewcommand{\arraystretch}{1.12}
\newcommand{\modelicon}[1]{%
  \leavevmode\raisebox{-0.95pt}[0pt][0pt]{%
    \hbox to 7.2pt{%
      \pdfliteral{q 7.173 0 0 7.173 0 0 cm
        BI /W 64 /H 64 /CS /RGB /BPC 8 /F [/AHx /Fl]
        ID \csname modelimg@#1\endcsname> EI Q}\hss}}%
  \kern2pt\relax}

\expandafter\def\csname modelimg@nvidia\endcsname{%
78daed5a8b73536516ff4372bfb414014505764167d7c72e38ae3aaee3ea3acbea3e1c46dd991d75d971686e7273d3d2d656ea032a22028a%
e083870a452834efe4de3cdaa62f0a4ddba42d7dbfd294b6499ae67d7377cef725975a8a50406699e937994e99de7cdff9cef99ddff99d73%
11c5a5b5b496d6d25a5a4b6b69dd654b10045114c767ba8b2cbf2a30dd5f687ab0c0f4c09dfcdcaafd22d83f16f2280d39b451a6d0cb1486%
3bfab92df68f82fdb960bc8ecad7c9eee4e7f6d81ff4d0fa5cd8504b6dd3de05f6a761a55242322524087e54c61ca599a28d94c24076a614%
3aa4d0cbf37fe188dc84d9423a352f7f47431d85a6078b2c6b8b2c6b59e32a855ec65829b58dd23890ca0c1151e8e4bf10b46e1c27292129%
fd33918af64f373bfb0fffe0ceaf703cb3dfb5f97278602636118cfaa6a34363c14e8f9fe77af71f69796b07ff88d244b10ea434e388e8d0%
1db65f1004c9e18954ccebe74fb89565dc6f9506396b476a4eae71a29db59b92421c0224a6e77d3d2e447b26eb4f77149658d7b336c458a9%
7c2d751b41753dbca48849c1e8b8b5676f39ff98ca4ca96d883602d495668ae55151bd7c67dda6443276b5fd423a4900268a623419aa1f3c%
fea1fd09d606b1c8d7a25fd47e219d22470763beb39ed202d3fdac1d294d54be5ec67014c321d678efa7752f9c6ad7d40e7ce31a38f679c3%
2b7b6a9fffccf5d2e1e6d7ab3cc5cd2395d3d191743a8db7127074e0f7a410af1b385262dda071205a8f702c6eb3fd1260a28990a9fbe342%
cb03f82c4aa1a70030a6955f35bfd132727a3a3a26f1a76fa6ab80cf53f314638567344ec4704865c83b50ffd7e6e15371615614c5949094%
6e1149062add0c6391ab6e3910d772bbdba72bb73dae7120a5514eebe46a1b2ab4acaef2944ccc0e1060e19fa9782a228ae248b04365584e%
f89fd6c995fa5c5a27cfd7cbd43c52f3d4fbb6df358f5492f4c7949b015587df5c66dbc0dad0ad5ce10ad6c5343922181bfff6fc9b8c15a9%
ac14adcd559a2895051dbff8ce5464983c984a2513a9288951c6ffe12ec698a7d0c969bd5c65c930a7d244d1ba1c5a9fa3022e459fd5bd34%
1af4e2838081c9598188eff3c6bfb18e9be7250933696c4f9bcf58ca033881ebb472d6864af90d1de316e98249214e9c2f8aa23fdcd3387c%
e2849b3e7ae1ede180fb72786022dcdb3fd5e41a3c7aecc2d622f33ad646a92c14dc4b075b692c2b5d83c749e044314d3c901685936e156b%
27e97033f6937d5242b2aabd4465a1083928f472d6810e34bc1c8cfae6c53d9a0cd50d1cd9ebfab3ca90a7e6d17617da55b7007fcec603ae%
c1e3e5b6c75907a20d285f2b579a106b43673a8ad2625ac82ee23743d72e350f8f2d567e6430131d3fd0f0728113d10679be160a8dc6818e%
b66c95404b4e89a722b6decf4b2cc0e42a2ba5d0cb682355508376b93612fe24d7241f729778325aed2d672c39b411dc421ba05e1c6d791b%
3b2d0da1c8e2d6dab397e1a8c5464114c5e1607bb9fd51d68e143a397c578b5807fadebd4dc21509d0a5c93a606f0036f09e9a438c39a78c%
7be460e3ab956d4cab4f3b393b9821cc0ce78361e4bb6d63a6eddc6a152e5e0abdbcc0898e5df88f8443e90ac6ee0ad6b1b844e8f4db8bf9%
350c878d070201cf7fd5f25a26ba62a6fa582e7dca5872188e52000c28c682be6afed7a5cb75847f7ce12eb57599ca90fb55f31bbe50b794%
d759e1011aaf67babed0fc80c220237248e34455de620972695c2b45513cd5ceaa2c8b28d03b5dbf67f82c096b21dd3e723c198e4f497921%
a4533fb4e66b9c8836a26d5a1000c5fc9a369f911c2ae97f953e8f36c8340e54c4dddf7bb9e127571048fd124fb869b50dc049405ee8c81b%
09b64b4f9210745fae51e817e1ffeace32759681153aa4b651879ab610b38943f8de03dbeb91d2900bdc6e941559d60d07dd525264fb2faf%
520ffd0badcb6538aadcf19b40644cba2081d3396f196d94116c83ff1de8acb744021b396b62a6af8c7f1808e486fdef0ff768cc2be1ca80%
7c680055c6dcd15087e410af9f87d4830da118ed6f7819ff2931573f4bf6836d5ab0ed78eb56ec840411ab475ade044ed65392f187cf6f91%
a4515a04e303d1f18aba3fa8f9c5890a51142bdb698d430a01a8caeaae32c97e41487d5cf70ce846e847644a432ef13f397dbefd19f70209%
93aa118c8eef6ff80b28109c5f5053ec6877dd1f67e3d39244144531149bd853ffdcdc5a7c83621bb22fd4556059057d139c0ec2b2985b3b%
1d1d95ae503f748cb5a37c1d22d4f46387facaedc405ec0776e2a97d8d2f0c4fb77de4dc94613662bc0dedaa7d3210f1cded290211dfeeba%
677f22246007c4f0689b96faf9709024adee2a9342408cd475ed908c4ca4629fd43fcb70a4aec958f33dc301f75cb134df7efca10d48635d%
81abe115d854d43e4d52439210fe99be8f6a9e9072709b5646eb8103bf69f9f7974d5b348eeb886d425fe1f8e4fbce47b01ac4ed9e41a6b1%
ac1a0b7925a87bfc1c34507ad84acd53071a3713e3097417b41f5f0112074cc265eb40e32b84d948811345b177b2e15d7e3df10c71bbd208%
35baaaa38404a87ef0782987c5b6815a104e124f9e1f398df7a14808d476eaeb0b6f904dc803559e2260517d8e4287583baaf214133d8ff5%
73e782f6e32e5eaeb4500c479d6ad3a4d24992d404758d432734d615c0f6d9b863ad28b7f71d228c44ce9d8d4f9df594b296e5ac0d4113ad%
5d48bfe127bf73ff172b3779068136e41a3a0aeecad048ec8ba657e0012d34e36a1e693bcbc9d7c7663c0cd6cf0a802ba950907db4112a42%
29f750eb982ee3767c857872f6541bcb7094d298459716dc5eccaff5f839ec96a424d109447d339d071b5f55f3689e97a40a2e8ae24cf4f2%
ceda4d2a2b4011079ddacedd3b146895ae30139bdce37a1ea200c2189a82434d5b42b18989d91e8d2d0f3c89e76fd0b0db20461ad37dd59d%
ef85e3932452421a2c19986ea9a8790ad32929641441d72775cff9c3bd52d2cd15f6e98c58129b874f6550a49dafff494c07a6ce175857d1%
c42d5ae8a776d63e118cfa25328f24025f34fca3c0899446b8859a478596fbbebf987fa8f9b522f35ac6708fdab8a2c4bafe60e33f1d7d5f%
06a3e3a47f2496471281331dc52a730ec8152d225a4b6986a2ff635b412215bdda7842d1928cacee2c9f579d7fdaae038a2e8c9e85491491%
b238acfb1a5e8a24825214d2a260eadead362fc7692567386a57fda678321a4b8427a343d3919158322c096902836862c6d97ff85deb06ac%
a529227181a01ca8947f88a811215bcde7b554043fc301f7ee9a6735ce4c11bc56ff486e5a37f02dc3c14138be8084bdf52f866297090cb2%
bcd773d24d6f37af2974c92bea179e9f0869c117ead2777e58ca3d04ed3f8c80e438bf20b91873ce493743d085f74ccf1b7d10cb2389c039%
4f196b590e3aed2a0ababa7f4fa5c0bc9afeaf55168a0049a1456a1bfad0b991d07e5a4c4117868f0b45fd4dc395e73ca55e3fef0b75fac3%
3dfef0a5a140ebc531ed396fd99eda3fa90ccb08872bb4725a9793af93a971efb0cfb5b97faa696e0996602c648736b164b8a6ffeb52fe61%
4d366a37383f211e6e1939a3b1aec01327c868c64a155857723d07840c0d0a382531ffcf78592e17bc6a58a1d2e7298c507f615ac501ff03%
b5ea801b71538cf6bb367b26b88c6c133389294185e06d361170f41ddac13d4aa296afbd665373adf90fb9c2c0d4f91db6c7c8ac46a1cb81%
e2624715cea75bc77473f5c348b05da55f8ef385f0336985a0415373780a6aa14a2cbf3ee956f64d361183b3539a2b3d0eb17c7ca6bbdafb%
debbd6f5ac1db778baeb74943f3739c4db469281ef2ebea3c2350877e239647ef5816da3a9bba26faa91cc9f35b6651a27e423cc8878d244%
cb0a4cabf7ba5e3cd351e4f173914448da3695c6ddb4284866471281a6e1ca2f1afece18f3344e3c28d3de9010bdcef033cb099d13fc2ec7%
d3a0a938680061c863a63476980e1559d61d6e7edd35788cefdd67edf9d4d67bc03578d4edd30d055a6713813922399d48c5489a4b2b1c9b%
6c1dd31ebdb075bb798d9a87a4c62f41163175bff1f96d2a9d6c193dbdbbe639a5091148601acc51dba89db51b179c7fceed83e6ceae4782%
ed8efe83879a5e2b30ad663818d9652a8e6ed123941b9e9fa724dcf64e359ce9d8fe817d93cab08cb5e1f989eb9af693540a467dbd930df6%
be83475ade2ae71fa70d881468da94d14837fdd666112f2f70ae4916a684c468d07b71f46cb57747659bdaebe706a6cf0f052ff64f35f74c%
d6b58e691dfd87aa3c25879b5edfe57caac0b45a89e7722c0e1c064976dc71c7df1f1148908b64fa97192fcbe7e2be1526420c07a682b576%
70324c758c92a8bbcd6f946ee9e51d3049824c9094fa65445649e233db00a2eb72e0ffc3fb4725f40512ffdf6def4f431eda20bf2bdf5f67%
fadfce22cbbabbf1ff0f2cada5b5b496d6d25a5a4beb26d6ff00e24de40f}

\expandafter\def\csname modelimg@qwen\endcsname{%
78dacd5a7d50146518fff71670d229b4afe94b9b1ac7dbdb33408424b32433cd4f34d364ecc3f20b7572429c1c4389d2489d525209334b53%
c9541ca018bf70344b4753cb546ac0111235930e8b03efee7dead967bd3db8bdbd7d6f57bc9d676ec4dbbdf7799fcfdff37b17c0ece5f3e1%
e79672700e0741049b5d95f83e30793e345cc61b188328bcbc5efc2c2a0141029ba38df2363b6e477042520634baa2710ba44f6d3ddc9306%
36116244d64e7f9b1d3a39c1e6849ca5f2667d51667c599f29ef804d82d820e3074a97443871460db668b84893034721c6c17434b7d965bf%
483076567485106932e85534bea0abbf22229457e123adade83883e2f1dc149751e47c598a691bd6feaa0b66ab29cf65286bb740966f7441%
afa15873dad54c1dfb771fc80ad68241f9f0335852cc3694c295ab16270e197fe14a8c1ccd9aa3b30541e2960707c0c1a3966d817ee44c0d%
c4f7457d38949725d6c12771125ae9d14170e98a35e94ffa4fcce6377ea4425b985b604107a1d4db752812cb9b942e4970e2b4a92822df79%
bdd0ff254cdb8e317e60f91a9d652a84c8771b77b20e8b9ce0f4dff343980a4cc5d62f819b25fd27e5c02dd13fd681b5e8ede5a883c7a39d%
989aa1c598a2b9b7c33337587fc281c1fa33a698fa4a239cbf00750dacae819dbf80d09d36e5f329faafdd2af7dc0ed71fbba403caaa34aa%
1069f8f35918f23a744b61f1c940d2b52f7e268d663b76ab4f353743c2289eb66b5dfe3efb5a9b4a12a8fcd91ab8af3f060616c676e200c1%
0125150af402806d95ac83f5c7f891b4bb30fdf9c26c541e670dadc0b389f0c82005879017464ec728d2c7fc1646be4dc2292354ff2adfa7%
31fa05ff02e5fe7539778e9f86ce89cc2672e38148f0830363e35cbd76f1bfee81d47186e2e1f63ef04bb5ba85cfb741a7de32f8bf996293%
e08e6428db1bb2f3166e34540f29835e9cd3a6d29efa0df20ad98c8570f3644911d4d4e9c10669b80c6b0d26a3032aaa940ed86193acfefc%
122b19aec0762c44a9e3185521b289c76399b4b662716e696181e2766b775bfff5d8488e624e5154f895f56488be3775be2ddacc89074478%
e869f8e392956482d240ab61de32c45781326f995234426dc1e381b409dc2e98b3d83217f8616d9c53bb04c5396153991eecac3cc83d8fdc%
9600c74e5930932addbf16e25350873849abfe8bd03505efd15c4e9907dfe288a2189109128c98664108d1ea9973994e3727e49999aded02%
fa855f7f675cf338a1c16d95cc4c14f14da322c689e6164881dc151c2e20fd1347c1bf6e73339db16994967b6202d3aca5b4fa5517f41ccc%
97c8ff2757417184894c8facd96c749aa0ba5154a2bd1c3965fd764e602f22731e0a5985a5022eff053dd28d767f4106f33dd24312413482%
3df30a07b740369996cbcd6a92017396f2b51e5a2ebb40cf05fb8f2048e09d2cbe3fc6514be9b69367f05020122228119fd55c8eb630793e%
c7841b38d9190c215a77ecac4878004aba8c997abda0a60eeeeec7574b05091ba89128a21b76ee0d333185ad45a57bf422f3fd35dcb5d43e%
145c4d4cdf0bf4554b0b4b1e13390340cbf519036e77c8859add903092f182a2bc4fc2b433faeaa3f566193c8aa2151b4206e7fe23706f1a%
e3034522dc99ca42a114bff1eb1ad80303ccd2bf4af71cadbd44fd4544c8bcf1492e989413b29dd17fcecab78cbe8b4fd64eaeac77c39f87%
f252ace491c327e591df3c17274f8203322d5e42f9d9891af627cf3e3f8559c23d52fc6c29d75ec20cb78f67910e28feba4d14d13f4abeb5%
8675a4401d3c592372caf6995dc25f4b9bdd6d68e16bff40ef1196b1a671121cfa4923b9665b955ca28a28e8971717f1b1d682fc36852043%
bb40e924e1db14d316b54f315a252bcf32fdf71f5189fa9a3ab8eb71e0adc64210992c38f06d1669185cfcb33d5c21fdb77e67c5c1968c72%
ffbea6eaffc602ee6e9e3601c6bf093d06c2c3e9cc2fbd86c0d45ca86fd0c05af4a7cf67f66c8e3ae3b2752a4d5a7598f176ab58097e3c81%
cf365d53c5d5c45a5a59604e597e364aa64bca6081c99bfe32f740316351c8432eaf4f0fa5fbcfa623e3f67175076cdfa59e747cb1837ba0%
bbff49c418a40c5920500cb13135d02d1535e125ea05276464a9d9d4e8829ecf7190c364fce5eb4c3163fe44c6e1c8304b1fe3c49bfb8e55%
4c47ae5ff0314fdada1554dcec364b2b9117aa6b217f154ccf35c4d2cfcc8375df6093f25ba0fa1c744d61bc8452e9ee485e10e2658375c6%
1376c3f8f9ab399288228762cfaa63055e6edf7be3b09eec3f3597af08744e60c74f4334bce047f65ff2a951fda96528ac88176ef94506ac%
358619c2b252b7f0bdd0f756879f7329f2576d8aaeb75bc98cae26260dd3eb5f5433fb8d57904654bd5daccc2c1521475144c8f2b0537920%
1a5f2df6db33339b094e0d4e12c1706fec2f51f55271b0fe6e37e4ad4454d34effee4fc107c5ecbac710b0d1b9fe03d70590b8}

\expandafter\def\csname modelimg@sensenova\endcsname{%
78daed5a696c13671a4ea5ca11d5ee8ffd5d5a044b09c471c80121f17d25716c273ef0353ee28463810492100c047272ac54a9bbb45dbaad%
aa6ab515472b4a295091436da05d0885d69ef13163cff820cee53440d8dd1f4b30316bafbe710ed376911cd6ac7f587a34b23fd9a3e7799f%
f77bfdbdafa74d33bc83ed6fe0f91ab82f148d7c5fdd06fc83631353e1f0e44c782abc4434f282e6bc1113d56fa2065e24ccb4c0d6fc7b6f%
ef07fc430f1f2d997f03cf67a2fa8d54dc90fb4261a211f5b4d089fde3cfcb9feb335103e43d891709531e514f9bccf0cff04f5ffe5412b9%
843ee1bab068c89b7f9bfb4b9fc94d78f1932f9257637e8af95309630e61ccf11aa844ed6aaf218f30adf61a7309e35ac2b42661f10daf71%
2d6158075ee8f3c8452af80058cc055f595c7cfa6ee61cef96bc94f127c9abcb3cea328f71ad572ec2cc2b7df272cc40c5b5259ecd6cb7e9%
0dafac0aad5de553f2315d210e15e00a3e56bb0a2c9a567b37b3ddda0d1e431ea128c76a57fae422cc94e35533dcea528f711d21af048b4a%
115657107aa73555f137ae25b41b707a97554d770b76d84506a74280310edb744538bddda6e461156687709b5dcdf0d0bbacba629cb5df26%
13a3629593db84684b3c65dd56ed460fa70596285c35d528db02eb8ac1dd34651e7e0352053995228cd7e14b75fe93126cda8d387f975dac%
71298418abcda6cf27e81d3635c35d51e7a830dbd5740fbdd3a6cfc799076d0a2126d6b8780df6b876a800e7ec856b2468750dca6941a002%
a2ac1b88e5ed46aad52eb564acf53201f8cffceff3c7b4da2b2fc738cd08548083606ec0f90d8858ed540831669b4d4f23e89da4847a4779%
9d434577d33badfa7c82d5464ad03af90d887603700148685d9000ebc8bbe98a714113223304dfde3b91a2f8ebf308f34aaf54e1e2b4c250%
3e1ecf07fe4ea44a332f211fa777da540c0f70a1ce015ce8b241f938939450a521256cc449090490209d930002d2638536e2957b0287cef8%
53177f59255a5d8dd6485c1c0bbce8c22e44ac4974c1aa225da8a8b3abe75d884b106b9c3c208174613dce9e73c1c5dd0b438538fd88d5c0%
9a38f6d670eaf2df9843b02d70b50cad11a36c8b0d5a3fefc22ea44a0bb633b30d049cde31e74279bd435de629eb021b8479100612d42e7e%
63c25e5870a115d617e39c23de377f3f9abafaa9a2bb75c560034a65ae45093d4f4b3844bad06155311325902e1cb429ca31b19a7421612f%
544b81adfc7db0b13474e09c2f45f963cc21349b0013a808e7b62c48808184ae0409fc79099d5615d35d619e9340071270d6019b3c2ea111%
d11593695f80735a901aa94b56830a0ffadf6d4a65fd5c47684a41dc7485731264a4047d3e51d663d594e0829d76b1cea9e4630c20015f94%
b0c53e2f814ca4724cac72f11aedda390904a70591d5a09be5a3fb2e7b53583f2b307e0319b76eabae08e7b4c052f99c84b80b9a128f6007%
22819c9bcb31d6619ba10067745a352cb7a8ce51b9cdae6578185d564321ce6eb32945a854e314ee46a0120fbddbaa2fc6cb2d885c15f823%
f9fb35fa706622fc68697876fdacd239797b105d1119b7429cdb4c4aa842d9fbc1262debfa41c70a8a9a866586a05a3ac66ff7d76e0a717b%
fc90605cf2bb61c9f6614830c1ebf6994a438276bf463226338d88f6dc31b027b8477d667a48d276bfeb2fe3298dbfbc12952a5ddc2620a1%
b4874ca4b80431c6d90f1b4a468e7f383c78e11f1f3b43bd67a73fbdfde38581bb5f5eba7f1a99ec3ff5e0946bf2cab9e9cffe3675ee9ba9%
2b9f4d9f7286fa4f3d38ed085dbe70ffc2d5bb676f4e7e75faef477ff4ab9ec0fac776288224057dc4ae89200db3d8b3f39f79d02613a152%
b98bdb042f48e034c352854b21410587fdfde7a797b60127c2e02befcf4e50628e65d11b945892885ea7c46ebdf6e4e6b3eb8fae08675b60%
591529a119d1157aca7ac05ee036c3354a97aa7af4af0e7000187ff828f4f0516886c4c39f5d7f69716c66662a1c3ef93848897dfbebc8c0%
b2487f527825d24f890eac8a5cfbaffcd778550cf07b0a15e02c8bada60a2325c0ba423c2e81df0ccbf423fda71e80f8ff6b89f17f0ff01f%
5a16e9a7fc3b4944fa28b1af5f8f5c7d46ff625a43a8986e5006d7e3ec7d708d1895cad1b884d2f801a6e5ce69fbe4d236606af9c7f76f25%
26dc66d794cc1f602c7109f144c2cb8e580dccd0a58bf79f27ff53177fd0f7adf456d63a043bec8b67300b2c93a05219ca6d41c001e6a8ef%
c2e0bd74e44f05fdac42882979980872f27722da12bcac1b9c7fe6124986f25b60133df4c9cdc9f48cbf611db080d16e53f2dd555a277fa7%
7dfe304f4a90a032b9abfc40a0efd307e9c91ff4bfc51ea810671e82957cec2909a40b7229ba5939fab16b224df7ef1a3046601c9eef4704%
a4845d8b2e702cb05235da776a3a3deba79e2c414a3e46ef00c763e6a10509644bd5633514e1e596c0195bfad64f9908ad3439544c0fd915%
e2092e80c696de6d35d1435f7c792f4deb2795a8fdad57b8dd5e6176a8189e4417e21312dd269c7bd47fb13f7deba79287cd0d79ea1cf1b3%
049030df9b0b1b110373e2ccedb4cc1fb2fe4005a0ef9e9b90d4c72724d685098944ebacdc1be83ffb206deb3f54808369610798909483de%
dcae8ebb404a5056a07268247deb27993fac03f0dc9c8ae999ebcde9f3bd799b4d2d1beb3d339dbee71f729ecc4a9c169a4917e86e7a17e8%
76056d814fbeff3fe7ff6e81df98eb35d1c01f228ba011e6355e8518956a5d2aa19b75d86604bdb90df4e6f50ed1568796e161f7c0c64d63%
e707ee4e85c3633349f7dd238f40fff2eea3e1ecd8d02be181ecd92411eecf8e0dae085f6be286b6e6dfafa785ea69933fc196dcc98ad680%
cc30a2968cf2db7da64d216eb717e28d8bb7df916c1bd6578c551ebbdbd7fbcfe7c99f3fcf06b362dfbe1cedcd8a5e490a2f45af64c5065e%
8d0e7e783cf487d6f11307c64fecff192ce37fda13b25cf4bed53e76e48360fb47774eb48defbb4cbcb37be2e079ff9bc7468f1f0f1eb9eb%
7b7f3678321c7cef717238190e7e343bda1c74e77c7e8b76e9bbbc2f6e2689a1b59f0ff1fa7e58f2e0221e404d04a5c49ccba243945872c8%
7e329415bb9e73f9f68e5f05ea5678eb97fb928477eb6bc32d1b03a178ebfd0c24f6dd096f471f8204d647ec94d8374b69c0c3032f477b73%
7b6fd4adf041051e3d0d4f121e63be7f97d0fb9cf18722082576630905247b76202b7a655def8dfae57e3d6d09ffdee2266aa081ebcbf0cf%
f0cff0cff0cff0cff0cff0cff0cff0cff0cff07f71fc1f2394d875f06f60a42f296487fb5f02fcafd72ff7e9699e641f3f36527113153c76%
fe9cfc75a0ffbab52cfa1525f67552c87e3298151d58dbfbddd6e54163fe129e1ef79bf3461a79c125f30f91fc773e76fd66766065e4daeb%
91ab496145f8eaabd141d6e0f74d1b02bb84dea49fc0e7f976b0fd6d9ae1ff00204655ce}

\expandafter\def\csname modelimg@bytedance\endcsname{%
78daeddaf95313671807f055a9fd2f3ad35f3afd99809de928a0b61dadf5a8ed384a82a59de9ad96b6b49c96e22d37a580b4d6b64eb5e7e8%
54ee33501c88625502a168806ceedd244bc84148d8e3edbc9bc42621c966570971ca3b3bc030817c9eefbebbd97dde056075ac8effef6098%
8454011feb12613c6fd15d7758359e05374505bc00d0c0f7221a0e8624e1b784f1c3e1a1a99a59fd09ca5662c70a4daa324c7589300e39ac%
3a8fdbe3a73a5c8b217b80a4689aad9f59e97db3405165185a68420b0d53f97a6531a12d71e0254ebc0887b55c9e35de75d973ab47f6e50d%
d4fdf28ff4a6d1689e0f995af48a56b0c0d0673055914593af9fca674bc8d72b0bf4ca7cc35431a13de6262a1ca6ec2f8737bc75fdb93707%
520f763f9fdd26291eacb838de2dd3e3846bc58f0c174d9fc254456635c4076e7a584b01365d86a3078f0e8a249da9592da2cc1691b83de5%
60f786370752d85ab28a071b7fbfb7e0a1c00acd25274586f71ba6f2f4ca42b3fa34a61217fe9592d525ca6c49865b738ab825450c6b4916%
b7a5664bb77c78dd3cbbe03dc6e3ef9fa7a99351fd6730747ffe4080ffbf4d94d99c9cd9bae5dd4eb375e1c10921eef9fbfc79ec9c0febdf%
f7797f587f7266b348dc9ef1b6cfbf22f93b28f204a62a34a361fd45d0af7afdb37e515667c2fa8f1b670a4d91fd46d56bb9d284f5db49f2%
58743fa6da9b2b15491237ff635cf9bffa69e2faed24596a9c8ee22fc3547b3ee97b8cfd38bafbe304f6536469d4f9733631f26700a0c27d%
c073fafdf977c4dfefbd802769281798bf455d86f9fcc9079ae3e0f79b692af8f71e9abee57469dd9e900ffa58fcbb72e2e46742afede951%
a7ab11b36429d5cfde994426d00b3801d8ea02fd91ce9ff98629e8c7d19d1ff5c62dff058a1e772e34e166c97df5337726d7c8e4887c1a51%
a0497f4f2293da26fefe725cfd4a4e0ff4672ea3dffb97edb3b6a76f4fac1f1947c6a611850ab93d89c8e4eb64f224997cbd4c8e28d07aa3%
39c46f2317239d3f59bfa61c475f39b2ec7eef6c6f305b91296392dfbc562687f9b35b926c149950d7e84d11fcaa887e4c889f61f85d4e53%
ecab9b7002914f27f9cd819bd75f65e0efc7d11d8785e74f52f00699a6399a305eff39cc828caba2f82b0d42f2df71a43776bfd7e97403eb%
7cf00ca7ffab45905f8e4ca8cb75f812bff7fc19d15f81a32ff3c99f64a772fb38d854c17cfa07d334086ecc80596750fe707708f297b1fe%
c08f066e3f866e3fc4db7f4d0eb634812df520a31ea4d582ed75e0c8afe09b41308202c229387ff46c80dffb76d1fc7ae8afc4d16d1f76f3%
f55fbd03321a404615dc0b1bcbc1a62a90feb5af969df5e0839fc198ceb72378f9cfe84cbcfd18a7bf23f0feddebffed16f4a755828d15ec%
560e0b81b554808c1ab0f53cb83aca1a187efed3cb927f18ffcf234c903f604baf02e975e04f41fe537cfd84a60a5747f34bda37bfd36959%
eabf0922f9d32ae14412e257a027f9f9954584a6dac4ed5f9aff652eff3541fee31a8c97bf3886fc43fa575ed24f3738fccd72417e2d5fbf%
b63a06bf65ce1deae7cabf25c1fd32e671f16f7db7cb32173a7f2eca38f26f1d8b93bf26a6fc43fd3f0e73f8dbe2e7d770fbbdc72f13ecaf%
8fe66f1f4f94fcb7bed745d8dc21fe1f869984f0cf6a6b4d42fcdf0f71e4dfa160e2e5d7701dbf9d02fc5d13f1ca9f63fe74bc2028ffeeb0%
7ea319199b79a47e5d9d59cbe9b7f2f7f7fc13ec67bf36e20432a17ef2c1cdfbf0e8c3fbbf8a327f0e40ff8bef0bf1f74d86e40f7ffa1127%
903bf7d78ecd20e3b079b28665af93c9d70e8f260d8f0acc3fb21f2ea74a3a5efaa0dbeaf0f0f54b83fdbe9b7d1a36dcce6196fdf7d0a76e%
29d68d28900914f6af6e4f3e710336b2f85e7fc6e2df76a8c7e65ce4edbfc72cf5072f8cd2433667adc1b497ad65fd8802d1ce961a2d7cfd%
5f73f83b5f3edc6373f2ce7fe03e08ebf7366f435a317692bc697756eb4dd239fb0379ccfe88c72f5cc596b4efcae973cc2f3e2a7f48c39f%
8cdcd48bc96fd5d5879e7f9a4599cd2912162f6e4dcdeedf9d3bec9827f9fa07951cfea5b55020a877148bffa815ce9fed87ba45e2b6d4ac%
d614494bb2b83525ab6b43767fea1b7da992d65d39bd35972748f6f4ed5d1e89e2df54013655329babe1a5ddf5291e7ec1f91fb5eaea4d9a%
ed877ba1f68dbed46ce986acb6bdb9d2d2a6d1ab7dea69ad9da442776f881f9a2b186f2169b5b08bb2b98149af0323aa65f717b0fdf3468b%
6e674eef8ec33d5f34debdd2a756aae748920efe3f4ce0c294effa6d0822d32b415a8dbff3530df63480bc2be0d75b406100e443af1584f5%
17b0b117e895106f561fa76cdfce132a9ddded2183da65fe67c99676657df9cb98172e808c5ab0bb0176112fdd00a33ae0743ffa473c6ce4%
e231e34cbe61ba102e18dd2f32abbfb063254ebcd8a239659cf9cea2ffdb69f33d67c59aa9e0b4c3c502bf4aef31e706805c07e65ce1bab8%
8f62a1cf9fffe271b3bad465297160c584f68471e68259d7ef9855b9e75dfe67f9d8ee37f3106fc4b69d996579c0c6462e56e2e8798baed7%
4eccb85df314193c19181a24e4d393ab6375ac8ed8c6bfc801d6d9}

\expandafter\def\csname modelimg@baichuan\endcsname{%
78daeddad97314c71d07f03f0a6977a6bb67664592aa3cc1ab9ff290a48488f115b0b92dee43208440d24a2bada43d74dff72d216e0cc607%
f8c05759761c2440d8d8e5248ef9f52fd5bdb3bb73f48c495c7963eb577a42bb1f35bf99fe7d7b16f1f9ebf9ebfff3e2207eaedfc0cb165c%
30e182c997655d30f992094b165e2dc3fbf3e2dfc0cfc59f9f67f162194c5a7cc2e0138c8fc91a657c84f161c687640d32183070c2846bfb%
e527c90f02f9f3c957d8c57807e1195969c25384b7cb6a23bc95f024e12d3a6f9695d0c3fcb937fc700fde2a830b9613cf174d58b4f04a0c%
42fce34cd4a802cf0718f4b300ff0a76d167c4f3a610bf7837f8ee2e5c29e3cbf9c5cfe3f982c9172cbc1cc3d545afffb32c2e97c18429f0%
636a3cefa7d0c7702cef07b7bf83baf06d3e7cc2c6f3c65ff0e327c7f1ed8df6e217f08b269f3760cec04b16dc5f722c60de7f2106e3a617%
3f98c353de4f799ff48f9a7045e5cf521b9ff2e15b5c781ed7c33ae7c72ff1daef0532272facfcbcc1e70c983570d9c2d5e5e29592f37f9a%
c5c5188c9942eec4cb65cfe1792f851e8623265c0ef07b7a26a917573e279778dea0875db95fd4e1ed8db0648995cf2dfb8291c3f3590366%
4c5c0af68f9a2178de43a19be170803f4dbd0defc1c76d3caf57fab978b37facc28d4d62f1977cf83983cf48ffa285f72f2afc0b311831bd%
f8be229e7753e8623864c2259fffbb154c511bdfeac337b9f1755a60e7afa4f0d64658b4f26d535c793e6be08c01d3262e58b87ac9ebff24%
8bf331183643f0bc8b4267a83f68e50b6d53af09fc794db9f8f8efefe1e60b783926fc8e9ecfe1c5e24f1b3065e2bc85ab9715feb9180c99%
2178de29fd83065cdca7f0b753ff7d528d57f8e59b7c338437e5e22f48fc5c1e3f63f069513069c08481b316ae5df5faef65713606836611%
dfebc5f30e0a1d0c070c58f6fbbfc256024902cdb212049a0834ca8a13682028da46c7f33a9e93e55b7cfef427fef69fc4deb4e06e9b99bc%
7f2aef9f317155e59f91fedc05ebc1db7e02598afd01fe34c53682ad0493b25a0836134c106c92d5a8635c47f1bf20ff10ff6d676d1eaf95%
c1bcec9979f7ca4fc9927818633865e0ea35afffe32c4e5bd06fb87ac6b1f23c2bf656c850ec35e082cfffe46fd0b1093a36db95d90c6959%
a9cdd8be19db36896add84c94dd822cb7fe7b9b3b3e857e1f904837106a30c270d5cbbeef367704afa15cb2ef159b1b7429a628f014b0e7f%
c1f0f33fff8bf25fc0b7b68a816dce879fb4f17c9cc198f48f1bb876c3ebff28839316f41902dfa3c2cbd9005241fe5ffb829b5bf1520ce6%
cc203c977818613866e0839b0aff8405bd86bb6df2f2fc6003ed14bb0d58f4f93917efe3aca7a1e5f7dfa810fe593308cf251e86198e1ab8%
a6f28f5bd06384e0793b81368a5d2affaf5fff1b157831063366b1e7275c78e11f16b3010e1bb076cbebff30836316741b9e0b56c81d23a5%
f0771ab0e0f073b9f5fcf403dee9c73b03a2decfd77bf97a375feff48bbaddaff05fafc0e5184c9bf9abd5b0e58e7912e4de8a438c3fb8ad%
f08f5ad06508b907ef98caa09562078385bdaafba7896d0c5b65b5306c969560d8c4b091619c6103c57a8a7514cf5385ff5a851880a7cc20%
3c1f6220f7561c60a8f48f58d069b8f0be18022d04b30ce67dfe6f57c4de5a4fb08ee07959b5b2ce12ac2178866035c1d3baa8533a5629e6%
37b85a814b3198346dbc2a43c1403e86acbde3f57f90c1610b3a9817ef9ee4853fc3604ee56fd0c560704ed65959351a9ed1b05ac3ea289e%
925515c593513c1155fb17637680f267281943203f0ce3c3f714fe2113b22c3c434133c17480bf5e17f25a1ffe745494137f5ce5bf52810b%
164c188ae89dcf50204732e8a5f0c0e7bf9bc14113322c3c004282608ac1acb27f741b5ff34b78a5ff7205ce9b3066840440e8a3d8479f76%
53fef08e373fdecde080f4a71c0ddfeac850cd629e842682ed2affe315319bd53e03fe982c857f0bce59c23fea0b8085f4da4bb1974237c5%
8777bdfe3b19ec3721cdec0bd68f97f33034126c6330a3f29fd3bdf85301f8a31185ffd2169cb560d4e0c32c284309b9cc80a0f4f799d0ce%
c20320c409b6329856f96bf5bc5c732dbb137f348a4722a2fcfe8b5b70c682112324000a7fb7cc208f3ef4fadfcf60aff4ab8e6bec18d2a0%
8b493e4951e93f2bfd9e9e51e20fabfccb5bc4003c6c78f1bdcef44a51644083af7fe400e4fd3d26b431fbdc202043413dc1168a532a7f8d%
ae68780ffeb0ac4301fe290b868c20bc4caf1445063470fd6385bfdb845616726e80f53aafd3b199e2a4ca7f467b56fc4195ffc21631000f%
1a2101103a287612e83060fd9ed7ff5e460c66491a82c73a8d9fd73111e0afd67e017f288f3fa0f22f6d1103f08051ecf91e777aeda49025%
2832a089eb9ffafc693198256900de8edec2df4471c2e75f5f11976da1e78ffb7ade89af0cf08f9bd0cf94e706767acd10cc12c898f8d8e7%
7f378d1d06345317bec17d6e704ee3e7746c0cf09fd25c3b94b26d72f83755fec57271b2dac702036086409aa0c8b026ac7fa6f0670d4850%
173e77d694c763adc66b758c531c57f9ab3457cf1c8d14dbe6a0acca3c5ee95f281727ab7dac18bd3bbd310452044586b5f0f117c58f7e9a%
f767a43f188f67357e561763f098ca7f522bee504782f1fb23b8af54ed1f31a187850440682798a290b2b8dfff4e1ad306345117febc0b8f%
351aafd1c50caff49fd0bc37f942cf1c70e3f7aafcf3e5e264b587f9dba690a1a02de78fe1b75f7afdb7d39832a091166e357e3c9ed1f819%
5d4cf8a37bd4fe5cdb1c0ec297da78a57f4efabb59480014fe76fab43dc0df6e409c16f1e7dcf81a311bf0ea60fff1707ca488dfa3f2cf96%
8b01be8bb9daa6f04021975e5b09b651688bc1b72b4abfe8ed5ccffbf162b689f2d31a9e2338a2f21f8b7adba6d287df236b77807fd0804e%
1684e7f27c529c52b695e193afbdfeb7d322b7d61365dbe4f0783aca4f49ffb0cfff6845344fc805ebc4ef52f967cac5001f1a00a159c724%
81d6183ef946e14f52d11b2119aa2acaab34116995fe235181f7f44ca1e70bf25da5b853e59f2ec73e03b2be87688e491e123ab6104896e1%
f73effadb418cc44eed64262083fa9893c3ea4f21f8eba76a8dcb27bf03b65bd11e0ef6590a14178915e133a3613486ec4277f57f89ba9e8%
0dffca3b62083f21fd832affa16811ff6628fe75957f4afad334300026746892fe968df8c37df9c93e7f2d71e0a3fe0c25fcd501fe83d167%
5af9d74b704789dadfc320458b3def790298d0a151c7048196dff0ef578b4f6d72fe9b693158d692f000c88f07fb0f448b3dbfd7d7f36f38%
f0db55fec972ec66d04e431e1c435cc72602cdbfc51fd614fe462aae4d27beca7b6ec08f69e20c6a60b7d7ff70052ba3de9bbcf38275e2ff%
aaf0e3e416ec92fea027808d3a34e8d848b8f03ff0fadf92fe1a128897b3013f1a150768fdaaf5af54e19d3d5fc0abfc30fe67ec64d0468b%
f8840b2fd277bd8e71c293bfc31f1f29fc71260efa82d2abdc9ef891a838fdf3fb1faed8d76c0ebf2b18ff9a2ccf33f7c79f43ba4cecad2d%
610f8e85bf85e2f8f622bee0bf91169b57b5ae386b724c65fc70144fead8a7f2ef8bd83b94ab67dc6df35a09be5a82af94781e7ec1956322%
7d17d29f07df901b29e5601027f8b5e3e14bd19f12fed37a081e0f45f8a1289ed0b137c0bfdb87dfa1c217fcf277e1d13d48c7c460108cc7%
7a4d44ef04c5a16dc5437b8fbf8e88def6e223c50c7530c20f46f178807faff4ef7c06fccb25ae6fcb5c3a2ca2770b09c1db23599ce0e717%
5d8b5ff05f4f89cdb74ab7a3f7311f5e0e36fc40148fe9d8a3f2ef8978577ebb1bffaa94bf5c822f6d705cf8f7449e4aead0ecfd8e8a1d43%
24decedd031576dbfbd7ff7a4a6cbe2775c7dd26e23f3710fea33a76abfcbb23ae9e0fc16f2bfa61f9807820d24cfc674dee0c25ee3cf8c9%
8277f10bfe6b29b1799dd0f3e9d57de8919fca7865148fe8d8edbbff3f58c15d91c0957fc58d7f7143feb73ec07613e5601386af959dd3f3%
479bea5c7ca7ff2c11bd1d9aa1f8fe281ed6b04be5df1951dc6a0af89724fe45597fd96077fee27e71e891208a2fd83863c8590de3947f34%
a558fc82ff6a4a6c5ec774efb9813b86f0fd113ca461a7caff867b870ac16f95fdb376075b59d041992b43d513ecfc03fefc2fc5e23bfd67%
081ed5c23314df17c18301fed74b03577e9b1b2ffdb0b8579c783411e54199dd36b5f2c4234ef1eea87af19dfe6a5df8430320df1bc10301%
fe1da5c5edf515377e9b9417f05b37c0fd777992ca070af6c9b6175f88517504d32fe04f3faa17bfe0bf92129bd711cd7b50e63e37e07b22%
58a96187cabfbd3410ffa20b2f6a6687788ed34814df0e72446ffbb8e6766fe0e23bfda774716d06e3717729df1dc13735cc06f89d3b54e1%
56e3c7e7fafff9ebf9eb7f7dfd079b9532c9}

\expandafter\def\csname modelimg@gemma\endcsname{%
78daed5af96f1bc715fe9f0a5b76d1fe5420288aa24d1d244d8ba04183246881040950046983162d92b6495bd44e1a3951e458b60e1fb21d%
5bf769ebb0448ae221f112c5fba67893a24451124572bee2ed0cb9242551d6953a45160f8be5eeeceef766def1bdb7044e65638cf6912449%
e5e73768fb16ffb7f8fffff03f398c23e37faa347ddae67fa7c8b60b07c02e497b813f4582aa338d152914502c9e8aaaa512ed0369e803d2%
cf3ad8fb008ba649f650739fb704e348afeff1fc93c2ef4d328d4ffac9e4f3d5efca6d239661fe385c2bcc1381de49e28dc01b61a104926b%
6c2bbfc7632bebe28f21759af83d49ccfbc4f3c954ca5691dd862302ad1b7a2f9c61b299d43ab6f2f04749b6f358cd22b64ac7ce201c41d2%
852bc2edaab2768118526b5f07fe62499c49e530ef86d2c9dc319afcbaad62ffd5db769e9cda168033c4b29b026da932ffa78c5fe9116736%
7798d28d491bc2997a17a6a591c687120827c5edd5f3ccb74c16363f3c61ec9463c209e22f956aa458a493ce3866dcd241020f8c70c4647f%
2c49e65482908284c01a2481f4b372a94e91f82acc1e24d7047e7e50843cbe7442ea0070c499ca87e518c6add829368a87fcbcc28a39fbc1%
c38a25b842a4c84af264fc77bbc0cc5198223047d952945962cc12a53957fbf1c1437468e15f852f4d673c49e64d325f92f95324c1344928%
cd56d288afe3ee3c1ea891929c37b1c6926b2cb54b92198a99992c0c4e4c1bc8de32592433a81a43039e302ff009d9c863d481411b46ec74%
30ee2499f3e1bd51bcd48d590f79f18c1b2a1f1d687cd0fab1e0a7d46008c22489350cb50bad53b83a098397f962f044e18b8a885427be08%
eda32968ad4285ba01c118a5b623e7716e3cda20be54a3db80816596cbb303ad42e5625f3c46db2c8c7e76e0abf9d55002061762e99ad470%
448367428ad2731657d06d843d8e192f42195cd7d21a8940ca6a847bee76015fcea2791aadb3e856d1ec511028c901bf4e385a7f94328523%
88448655678723d3277ee3da36fe33474e614f9039f1f8d3a1a3b4b57ba2f82d8b017caac22d0d6e6b48595bb8116d90f36f14e92c8a2566%
f6207f0c83a9b39c9b4628fd74608e60cc212eb953a4c246ad0afc6d9b79d6fc18179570c6e088e2aa16b7d522c8b3c6f863e4b9449c5214%
918ecb81a5bd278dcf35e2cc520c230e11cff754811bdbd832feae40db1ca12a16714bcdda7450bbe5010df0f3fc45b9c38ff5dc094c7ec7%
020552be996318b68b4b8562bd21f108e74ae09d3ebc3b007742dce54be2e223344f229c66fb2dc16efcc935e63cc612f007c6d6f1c53cab%
104e730c8376997ff2bd3b854e9d70e7b54dbc3f86df4fa2df2c06f0e73c5a46ab169d2ac1914aec00fcfca7d58fcdada3c71fb2041ba65c%
b2c1186318b0c9535d19e64ca06b8154f878066f4de0dfd36ca7580e20a2f0c10d0dbba2438f1e8522dbad421d7ebef4e1a4a04f47f0627e%
479b0ab1ac8cd31841bfb5067f45b5e528dee8c1affbf1ce1012d91a0ec00fd21b6899a1551830885baa51ed39ff5b79a2a947369ed406ba%
b4657a56da033f7981747e75137f9dc08b3df84d2ff3a6b0dff44656d13cc55a35b8af65dc902a3c7cb7fd8b28172e570a87f7dca5300697%
642e4af8c3185816f839db242b8de1d507b83080d7fbe049ed6dde1500910c5aa6d1aa43a712e1d5722954beea8b0afe592a6b148853463b%
2ca3e3681f2d43548b65fce630fa2cb2cd6c1529b63fd3851fdec75b033596d6c026339b68579221b53cc6bc53f058519f46eaf1c7335849%
3472813a9e5fcdf67b1745de2c1445363486d980847fab80211b7e760be7bbf1bd0e3453763e007cb521ed14f1d0824fa7716d015d0a7a8b%
482811c425e65099b1d5755a94c3ba30bff79e062ba91afb3787c9a3ef19f16c3bceb6e3cc0dfcf22ed3ad94f9d293ad71656efd297428d0%
a643bb0e3714b00489a9266aebafec26b940836dde22c9325456496c244a2b746efca30fc37aaaca150edcd1e283213cff25ce5c44d36738%
db82176f62da2be6adc40ee75f1583a7ca258a9b4aa279d795689bc4572a7abb2d48b54c542af9f54e2456a9648ea6f6907afc5619ff3ffb%
316210f8bb35f8733ffb690b9a2ee25c33ce36e3e55b98f79769c3212962057fa9044f029d73b83c8d2bb3542f742b316361b690c01f881d%
80bf81fddc9fafb79fa515b4cea053831fb5b0f35771ee1a5eee66fa9572447a62fbe16ee24de18bc7ec9212cdf3f86c8269dd9877219aa9%
b59f1cdc2b87a8d3abfdb75f037ba8d67f8318348a864faf0917aee17c3bceb5e2d20c79f493f82f1f902fa0c7803f8de243053e99a0c28d%
bbbf25243852c57f53ebd4a0381a739b3443e7aa899fa6201b34088d249e8c1605bedf8aa60ebc720f91b50354e0971239fceb11fe3085f7%
4630ba2490735e6a0e62255de3e3e402f123c61f4b00a38bf5f8870c0249a1583eb982e73b71ae033fee843db1af0afca42f4d04e3ed4778%
7fb49cec24f0fc0e5310a1b4dc2f22361b45f2f0f94bf08775dc9ea98d9f0136a49715acb0e8d51cde7cc09adaf14c3bb3c5eb0992cc5493%
f86d2f7ba50f971e23bb55c31f04bf0a2098ae416b0ad02a1f963f5454e87c844446065c87bfcea4df1da455f8491715c8d56304995cc36b%
3df8450fd1bc78b65e47fe10bd1f8154551b649bc2e0718a970903144bb2c19b036c78718f9a975b6fbe84b77bd1d489571fb0ed9d9ab6ff%
7601bf1bc673fdf8708a56a16b01eb5bb53a4ac316fc94d42a0f7445a9023d227f66a2b9d73ec6e4f9f7ef8dbf7266358717bac89d3f51ca%
4d0c0097d5c4915eef453a27576db99d2a539486e97cf055314085830aa223184f35a43b5358f695eb473f1b5ed8b739236c204409ee3b97%
a12b577fea20bedb861fb46329caea6ae78a0afc791a1fbcc9722f3dc554ee63f51259b9277c7db48cdfc786758d9a4bdccc5a9438771daf%
dda7452c14f1722f3bdf8db60599b8f261ee2415d75c056e30ea2afc135651071dbf84ffea31d412ed377931d2103f5739bbc59eef44d335%
28bd987013cd7be15e398cec2a3c3bb4a2fca7969d0f2e297c2d4730eb3a81462e7fdd7a0e9ff7500fcd1ac088e680e61e07d663c2f9ab78%
f52e7e751767da45d55cda27a8520743d26ed64d4961a7801e2372f963f5afeab884d185ee0909bf5a7c28dc9378504690f269368f67db70%
f632ce7c8ee7baa8d2e1c9a2c8cab55b55b3d191c0350d5d9df352d765d40a7b9cd535278f6f453a1b3eb98769fdc1cd55febaab73ace953%
9cb98cae05d68057082f4b535b78d643ad98a5e8d1fbb77cbd725b98d4614c8df1b28ccd4361c41b97f0fe7522db231a0c6b30aac3c80246%
164986f592183064a40ec3b805571444b6cf5cc455151bb3a1df82fe652afffbad644e4352737e446ace8fd8a0f2e38e112fddc6070f99c6%
4f2dfa39a939af96faf3faa0e0874f684ef91d66f561c90d8b877131bbe9d3a1c284372fe1d21d785660a772892292d92f4940882948620c%
c21ec3852bf8f93538e214548d6166e012614649cc51126304ce2499fd1535fe380a758078b5230e5782b913cc93649e2425b59de37dd716%
8ccec3a616b0e8c09d09f903680313facb20fe36dc88948a3ecf0e35e7f5619a764e9f4aa513889cbb2b028b07a32a2911b829222dd865b4%
4447993c9ed70bdd1a12ce8ee4a7496e5bd1481d44b30a66c9e6c71dd40723cf2dd603389144b0ec2547e0dbc626eb9d2576e108d538a388%
4292be3376cc3a44c2e2e7abd7c11a478b9a759b44f004f0d0491f074f64fef7c33fae96f1005460de9b669de398b3d6b4cef855a593a40e%
4f6a83e2fc1535ebd4b3e05a4d1f6fcc01cbd7829fd717952a23b58e2923ba2670731ac35a689db085905cc7c0220617a900a1cf795ef49b%
d0aec6f5793cb423b151febf4ad5f7a351077d62383dfc160fe3f653cdedabdf95dec0928f4d99d0a7617d5a7cd48b8ffaa80fd6b3c02696%
610ab174aeb690afe5cf43f6d3c56ff361622ffec3cd9eed1aaf7290d48d6755df05eac68f3a4fcb7e2a7921b7750065ad8e570a2b49753c%
691cc47379fa4a88a76013fe6b2539bdf93c02bb60a7899f3d35ff947b3ae7ffb0f8e72c24dfe2ff9fe15f22f9e6e29f5f223955fcff05e1%
7a3f82}

\expandafter\def\csname modelimg@stepfun\endcsname{%
78dadd9aef5354d719c7e7dc7b6d3613479accd8179dbee83ba67dd7be49a7ff4167dacdfbbeea0ca0c1f81b0c082cb0ecb2b03ff98d2008%
2ca8685034b5f45d26695488636a8cda400493fec8b49d16341a6240e07c3bcfb37bd91ff79e855d49d976e7333b2edcd5cf79ce73ce79ee%
7305f2fa2581955562694502b8300d11846845708a7efbcd33fcafbc56491f97662002e4df72833eafac2a474dc86d8e3c809979b8de87f7%
9a745f958129fcfa3244334dc12f4665780aee3fc83c0ff8f82c441ff40e29da4144207c105e9e851688b0cd17d78047cb5858c6d3d5edf7%
bf721fc28f5d61bc14c4ce205e68866824bed3889d4d78c9976abe46ef7f5d44e115bc784e063f49fc3ddbf55a5cc6dc437cf608b30bf8d7%
227a3e8468a2fca97a078f9ee2febc8dffe75f61d74588dfa3e6e374ffb5b5ff36326dfd4e73fc43884cdaacdf75ff97c7a4b88cda8fb63f%
feeb6bf919bb8d4f73f20711ba4e1f9757ecfd0bce435c862bd57f8d53ebb3c7f87c937cb9691ea97988070b98ff3a3e11f1f807119e4486%
f8179c83b804d7adb87fecbb0f97f1835118837871503a06409c82a39fe983e324d30b470f73028e6ea60b8e4ea6038e76a68d6985a38589%
c011664270044d0270f8899d01da304b27e2866fcf40d4d316d492217f9ea060d4c67fe11bec3e0b118538c5f4337d1027217a991ee60444%
374417d309d1c1b443b431adbcefb5f04e1866427ca406794bf433cdbc489bc8d3f0d135c557e2864f9670ef9fb8f30f9a11584ea814ff71%
1bffef9d9662005a9af309d3b9db74ee349ddb4de756d339623a874ce780e9dc1c77261a39cfbdd8d1481794b0ffeada06cb24e17f16e222%
5c7fb4c47f046280e5d3fcbb2d31dfa4bc3f93bcf0c0f0d065c5bf8dfb4b730fb4ad0d12fe67202ed8f90f73e658b32587c82b1226763cc5%
e4e3fe7e14bf9d65fc4f438cc1f5a1c53fca39df939a365b94ea09f3987c036134d03559fb8f40bca5f0efdba284cf1876927713869b2e28%
ba94bdff793bff21f6efdebac8fb2cf20da67c3d41febeecfd8721cec175d3e23fc82bd71af92d499bd4c8937f1d0cdeed8bc6b3f48f428c%
2afc7b730d7b6083ad262df2a20ea216461d5d939dff63140c419cb5f83fc5ee015eb9aa843773de88c008332118412600c3cf34c368627c%
301a192fe3a1a54ab829e6441d8c5a38ea6950255be57f8afd3b322ed856cbea4e9ea6e42b3779fe86f09bcb59fa0f429c81eb86257ffad9%
4a61ae45e8873f89626c064377317c0fc3774dee24f1712ab793f8c8e4569c915be8bf89c93fdb540b1bf89fb6f83f35fd15fba41e96a20b%
af8d6f5bd59df03f053162e7dfc729d166bfc9eb21293af1ab8b74f1d28a8cf53db6840d3327ddbf1f6218ae0f2cfe27399f5bed4f28f2ef%
80f3621ec4bf8fea641bff5e4e7ec5d9aa07a94b90d7fe3d6613c3ae30d00352b4c179210ffc4f420cc23595d13f79f7e3e349f74bd10ae7%
581efb9fe0951bb62fe3f566295af2c0ff4b14f4d07d8a6bd2e2dfcdc9afa8e1f526f67f6bfbfdbfdb2b453f6aadf1efe295ab2869c83f92%
07fe8fb1ab87f2a766d2ce3fa23cee759f146138cf6fb3ff5f1ee38703b4127dd6f3ab93335f514cea8d5284e03c67e32f259d41df06b68d%
d3bf7f85bf3d914f96525ad9e4dfc1fe8a1a9efc83f6fedbdebe4bf887ccb05bca78dd2b4500ced114ff58d135bf8877e6f0ee0366cec26c%
9cf7e624316bc7fd74defd14d76637f5fc22e1dfce99df647ff7a47ba4f0c37936c53ff687894fe9c6447341d440549b1c37a9303906510e%
51c61c8538c21c8638c41c8438c0ec877883de5f2993d9c5bf8d335f71f7a437d8f9738a4eccd0cd945e2de3c2954c05c49bccbaf6b1a48f%
e5e6288e9aa3386c8ee2200fe1005ecec1dfafbce9d6dd5234abfd5da67fa519ed982adb1ac7685cd513b8fd05de9b95571fe0ea5c12b3e6%
7b12efdfc7d4836cfcbfc6ee564e7b6ba386efb8f57a299ae03ca3f4d714f2a20c46394415466e22c35339d59eb92131997f2f62770bfb7b%
eddb05e4ef53f84f53e66bc9f2a979629491ff20578c4bcfe4f3ec9f99e21fe1e4f7d8f73af43a291ae13cadf0af36fd53231f4b72e328e5%
4ff446d6f19f59a0679499999ec7dc026e7c81574214e144a3c3348ff53af45a29bc708e28fcaba0552897a77184522b07ff44199f43a3c6%
9d68d490bf6b237fabbcb943927f454efe1bf6c736d165225cecef817338a5d711f7ff84d243536f8cc6619a9a5cfc43cfd51f8b990b3e98%
f41a291ad4fe95d0d467937188a626fa41f6fed97626adf235f15395b677379c51857f05fb2bce23f22fcfc9ff3923bf5e0f5441af92a21e%
ce2185ff9bd0ca9425817190e6253a95bd7f560d6145e44515fb1f97a24ee1ff274a0fcdb612e07ac63840f392a3bf6de4ed76f8b8bc2b3d%
f2b1aa86fc6be11c54fbab8b31637faefe39a74d52e463558d5e99d1bf1c9aaa928cf91fc9c9dfd63ccbc8c7aa1abd420a179c030aff3268%
c93993242ff6c1d84753139dccda5ff3416b64bc8c075a03e38656cfd441ab655cd06a986a6855cc712a09880a3a9b7654d0a05eb3f5bf47%
e9a11d4a247c5c7e1f53cafe8772f1cfe1998ecd5c5499fb4f1d7ea9f23f024d212f5e87514a43cbc1bfb09be9623a990e14b6336d4c2bd3%
c244501866424c108501c64ffc3880efd7cbd23185ff6168a939133327f6c2789d869683fff2ca1693f6afa7f827cba7f9ef65ffeb59fb7f%
ebff0d2ce67f97d29bfc2de6620f41fefb73f19772ebb1f73f08ed0d7b795102630fcd4b5ec7ff0034ab7c09530ca3848696d7fefba1959a%
e6ebf2c54c118c621a5af41afbafe49fff1df64f932f89cb937f110d2daffdf7614729f4bd92d823f512a658ea45c40b2534a8e17cf5ffdd%
9d8df69f3d344143d7f22eff633dedebb3f8a9173ff3e1d546bcea653c4c03e3c6cf3df2479598b8bda9e7ecff4fafff00ff767c3c}

\expandafter\def\csname modelimg@kimi\endcsname{%
78daed9a5f485b571cc76fcc1f6d351a6bd11b95aadb5af565c45ad88be828f8e283c85e2a28110441aa43eaa87f90b636b1ddfc9b31f622%
ed60c36d588ab399c122c468946a1b9c581f06d20e14855137aa5b896812ef6f8bbff6f42e9a9b93e4de98417f5c02c9bd39e7737ee77b7e%
bff3e702bc33a96c7fdffbf9fc4f687800ba2f21bd0b326fc3475f83d10a2f9dde5b5cd4c3db7f83737d1cdb07ec6d4833425a1768bf006d%
3f940cc2eacbe88547c7ae6fc1875f716c376474419ae180df08acd1fb55db0f9f7c0f6e4f94f27b0e1ad03909dabe0378a3ef95de05da5e%
f8f9d7a874fe01bc6b1f3e1ee4d8cfbd0e3fccaf3572da1e683447af78feda85b3bd5cdaadb7caf1e1677ba0fcbbe8e5dfda81f7ba4198bf%
f2c7ff2b3feabf7f16f6fd1bc771e2499adba7304a7ed608ec2df8a00f9eff1199481e9c2b08ffd91e2eed205aa6f32ed6e0cd056c2f7ce3%
f03eb6b6b6e670381617177ff9af2d2c2cbc7af50a5d175624f47863f4fafafa91b5f0ab5b5e5e76b95c7cfef74da01df0ea44dbf7f6627b%
e05c0ff7c3e2eb1c575050c0304c6c6cac92677171710cc3984c2602109ab9dd6e0078f2e4494646864c2653a9544a3f161b1bcb308cdd6e%
27357af6a17b0aea7f824f1f40e39beb330b7cbb00bffffd36419f3973866118994cc6f04ca150300c73fdfaf570f811dee170b02c7bb80a%
bec5c4c4300c73e9d2a5bdbd3dca1ef770afd3447676369620e39952a9fcb7c69b376f86cc8ff08f1f3f4e4d4d6518462e97cbfc18faaaba%
ba1affc287777b7c2fd7c1e79b81eeb5acac2c7ffeefecec0c8ddf071edd7ba461455555556eb71b6354b07589ce8ff0737373a74f9f1680%
279ed7ebf51e8f273478d1f911fed1a347082f97cb853d5f5353130ebcb8fc083f3b3b7bead4291acfd7d6d6fa64ae63e4c7d03d3333230c%
4f0aafadad2549399cfc220a3fc24f4f4f272727d3c0d7d5d5615e0e135e147e94cdf4f4b446a389307cf8fc083f393999949444035f5f5f%
1fc28c48227e84b75aad898989c7021f0e3fc24f4c4ca8d56a1af8868606d1e143e627f0090909c7081f1a3fc28f8f8f0bc39338dfd4d424%
117c08fc94f0a41049e183e547788bc5121f1f2fec799c393437374b0a1f143fc28f8d8d9d3c79324ae0e9f911de6c369f38718206bea5a5%
05ff2b293c257fb0f057af5e8d0c3c0dffeeee2e008c8c8ce0a238207c5b5b5bc4e0fdf123c98d1b37f0999191115c5f0b441bbcd5dada1a%
497861ff23fff0f0b04aa5a25980b7b7b747185ed8ff757575f7efdfc7b5bc003c3e5c565606007b7b7ba2cc2ac3e427600a8502770918ff%
867759961d1f1f47ff47b20902fc645f850964f88c5c2e6f6f6fc73d9c7076bd44e4a7b79898181c354545452b2b2b11eb08b1f8f92154a3%
d10c0d0d61f295ba2344e427a306c3514d4dcdf6f636e6ee08cf7f849d8c839aa623f2f3f3e7e6e624d55250fc2416c96432815cc68fab2a%
95aabbbb1be1a5d0123d3f02a7a4a4747474e0ae2feeca0aff8564878d8d0d29b21b253fc2abd5ea870f1f02c0eaea6a6969295fedc27ac3%
0461369bb1092276040d3f819f9898c0248bb1c56030a07b9150584b58c5952b57767676441cd401f9113e3131d16ab5928500098c369b2d%
272787464b64505fb870617979198b9268ff4d189e1c29e2d7cdcdcd8a8a0a4a2d6113d46af5e0e02029249c8e10e047188d4663b3d97ce0%
f9c77358bbc964c205028d96b0e4cacacacdcd4dec4db7db8d4505db167ffcf88b46a3999a9af2074f8e47514bf3f3f3797979d8044a2d65%
6666debd7b1747049207aba823f9f16b727232ff4050f8781a9fd9dadad2ebf5d877011304991ce6e6e61a0c86a5a525a7d329e2fc1f97b1%
029e3fac25f4de9d3b77707728a096f8cd542a95d9d9d9d7ae5d0bead039e0fa2ba8584d06f5d3a74f0b0b0b6906354973e8b4828282c307%
9111e3e7ef14399dcecb972f534e3648a71716161e3b3f5f4bf7eedd2367793459321afcefa3a567cf9e15171707d452b4f1f3dfdf70b95c%
6d6d6d1870fc1daa46273f3f41582c96f4f474ec88c3ad885a7ebe96363636aaaaaac822823f2842e3c799bcd4fc3e930dabd55a5252c227%
572814b8d174fefcf9a0f88f7c7f063b175389b88b26a2258fc763b7dbf57a3dbee34162ac4ea70b8a5fa7d31dded844fe81810189167dfc%
e5f08b172f4647471b1b1b2f5ebcc8b26c797939911cbcb3a8b77f00601889a2}

\expandafter\def\csname modelimg@xiaomi\endcsname{%
78dad59a6b6c5445148067b7db22185a5f48a27fa028849228823fc484a888bc240611a5c02f893fba7bf7d95a3081020514545e7d49a12d%
0a98a8202001345079095850a1b49577e107ad40798902d6d2bd73f4ccccddbb7bbb7bf7eedd6a773713427767eefde6cc3933e79c390006%
3ed40fb25ffdebdedf70f5029cdc057b4b61f30cba661a148d840f8640413f98d11b7c19d4d51da434906c60b760936c20a5e197be0cec50%
d00f3b178d84aaa9b0291f1f7272175c3b0f6dadea1b653fbe34fe8fec075916d8379ae0f03a5a350de60fa2eeeee024e026e023e065ff71%
11fc4622e060cddea1f1ef25d6cdc58678d97037ffa61b1466e1c36b3e831b1703a20a965b8c1f65acec87133ba17c22f8d2c143c063c1b7%
23a1953a52c06103870dff63b7b2c6046e27111affd51a66ac834dca63c157787bc2ca09f0eb772a00d018c52e0bb19fde031f0e134f9608%
be0bb5c2aa0b69aeb179496c3a9222a5c5cfc1e9dd213c06750600eefe0eebdf01a705d7978babf39923ce85dad9a270d55a3b1d61026046%
e09b1ba07020780995b862902e6a5604f01184696e883e05fe6be38f30b317cedd61eb3af260c3b721cccc5e08a63305ae60178fc38c47c0%
45d80a92046908e32208d654a7a2866c36ccc06f5f870559e04e2c78750a6e82787f5e578135c25ff7362a5b82a84d5845f211583f5dbb04%
5ca3eab6a1b177a5b51ab26884acdfae62f385906558328c6f9589ceef26f0f130814d9543b6764b32c0074da16e6b887bb3f235f0b0e335%
e1f911d24360d504d50a5ace81af2773692cc9207f0ba2e6a6c3d54661bf072a50f8f69464800f5a82435582bf2a3b599427847fcd54846f%
6b45efc2a56fbc16ea4831d1829ceae8481dc6ea9ab08bc0fc2c8ca45ace813355f16023f447873696e6561a0f6ab865396c7a2272777842%
14679b80330d4da07e87aef0d158a8ef01281e03c5a38db6a25760c5cbb064382c1a0ab3fab27092455b2e12de0fcfb1d08f9e87d2717c38%
2d190b4b861b5a82866f616fb18ef20b4d2b7f3dbcd764c41b6fbd03b72ed133fb60fb7c2844e70a246b30398645790f8a985196039e189d%
f918ce3a826005d8de12d8988b9289e0f3289bed1b228ac738ce40a354eb5ff13ffded74e762ea4c517580f143dec3f466939228908527f9%
dee37afe0cf78536e641657674fef2895af9f3835bafc94298948a50dadf2ecefaeaa5ea59cfe59ffb10260742e47f233abf9740e514583e%
021d667dfde1f237a33f32626bc26a7f3b2c7e56189dc20f379b63e2473037816523e8c2c13af61b91bfed2e463a4d75e15b733d5c3903b7%
af85280ffff0e9542f158b6e965fd8effbcf4041266a608ec5283fd781fa6d385c4a0dbfed4b3670f780fcdeb8abfcf445c814d843e8f91a%
15c31c7f8e057f9dcd326652c4cd3f123f3db64947eb44b6ca49c063452bdbbf52ebaedfbe4ef31f551232e6e4cf0c3f1fd37d3a9e5b44f9%
d76e663ba192210cdb5037527199160e82f636ad22156689e3c034bf8360aed2dd3d7cbacf00bf2aff40dad011942754cf742b5c3ea53e81%
132e7d41a4384cf2e35b44a2d56e9e5fec031b7c68b3677f80c643f86f531d2666c569cb22be53d5ea58fe9cd2f1f1f2a30bd14d3f5a37c4%
ef2170b04add5bb8811cf95c5920b651d46ed1f2af9e8403a5d4b8f8f90e16373f3db05ae4d565bf50f5439f86f01fddd081ffad4ee0cfb1%
740a3f1cacd4c81f6ad686f0fffca596bf32bb73f8255b12f3a3f9a42531bfb31bb8ee8b67ffec4a7ebe7f7ad34d9f5f5dcaaf9c5fec1c4f%
4a7e89a0f333abaf19ffadcbf979e0539089feb33316ff3951e48fc73a5d38982e7b31b6f82531f895f8e525a89ccc9e63387e0cf59f4587%
031531f3574c0ee68f397e946c38bc321b367875ee2cc2c4ef1cf25838f9cbf7d40e61f9f1272a2ed683f84dc6ef5ee637ee5e115bfe84cb%
f0e8d7028fc981fb3f21f257fc1fece322220a0b917f90ff633a7fb2a7484482c6f35745a3a0f455983750ecba621f7802cac6e34fbc43d9%
7898f3a4b22db30e7307a81d8a4743c9186476a8591493f9abfaedd0725651fe58f2874ecd391e7b0729eefce1bfd82d67319330b77f344f%
439bbf0587559b00d4efe0b07648cf5ae2cadf3a09cc1b80f04a28917cf9f38a3795fb8bf224bbbfb0f34d7b95e0bf7c1a3c3d92ecfec87b%
3fa6c8789d0f002d1b1b259f9368ca53362ea448e997af92ecfef49812508bccf63d583424da2d5262c0635dd35004562fdf95233549f8d1%
fbd214d2f0337dcd149dbb8084a8dff012bc2d0d93cc670b71f3379893a9e4cd12cf6c5d04e6f6835b9754e08ec557170ec3bb19181a245a%
fd9293407e066dacd12bc16a670ee4c9ef212f9d1549264cfd988b406e4f3851ad42ea94dae22a1ca1b3fb60fd9ea3abebf71c298831bb0f%
5c38a2e2192941bc750553946e7169fb7fd74f06020737f373feb862b47e529d023390e35b61c1d3a2ec16b3fa81525bcb7f256dc9862f62%
85b874c15350fb8dc94262bc2b6443dadb305a2f1983371d81fa617b50fd706052391643f5c3d82d801aa67e185f54340a37799eca0eaac1%
3673811ed8a9ae36c2fe7274b6e7f4c79209170b34e2afdff6b03f251b0671ab27c1be4fb024a313eab783aeaaf1ea39f8f2f42fb87c0663%
b7dd2b3082ae980ccbd93d6c41a6b1fa7996745a3e0207f200bc61073a93ad77b417c7347ad9f63f16c94c44}

\expandafter\def\csname modelimg@card\endcsname{%
78daed9adb4fdb561cc7ff97129e2bed5f20c7c776f2b207caf6da75d25636a9a31be3a2160a03b593cab46a9b08a5ade8b45169553a694c%
4b35ada5b3d32440e25cc855c5019a10d48885844081c4c793ed92324848b163d7ee6afde497c8f1e75c7c7eb72fcfcbb9388ee3793ec916%
bf19499cfd88f9b4dd3f7e3d99cd6e577ed2f32501d254d64aba493c08c10c8ecd9278f0bd539e44a2a0f321486c99cc665bab0f82190868%
d04281160ac76802fadb3f0eedec94799e4748a7fca592c07f67f229890744f8978699291cf37a3cff88c3447ae61fb9faa41a3f4d60bebb%
77572a7b4cb79bffebcbb1eafcd037f9f3d3ca30f5cb7f25518bffcee4b2fef9af5c8ed7e6af33ff08097fc27148bccbb7d7c2cf715ca38e%
2679a7b4127e89bc582cff7a2fdd7f31dcd519eafe72feb8d6d31db68db2ecc286bc534236bf345de9f4f30f3ff0927890840c81f9649997%
807e0bee76fc91d16cfea599e738eef38eb0050f414061665abe010a9add56623612c96bc32fb9333f9387600e33ffe7297926bafbc0c8d5%
05adf885bbddbe8263de86f083161a82994fce06b5e4ff7d2a8363be06f1533836d7712ea425ffe262d14ace489192d2fd03690b11faf1f6%
f2cb17944b9c68882ba3da67b482f347b8db46592b1181c0055a28cc2ccf84175988d099d3cc7a6e47381cb8f2c17857781952c37f954ae5%
1be3490bf918c7e608c8c8321f667e7cbe23904a6d5580b673e9d5e9d1a55fbe48fd76291f9f168783aaae8262ff2bdc332b5b0ffe7ae670%
acdebf2fc7c2f3f9fd9e2b17fe3378e9243bd09c1c34b103a678bf899d3c57de7dce57cb4314f223841a155a4b0e717325161b3a19eb6b62%
7a9afdbd26c95243cde9a941be9a87561ebf49af2e95e49b1043ed4d6c66aa9f1d6c667a9bfd3d272463ba4f047b9ba243efece4d287c3a4%
86f037f04afcf06ef46213d3d354e11786d0d394e8376d2cb85e7cdd3ae68f7e4b46aaf1c7fb4df9f84303f05fb31c9e7f7faf2921f04feb%
9f3f76cd12a9c1bf1e536bfef7f2af57b79a050d8df9a5e45176ea77d82569c98fd00b7e9f2f777b6269ccc65e1f4bd6b5311b3bf9d37222%
5e3de1d28cbf923cf65d08e3d81c09036230e07f0563483c80995ddf7ff7e4f02ed2987f783861252310d0c7340a02a785884c4c2c1d28ee%
69c32f3d158b1620704bf5d2e306cc62e4e93ad5ea5d5bdbde1fd768c97fcf9e16a347f9390b04b3c1407eff12bce5ff3fec1fa37fbf6fc0%
f96974fff506c40f6ac46f468f9f8d9ebf183d7f347afeaeabfa89bcd6927eea5772aa5bafa57e98d97a349d7538329592a0c3b1ea76af6d%
6ceccae86a6959bfe53874eb66d242380fd76f21f0b4b57a1e3e7826a731a755fd7cccc65a8970d5fa3930d310cce2d81c4d67d553502889%
9f97eaf52f20101420ededf3d2042215542ccafa47abf5fa471468715a0877922daa240251967f65883afd3b811fc79cd1684167fcc24e60%
98f5a3fba7626fc8f57e9bb750d8554904a5b07f7dfeb3a3fad738e6b412911be38bea298814ea0752a9cd33a77d241e146400078401c229%
1af86a20baa74043bae2afac42a1b06bb7a7fb2e44ba3af724195de1aecef9e1a1d8df8fb2d2834835fd9cdafa19b585670dd22fa16afa25%
b4bfb1f5563f7614bf61f57b46d74f1a5dbf6a74fdb0d1f5dbfb57410ffaf97f0126794b70}

\expandafter\def\csname modelimg@ola\endcsname{%
78da5d98f7571be7daaeff91f3eb59eb7ce72b7b273b3b36bd17d141a0820a885e45ef1d03064c31bddaf4a62e014e9ce634278eb7e3d849%
ecb8826d30c6600346a88de67d9eb3de114ef63a5ed7d212632db89e7beef79d193decdd7cd4ffecd1e08b47c35b8fc7b61e4f6e3f997af9%
6476e7c9dcce93c5574f96769facec3e55ef3ed5beded0ef6d18f6368c7b1bc6fd0de3fea6697f738df26c7dfff9fafe8bf5fdadb5bdedb5%
bd976baf5fadedeeaebd7a6ddad933eebc31bd3c306d1f18b70e8d2f8e4ccfdf999e1d1b368f0d1bc7c62766e363b3e1d189f1a1c5f08745%
7fdf6abc67d5ff66d3fe6ad3dfb1697fb1eb7eb66bff65d7deb46b6fd8b53f3a74d71deaef1cea6f19d5d78ce61aa3fe92517fcea83f7b72%
71e3e9c0e6c6f0b38db1e79b935b9b535bcf66b79ecdbf7cb6b0f36c69e7f9cace73d5abe79adde7dadde7fad72f8caf9f1b5fbf30edbd58%
dddb5afb8bedb5bd9d7597f6eeebb5577bab3bfbab2fdfacbe7c6bda3a30fd9bb971d36cd8301b9f9a4d4f4e0c8f4e0c0f2da60756e37dab%
fe9ecdf89bcdf0ab4d77c7a6ffc5aebd6dd7df72993b743f3a34d71dbaef18edb78cf61b467d8dd15073a7faaa53fda9537365b3efc9e6e0%
c6b3e18d67639bcf2f3d7f31fd626b766b6b7e6b6b717b6b797b5bf5725bfd725bb7f3d2f0eaa591c3f4eaa569f7e51a65677df715c7eefa%
eeebf5577babaff6d776deacbd7cbbb6fd7675eb9066fefcd4dcb4796cda309b9e9a69ec8f2c868716e3038bf1bed570cf6af8cd66e43237%
fc62d7ddb66b6fd9f537edba1b76ed0f0eed7587e63b87ee5b46fb35a3bbc668bf64349f33eaab4ecda74ef515a7669d55ad3eef7bf862e8%
f1d6e893ad89a7db97375fce6cbe9c7bb6b3f07c67e9c5cef2d62bd5d62bcdf62bddf6aee1e5ae718762dad95dddd95ddb79bdb6f37a7d67%
6f6d677f6d677f7de7cd3ad53e58db3a58dd3a5c7d71b4fafcc8f4ec9d69f3d8b8716ca2819b4d8f4f4c5c5b8c7f58ff3f73fd2f76e3cf76%
dd2dbbeea65dcfb5457fdda1fdcea1f9c6a1fb9ad17cc5e8be64349f31daab4ecd27d45cbdc6aa4dacdac86af45bfd7f6c0f3ddc1e7df472%
e2f1ced4d357b31bafe63777173777979fedaa9ebfd6bcd8d36dede9b7f68c5b7bc6ed3de3f6be697b7fede5fedacb37eba7bc5ddf3e58db%
e6b4b70ed79e1fad3d3b5adb74999bff34373e3a313eb0985ce6bf9f9a1befd8f4b7ed86db760397b9fe865df723cd5cff3e73ed57b42dba%
cf19cd55a7ee13a7f68a53b7c66a56a9b95acf6ab4ac5afdb2ffdeced0fd9db107af261fee4e3f7e3dfb786ffee9dee2c6def2c69e6a735f%
b3b9af7bb66f7cfec6f8e28d89f2766debeddad6c1fa5f1caebf385c7f7ec499bf5b7bf66e75e378eda979f5e9bf05ce999bee598d2ef3bb%
36e31d4efb67bbf15f7603676ef881ae50dd770efd375c5bbe62745fd0b6e8ae3ab59f3875eb4eed9a536b62b5066aaea6e6ac7a85552fed%
5cbcf36af0b7ddd17bbb93f7f7a6ffd89f7db0bff0687fe9f19b95276fd44fdf6a9fbed56f1c18374f316d1eac3d3b5c7f76b8fe9c3aaf3f%
e3d87cb7b6794cb537cc6b4fcd6b4fcc6b8f4e4c0f2dc68716d31f16d37d6a6efadd4a03bf6b33fe42cd8d2ef39fecfa1f1d861f1c86ef69%
e0ba6f183d97b9fe0b46f79953fb29cd5cb3eed4aeb25a2335d7ea598de6d45cb3c4aa1758f5dcabdedbbb03775e8fdcdd9bf86d7feaf737%
b3f7df2c3c78bbf4f0edcaa303f5a303ede343c39343e3d343e3c6a169e37075e3686dd3254c59df7cb7be71bcfea7f6e393d547276b0f4f%
d61e5856ffb09aeed3c08dbf594d5c558cbfd8feca9c9adb0dd71dc6ef695b0cefcdb5d49cf69cb665dda95975eab8ccb53a56ab61352a56%
bdccaa1759cd02ab9e653533443db5db7de375dfbff6867ede1fbbfde6f2ddb733bfbd9dfffd60f1dec1f21f87ea3f8eb40f8e0c8f8e8c94%
77a6c7ef569fbc5b7b72bcfee478fde9f1fa13f3fa1357da66eacc69affd6159bb6f31de73695b4d776d2697f9cf76e32dbbf1a6ddf8935d%
ff0335377cef307c4bdb62b8c618be64b49f33faab8cee535a72fdba53b7ca6a8cacce404baed5b05a15abe1ccd5f3ac6696554d13cd1451%
4f12cdc46ee7b77bbdd7f7077fdc1fb9f976f2d6c1f4ed83b93b070b770f977f3b52fd7ea4b9f74e7fffd878ffd8f887d9f4e078f58179f5%
a179eda179fd21d55e7f78b2fee0649d73a6dcb3acfeeed2b69e6adfb6196ed1c08d37ed861fed0697390ddca1ffda61f88a317cc1e83f63%
74efcdb56b4eddaad35515ad96d5a859dd0aab3dad0aab9e613553acea12d14c12f518d18c12d5f05efb977b5d5feff77dfb66e8fadbb11f%
0f2fff743873eb70fee7a3c55f8e56eebcd3dc3dd6fd7aacffcd6cfcdd6cbc675ebd675ebb7fb276ff64fdfe7b6dea6c59fbddb2f6ab75f5%
5797b6d578db66fcd9761af88df7e6dfdb4fcdaf317f997fcae8df2f4f9dc9a9e3aaa2d39e06ae73558533574d11f525a29a209a31a21a21%
ea21a21e24eafebd7357f6dbafbee9fee26ddf5707c3df1c4e7c7734f5c3d1cc8d77f3378f976e1dab7e366b6e9b75bf980d774e8c774f8c%
bf9e987eb5acfe6a59ffcdb2fe2b75a6dcb5aedeb19a7eb1196fdb4cb76da65b36d3bf684f8c37ecc61fecc6eb76e3775c55be76185ce69f%
3386ab8cfe53464ff7434edb48cd753a56ab66752a1ab87681d5cd536df534abbeccd2aa8c13d528d10c13d520510f10551f515f24aa9efd%
46fd7eabe96dc7dadbee4f0efa3f3b1cf9f268f2eb77d3df1ecf7e7fbcf08379f98659fd93597bf3447febc4f0f389e1b6c578db62fac5ba%
eae236c5f4b38d72cb66ba6933fd6437d0cd90d3fede6efcf6cfaa380c5fbe37ff84d15f6174743f74ea0c4ebd9e0bfc7d55340bac6e8ed5%
d2c059f5255635c1556584a88638ed7e9736517513d505a2ead8af5d7ad3a87adbaa3de8301c76af1ef6afbf1bfef478e2f3e3a92fcdb35f%
9b17be3d59faee447ddda2fdc1a2bf61d1dfb01a7fb29a6e5a4d376dab373961ea6ca351fff83eedf7da867fd7fe8c066eb8c218d6b9869b%
9c5a8353af63751a6aae7555855b9b5a2e70952bf011a21ea655a1da7d64a597a87b88aa8ba83a89aa9da8da40ddfaa662ea6dcdec41e3c2%
41cbf26187eaa847f7aedf783cb26a9e5c374f7d7a32fbd9c9c21796e5afacaaafadda6fadbaef6cfaef6d86eb36ea79dd6efac16eba6e37%
7d4f317e47b58ddf388cd71cc6af1cc67fd7fe846aeb575d0d77eaf4ac5ecbead4ac960b5cb7c86ae758cd0cab9d62355ce09a31a276053e%
48cd559cf64a17515fa0daeaf3a06e05d539503783aaf16dc9f0db8ab1839ac98386a9c3733347edf3efba968ffbd4e661ad79dc707279f5%
6466dd32ff8975e9aa55fdb94df3854dfba55df7955d7fcd6ebc66377ecde17aff15a7fd85c3c0ed84efb519c31a6358657446a756efd4e9%
9c3a6e33d42eb3da45da70ad6b57b9cc998fb3ea511ab8caa57d91acbcefc94a07355f69232b2d64a519961b61a50196eb60a5f6adb2f7a0%
b8efa06ce0b072e8a86ef4a869fcb8f5d271e7b4b977ce3cb87832ba6299d458a6f5d639836d71d5b6b266575db16b3eb16b3fb5ebaedaf5%
571dc6cf1cc6ab0e038531d0cd842b09e76c3039f546a7cea5ad75d285b972ba365d81abb986ab2759f518ebaa8acab5307ba9f6ca05da93%
9576b2cc692f35c34a132c37c0723d2cd7c25235ac54c352e5416efba1b2f3b0b8eba8acfb5d65ef716ddf71e3a0b965d8dc3166ee9e3ce9%
bb6c199eb18ecf5b2f2fd966566c0b1afb92ceb1a277a88d0e8dc9a15d6574ab8c7e95b3e5309a18bdd1a93770da5aa74ee3d4a99da75b8a%
2bf059aaadbacc698fb3aa515635ecda09ff0a7ce502596e272be7c9720b593e47b5971a6085a60dcbd5b052054b15b052014b65b0527698%
dd749877ee5079eea8a8f55de9f9e38a8ee3ea0be6ba6e7353afb9b5efa473d0d2336c1918b38e4cdac6a76c9767ec33738e8545c7f29263%
658551a9188d9ad16a18ad8653d5fc29ecd4ae38b54b4e7ae99963972f51e7954976698c0b9cf684550db32b83ac2bf0955eb2dc4d17e672%
0759e27ab2dc42969a882beda51aaabd5849b597cb61b10c964b61a904968b61a9e828a3e628abf65d4eddbbfcfae3c2c6e3922673f93973%
658bb9b6eda4e1fcc9b90ecbf92ecb851e6bef45dbe0806d64c83e3662bf346e9f9e74cc5d6616a798a51966659651cd39d5f34ecdbc5333%
f71e7a7f427336ce93c7f7c8bb43b2bf4bbeff945dea675543ec4a3fbbc2692ff590a52eb2dc49035f6a234b2d64b9992c359225ae248b35%
b0c8a5bd58064ba59445ea0c8b05b05c008b4a58ca7f975a769c517e9c557e9c5369ceab342babcdc535e6d2da938aba93ea064b5da3a5b1%
d9d2d2626d6fb375b5db7a3bed035df6e11ec7d845c7643f3335c8cc0e33f323ccc2a87369ccb93cee5c9970aa2658f504ab9a605563ecca%
0879f502108161801040245febd8f94ecefc0259e2b49739eda566b2dc44961ac8621d59e2b4172a60a91c164b61be846a2f14c202e73c9f%
078b79309f038b39b0987dac283c4e2d32a71799338bcdd9c5e6dc921365e94951d94949f9497985a5aad2525365adafb136d5da5aeb6ded%
0df6ae267bef39477fab63b0cd31dac14c7432972f30d3ddced95ee7dc45e7fc4576b18f5dea635706d8b90be41b03957ff38a550f90ef4d%
f4fdab6764ae9596c495f642335968228b9cf6420d59e07a325f0e0b65b0500af3c5305f48cde7f361210f1672613e1b16b2613e0b163361%
210316d2cd4979e6e43c734a9e392def2433ff245b7992abb4e41558940596a2426b6991b5bcc85a5562ab29b1d597d99bcaecad15f6f62a%
4777ade3621dd3dfc00c3632234dcc589373f29cf3720b3bddcaceb4b1b3e7d9f97676aa91dcbb4133bf6e622fd5b2f3ad70f01a084b743d%
64ae9ecc3792f93ab2504bb5e7abc87c052c94c37c19cc95c04211d59e2b80792eedb95c58c8a1ce739cf35c1a2ca4c17c0acea7e0428a59%
9a654eca3e51649fa4649fa4659f64e458b2722c393996bc1cab32d75a986b2dc9b395e5d92af3edd54a7badd2de54e4682c70d465391ab3%
9873d94c5b2ed3a164fa2a9c4355cee14a76ac9a9daca1b653f5ec6425d97a40fdd746c84c0d99aa8417f7e98f5786c9542959a826731564%
ae9ccc95c15c29cc15c36c11cc71dab3f930cb69cfe6c02ca73d9b01b3e9d47c5601730a9c4dc6b9249c97e39ccc2c493b91a55992d24e92%
d32d8a744b5aba2523dd9a956ecd4eb7e666d8f2336c0599b6a24c7b49a6bd3ccb5e99632f56389a0a9d8ba3ce6bebec8f5fb05f199c8b7d%
ce0b79ce8e2c675f11db57c00e16b1c345ec68313b5240f6b7010851b5914bc564220f9edca2fe9f0e93c93c32534a668a60b610660a6046%
09339cf34c2e4ce79c6acf6470da69309d0ab32930a380e924aa3d2dc35929ce4a702611e7124f12151689c2225558e40a6bb2c29aa2b0a6%
2a6c690a5b86c296a5b0e5286c790abb32c55e98622f4db3e74b988551387c439b0cf0e72bd97eea9c6c769e4b7676e7b0dd596c6f367b31%
9bedcb86c33d60ec64a68a8ce692e13478fa33fdf07a0f8ca753e1a95c98caa14c67c354364c65c174264c67c0543a4ca552ed29054c25c3%
74324cc9615a0633529c4aa4dad3629c11e2ac10a713ac22b935516e95caad52994d2eb725cb6d29325baadc9e2eb767caed59327b8ecc9e%
2bb72b93ed99094eed9ccb99fcf18b5377d9b938c87eb2445e6ed283762b3b7d8e6d4c643b52d9ce14f6420adb930a476fc066216305a42f%
95f425c1365727551d8c24c364065cca804be970290d26d3e0522a5c4e854b29708973be9c0497e430258329295c92c054224e89f1b208a7%
857859805309381d8f97e37026ce2a94d84489b6c4449b94629727da9313ed8a447b8ad89e2ab6a78bed9962478ec491ca672ed4d13d1080%
5d1e67726399dc68263f865146335562f6c667546c6f9b6d4f659bc56c9b946d93b0ed7238da07ab991dc82417c46420158e5e83c346c633%
c9a004469260440ea372984886c96498488271394ccaa8f6b814262470291126c43029824b229c14e0a504bc1c8f937caa7d39162fc7e054%
0c5e8eb209843691d02e12da138576a9d02e13d8e5027b92c0ae103852048e34812343e0c8123852a3c99d9b80c87eaa655242986211532a%
62ca44ce0ab1b394ef2c89254fee71dd9862cbc3d86611db94c0b68aa8bfe598f428c8b968325e404fd3f603d2154f7a85a44f0843621812%
415f2cf445c3400c8c8961381e06a2612c01c604309a00e3f1381e8fa37c1c8fc389581c8fc1c9189c88c68948bc148993e17839dc2e88a7%
08e3ed897c8a84ef90f21df23847721ca38873a4c431697c2629c25995098c03ac16a642c1644539f3f94e65acb320d6591ceb2c8f67f383%
c9741bd57bfe075b19c5d6c692ba18d2c8a7fdb7bc235d72521340d606e8077e5093e620d21d4f7af8d019091722602e0f0c0db05c027d51%
309502c65a1817c350348cc6e2480c8e44e358348e4651c623712c02c7c3719c87e3a138c9c3099e233ed621887508631da218873886498c%
61a4318c2c9a9214cd24473369b18c38c039d042e3fdfd963325d8991bedcc8974e645b27991ac32922d8864f3796c830cac27603d615be4%
a43c94544790da48387c4df33f2f22957ee4e14fd47fba9c34f893f66868098621193cfd095cff1061eb2ebcfc1d1071b5117bfc71281287%
2370381c87c270240c4778381c8a6321381a4c190fc1b1601c0f66f8d14c42342388a288a21871249318c14822186904230b7726853b5323%
9d225f767690fa7fb5caca7cd8ec70368bc766f3d85c1e9bc763953c5619c21685c12ebd5520ddd9a4c08f94f3486508bc7d05b613d21449%
ba64d4f0f52669e2417308340541672cbcdea007df6ec34d2ddc5907db31fd11118df5d8e989033cec0fa60c06e360206528108702703810%
4703713800c702712a86898b64e2239984084610ce08c3195138230e734ac29cd230a794e794f19c8a70a7d08b5d1aa36e9fa859a9179bc9%
633343d9ac10363b98cd09667383d9bc109217002f3738ff1c92e745ca8349a93fec6d83c34eaa83c9b505eab6da0f6567a029142acfc2b7%
dc91a7b7a03d0cea3e82c68f603001f6e95686ba2a3c7f067b03b0cf9f72d10ffbfd70c00ffb7d71c88f32e84347b81c8d53510c3f9ce187%
3bf961ce8430a720cc29e439453c6762282be19086b0c93c56e0412ef772775f5758b1079b11caa607b119416c5610c90a24398124278014%
84c2eb6dfa99f32924d783940490422fd8d900cb318c1682c34abbd4180655de50eb038d41347644184981ea8fa02d10da82a0fabfe95940%
447519b6fc037bfcb0cb1bbb7df0a20ff6fae0456fecf7c13e6fecf7c291209c8cc24b613819ec8ce351f83c6742a85310ea1486b2a2104a%
62302b0966a5c16c52281bef413acaa9dba3df59b90f490d22690124dd9f64f8932c7f921d40d23d497d22b02cbc7b4bca2368fe45fe24f7%
2c3cb90bac13b61f5355551b147c0835fe5076167aa500087bcfa1de1beabda0d10bcef962cd0770f72af5579562d307d8e98d173cb18ba3%
c7137b3db1c71dfbbc702404c7c269f94703702cc0191bcac685b07c0e41f029a220561cc44a825849202b0d62137d494e2cbc3ba0235427%
13893b490b24a9be24cd9764f892dc2022fb902c7453c93bdf918c8f89d2078afc20eb23f871cd5569f8ed5b28fa182abc68fe25ff842e11%
3df8f221549f817a4fa873c7062facfa1bdcfd94fa2f1563c3dfb0c313cfbb61871b5ee0e83a8b7d3e38ccc3e1101cf1c7613f1cf1c5515f%
3636981217ccf283d884205610440481441448440144ec4f12fd89d49f240590f88fe1aa96fadfbc46c41f93248fd3fc33fd88ec432889a0%
4b151146ab21e50350fa428e3ba47f003f7f490fbe7800d54150e20e153e50e60639ff019f8cd0e387bbd8e0875567b0d11bebce62cd47b0%
7dffd4bffeefd8e641fddbcfe0f98fb1d30d2f06e040280e06e0a02f0ef8e2900f0e7be3b00f1b13ccc60551f881243e90240410a13f45e4%
47c47e24d18f487c89d48f883c4019076ff7e8dfbd6622393c22f927117d00f28fa14e024f7ea3c7ef7e0f196721d70bb2cf80d21b6eac9f%
86fff81728380b59ff8939ff85a567f1ca200071ed997865000bfe0f16fd2716ff5f5cef3ddd7fae7461d1ffc2e67f62d387d8f6315ef0c2%
de20ec0ba2ebb7df07fbbd71d00b07bce8ebb017890922b141242e90f003093f8024f813813f11fa9dfad3117c89c48724f991848f49732e%
1c1fd1bff2ee006e7e095f1be1b71be0b0d3231bf7a18807e96721d30d2a22608bebfcab0dd8e446dbfa03ae5e826b0bf0ea09fdf1680faf%
0c83ed84befff52bf862121effc8fd5a2e9fe37db83e07cf7ec1990c6c73c39e10ecf5c55e6fecf1c28b5ed8e789173d70c003073d71d093%
f30f24710124ce9ff0fd49821f45e84784be44c421f121121f907883dc0f04ff845221fcf805386c7fdd82be3b802b7390eb0f691f438e17%
649ea5fdd97d0e5b0fa12a1cca02e1fe0f7f7dd8e9803b5f61a710b3ff37ce94c2c1ce5fff75ef1ab687c0cfa6bf8ee81ab0f50cdd825c0b%
b9d7037bdd29fd1c03ee38ec496202492c274ffdfd48bccbdf97f3f721621f48f4a6f2126f907941b22f88cf82e823288c81f3b970b10c5a%
d2212f04247f87d4b390e90999ee90e301191f41650416fb62e68798fb4fccfe10dbc43856848359d81481caffc1c2bf63a53b2aff0b6bbc%
70340d670ab1271ecbfe8615ff85b5ffc0897454d5e29000dbced255dcee8117dcb1cb0dbbdce91674d10d7bdda8ffa00797bf3f89e5e4e3%
fc387f5f22f025021f10f880c80744de20f6068917485d7882dc1b92bd417206c41f82f80390fc0392cf40a617647840863b64ba61961b66%
bb63e63f31e70ce6bb63be1b169cc5dcbf63f67f63eeffa0f203ba04cace62d9c758e586e51f61d17fd3fe97fd0fd69dc1261f3c17884d9e%
d8f811b69cc5f35e54bed39daedf4e37ec794f9f2b7f0faeff019c3f27cff783785f1070085dfe7fe6cff9cbbc40ee09c99ea0f082146f48%
f586342f48f384340f48f7804c77cc72a7f2396e98eb8179ee98e786f9675179160bddb0c81d4bdd38ce601947f919ac3883d567b0c61deb%
7db129085b82b0d50fdb7cb1cd07dbbcb1dd13cf7b60bb3bb77f72f4b8e1c5f715a2fdf7faf7fe00df0f12fc41e007423f10fa82c817c4be%
20f181441f9072fda1fe5e90e44547a05378420a27cff963a607f53f1dc125ef864a372c70c3c2b394628e92b3efe53fa62daaf5c5c6206c%
0ec6167f6cf6c1666f6cf1c2564f6cf3e4b650f7d3fc2fb861b71bed4faf3bf67960bf07f67be290f7fbfd2780c40500df1fe2fde908426e%
04911ff54fe44690f980949b42ee05c95e347f7a0abc20d59392e689191e942c8e6c0fce9fe3cf118adcb0c48dca979ca115aaf0c29a006c%
08a6b137f963832f3672f2e7bc383cb1d583867fde9dcbdffd34ff6e77baf9f47ad011063d71c08bc40473fe41841f04f181101f00820010%
0680d01f44fe20f683443f90fa81d49722f78624aeff2ede8f80d4df13333dfff2a7fdf1c07c0f547a6081fbe9292872c3520facf4c39a60%
ac0fc5fa60acf3c77abf53f9266f6cf2a2b470f22edaddb1c39dbb0a738bb7c78342f3f7a20c7b73fec1242e98f30f82842010048230908e%
200a00b13f4838a4fe20f303b90f25c9874ea1f0fe730960ba17667861a617667952b23d31d793fad311dca97f912796fa61653056f3b026%
146b8268f82ef97a5facf7c1061f7a15fe2b7f2fda1f5a7e8e4e0fbaf97479d01ba18b9ef42ad0ef45ef42077d484c0889e5e007033f1812%
8241100c82201005812810c4812009a0c80240e61ac197eea20a9f53527c20cd07d37d30c307b3bc29d95e98e3c5f97ba1d2178b02b03414%
cbc3b0321cab7858cd99d70660ad3fa58ef36f74e5cfd1ec832dded8cad1e6851d5ed8e9451f072e7077713d5e147a15f6a17711c3be2426%
94c472c485003f04e2434e471006d311c4419018049220900672230440921f247328fc20c50f527d21dd97f3f7c64c6fccf2c16c5fcc0bc0%
82102c0ec3d2082c8fc48a70ace4616508560651ffea80d311a83ce7dfc0d1e48be75cf8608b6bfff1c6762f7a234a6fa4bdb0db9b5e85fb%
b83b6ad7b3c0a03f890e23313c12cb23713ce087521242411002c21010858028181283411a4c479005813c08920221d99fa2e04648f58334%
7f4c0fc0ac60cce1615e042aa3b0301a8ba2b024024bc369f865a1581e42cb5315cce51fc8e5efea8f3f36f8d3f5dbe44769e6fc5b7d4fb7%
d0f33ed8e9831738ba5c4f01bef475807b9c19f0c7e14012154e62c228b1614047e0417c28083844dc08626e044930f5778da00886941048%
e1417a186446427634e4c6627e2c2a63b130060ba3b02882521286253c2ce551ff8a10ac08e646e0fc5d23d407627d003604d0111afdb1d9%
1fcff9e3393fee12e087e7fdb0c3173bfcb0d317bb7ce9e34cb72fbd11eaf3a30f65fdfedce36420898c20d111242682c486435c38f0c320%
3e0c12c2401006a2704a6204482240160949d19014032931901607e97cc8e043161f72e228b9d198178d7951981f89ca082c8cc0c230da1f%
eacfe55fc18d5015c2e5ef3a0541581b4847680ca034713407d0ab402b479b3fb6fb63a71f5ef0c72e3fca457f4aaf3ff607704fc441381c%
4ca2852446486205244e48e20590200081108442100b2051001221c88420174232474a02a426405a3c95cf8c83ac38c88ea5e4c6407e3428%
a3b9f24452ffa2082c0ec792707a16ca7858cec30a1e56866255285687605d08d605d3cddf05bd7e71175f4a20a52d10db03b183a33300bb%
03b127107b02b8a78020ec0fc28160fa75c4702889969218298995923809899790040908134194086231248a412a029908e4224872f90be8%
08690990110f99dc08d95cfe79b1901f43514663411457a1482c8ea4eb972ee1082c0fe7f69f306effe4616d28d6f1b021141b79d8148acd%
a1d81c82e742b025045b43b02d04cf87607b307604e38510ec0ac1ae60ec09c68bc1d81742190cc1211e0ef270248c44c949b49cc4c8499c%
8cf065245e460452229482580289129024822c11e462481281822355086902484f808c04c88a876c3e2527167263b92962a1201a5cebb738%
0a4ba3b02412cb22b022122b23b09aa3361cebc2b13e0c1bc2b0310c9b78d8ccc3733c6c7d4f1b0f3b78d8c9c3ce504a5728f6f0b09787bd%
a1d8cfa3dfab0cf070300c47c2712482442848a482442b486c32894b22f172922027423911c988580a8952904a4026017922248921590429%
7f8e20804c0164c643763ce4c4431e1ff2f9f4194d190b85b1501c8bc53158128d6531581e8515515819855591581d89b5915817890d11d8%
18416fa7cf456073389e0bc796086c8bc0f6086c0fc7f630ec08c7ae70ec8ec0ee70ec09c78be1d8178efde138108e43e1dc575b91381a45%
c25349442a894c21d129242685c429083f9924241341129d422c07890ca452904921490a0a29a448203511d2c59021864c11648b204708b9%
42c81340be000a04502880c27828e243693c96c663191f2bf8581987d5b1581b8b75b158178df5d1d8108d8d51d81489cd91d81289ad2ede%
8fd0e9229cd21d8ebd11143a42040e44702344d2af1647a249581689c8229199242a93c46492d80c129f4e12d289308d885249622a91a480%
5401720524258322095292204d0e1972c89041961472a49023813c092825509008852228164389983ea69509a15c089542ac1260b5006b12%
b0261e6bf958cfc7463e36c662532c36c7e0b9688e286c89c2b6286c7f4f671476456377347647614f345e8cc6fe681c88c1c1681c8ec1d1%
581c8dc3713ee12949783e89c82391b9242a97c46493b86cc2cf220999449849c4992431834833883c1d92522139055252204d01e9c99091%
0c59499025871c19e44a215f0a4a291448a030110ac5502c8252d1e908e509589980550958158f357cac8bc73a3ed6c761531c36c7614b1c%
b6c6611b1fcff3b13d0e3be2b0330ebbded3138717e3b02f0efb3986e270240e87e3a8fc18fd769a0d5292102509cd2761ae29f248742e89%
c9a153c4bf9f42944e12d388348dc8532129059215a04886d424484b8274391d215b0ad912c84984bc4450269e9e882211947053948ba042%
8895dc59a815629d00eb05d828c0a6046c8ec796786c8dc7b6786c8fc78e78ece4b8c0c72e3e7da8ec8dc75e3ef6f171209e32188f43f138%
9a80631c1342d6379ff5cf6303f248602e09ce21a1d9849745c2b348442689ca20311924ced5a834224aa3534852882c059214748a146e8a%
74ae4ed9dc89c893712742424f4491048a25509a08e51c1562a816638d08eb44582fc20621368bb04584ad426c1362bb103b84d821c04e01%
7609b15b40e91160af00fb84d82fc47e010e0a71588423221c11e2980827443821663d95acb7924ee1974f02f249603e09c927a1b9242c97%
44e490c81c129d4d62b3de372a83883388249dc8d2409e068a344849a575ca50409602b215909b047949a09443613214c9a1440665722897%
418514aa645025855a29d649b05e828d126c1263b3185b13e9d37dbb183bc578418c1744d825c66e31f688f0a298d227c27e110e8a718863%
448c6389389e88e3629c94b06e05ac4721eb55c8fa14b2be05ac7f01092c20414a12aa24bc7c12ee6a541e89cd25fc1c92904d84d9449c4d%
2499449649923240910ea9e990960619a990950a39a9909702ca14502ae808c5c9509a0465495091041572a84e821a39d4c9b15e868d323c%
27c31619b64af1bc14db25d829c10b12ec92608f147b25d823a1af7d12ec97e280843228c511298e728ccbf01285fd48c97e5cc09e51b26e%
4ad6b380f5529e4ee1afe4a62820bc0212ae24514a12ab24f14a129f4704b9449c4b24b9449e43927388220b14199096019999909d01d969%
909706ca34284a83e254284985b254a84c81aa14a84c861a05d429a021191a93b0418ecd49d89a84ed49d899845d49d825c32e29764bb157%
867d32ec7fcfa00c87e5941119653c09279270428e97e4ff0f77ea5078}

\expandafter\def\csname modelimg@videollama\endcsname{%
78dac57a0558545dbbf65e3374282a2139c4343d34282a082808028289a83452d22920068862b7af8158a8488b41a8348274837429dd4c9c%
fd9fbd47fd3ceff79d73feebcf75cdb5af19d871af67dd4fdd7bc1f07f3afeed9f060cc3efde15eddfefe6eb777c7c7c927d0efbc862b160%
182efa581e191957f3b5018661168bf5fbef0b0b0b3131f1ca2a5b77dab8fdf831f5fbc23faf2d29adba7d3b656969e9f7b57f9ef3e7cf7f%
0995c9643199cc7f7926fb278bc572760ed635b079fd3acfd92ddcc53d148661f6256c001d9ddf08e42dc7024e93285b9ea766c130cc6030%
6018eeeb1bd2d6360f083c59d7dce978283429e916fb5fec07b1af1d1919d3d5b7b1dbe36dbbcbfdcf87fe0d091319ac7f8207b36ff25f0f%
179750c743813fe6172760b8a3bdc7d2daf96f279496963a3a05c130dcd4dcaeac6ad6d73f04c3f0f2cab28e9ee5bd872fdef74f4ec0f0a5%
8b0f2e5ebc8d9efefb890898c2c2222797401886edf7fa3e7af4f2f7dfffe54057e73fd8964ea7a7be7a7be050a8a985ab99a5abe90e3753%
0b5713e4e36262ee6c66e9a6a7bfdb70f3be9199b9d8775fef54b4b4367748c81a9a98bb6cb37233dde162b2c3c5c2c64353d33c3038be7b%
68acbc67ecd2c5db44e206dbddbe648ae931df989cd63eeff4d24916ece1194da11859dbfb6eb374dd6ee5b2ddcac56c87cbce5d9e54aae1%
95cbf7dac77fdc4c7e2585dbb8c3c6c3d4c219fdb89858389b982347d31dae875ca35ebe7e47a7d3ff5c9a89a929b31d6e108688c1902088%
0c414408222147f0f3083828104478f638e3d2bb0a97d48f6fdafb3f1595022007b014084b667fb09c5408928888be5cfea5ceebceebdab6%
4e3e7e0a0429c8c86d7ef23cdbf96ee6a93715338b4b1ada3b0190c660c81044406f4e009002c445e4e4a7567f69b896f1e651563e271711%
82f000901118808cc0601f31640088004bd966e9393e31f97b39f639864010698de11e85db2f090fb3e51f64c83fc8c23fccc42767e1ef67%
909ebc591f7d5d77e3de949434870b299ea905af3e943dbbff02bb69bf6a7a3ee9de6bd28374d2bd74e557057c07824e9fbe9199956f117b%
b5acb943d3de8bdbdadbc9212030fac2fe9b696149f73bdb3a45d57690ef6528de7fad782f8df2d76bd2ad54e5f4fc353b5cb75879d4b676%
b8c624dcb8f54468bb33f5653ef15e26e17e36e14116e96116f97e16e94126e161a6dce52742baf61044dc7b30880dbee24b3de020f32b99%
2b56b792db06488d3d94e67e4a731fb5b98fdcdc47acef56ee9fe08bbcec77f4b8af7fdc81cbcf2ca2afa567bcbf94704bc035526360945a%
d3a658df45adeba00d4d70daf95cbef6e85ef22b5db7c88729af355cc238ad3d427da28d6d3c4d4212132ede292928e6dfb857adbd5fb9b6%
43b9b643e96b9bdac0985c6a8e80dc96ab9fea2fde48d637da1f117c5a28e2824adfa45c4d17a9a197d4d02bd7d42fd33428d7d04baaeb22%
b70e50ca1bf948a6004baefc8244b9d0e80b10242be1739ada31482a6b2455b6121bfa48cd83c4a60142553bbeb491dadcc7b3c7f76c5c92%
a1d1de3de79255767a15145644049f15f089536be9a194d4522b9ba85f5a944a1b38095b9e16d79cbf784f44c9343e2651619fafb0a56bd8%
b15871bcd17a65d3e76979f9d91ff8b61dd66cef53aa6852aa6e5169ec94bdf268ad82b1cbcdb4dcef73a6a60777583a6ddfe52695fa5eb3%
aec7fc6b37b1bc8550d17ab0b927b06370fbd74e858a16624913a56560bd470c04c91e8fbbf2efb1c2ce31108264a5c32e50db07c995adca%
35edf1fd230f4627ae0ffdd0abedc257b42836f70b5ab85d4cbc2d8133d0b0f39150dad1f46d203c289edf2b4ea5b58752564fa96c54eb19%
15f33fa96060ff7e74c6cf2f0ef050c38e9d103b14227320f0e0417f0c2f11607065754de5a55560159593bc8d976c26a86327b0712f960b%
2f22b7c92c3029fac65351711d9bed07a5edbda84d7d06d5ed615d4394aa7672554760c7c0a5feb1bdcdbdf8aa3672790ba5b95f22201182%
648fb88521f1ea603004e1a4c32e52db0789f53d94e68103cdbd475bfa1c9a7ac8f53db8afddf8c6ded5961e91a167d74aea004e12bf987e%
ffdce2f91357043da2b506c7a9650d2af59db2775f88518c8fbe2a2c9d5cb0b2761296dee0b8db8337eaeaba0341663b9c011f816fad724d%
5bd7e12321c141094f1ebe2e7cf7b920efe3db8cf78d4ded6ff23eeddfebc7c34be417509221191152f3941b7a8815ada2656de2652de265%
cd6bcb5b5797770897b54894354b9734535b062502ce4210cec93312b1ffc1200892960a4f52ea1a39df3bfc726c724343af42cb984d536f%
eac8c4d381efe69d837c7b021df7fbac93d602404650d270789979fac465b08e26b0793f27d9489066c1b34e659db49e9e7b5cdae7af2ab4%
ed920a9bf4742d2ed776d884c61354b6015ea2146183a34f4c68fc2d76f4fe33982fafd09fa7e66eda7a0800c93526fbd53a874995cdb4ea%
f6fbc393afc6a69e8e4ca48e4dbd1c9b4a1d9b4a1f9f3edf334c691d900c44f03b7b4623f6770c862009e9f00b8a1dc3360ddd875a7ab4ab%
dba895ad9baadb1c1bbb0fd475e8750e0a789dd86ee22082d306407a8ddca6c691099ace4e73f3c3258565659f2bbf567eeded1928fa58ee%
7424184fda8ce5575abd4a45c6cad5f5dbe8865bcff8d6aa720852b0dcf2fa7b7c5aa6e7e84cc6d2f20a9dc1a033180c06933dd8c9acaaba%
d17cfb61499f38a5866f4a556d568d3dbb9a7a7736f7d836f7d834f75a37f7d835f76cabeda2b60d4906274210cee5e86ffc92d2e1e7953a%
8708b5df227b8733c6265287c79f8c8c277f9f7ef17dd273e0fbdacb2924b2a188b436003262a4ad670beb02e3ff5a595efee7ccd8d1d547%
d3b20260956cfc5df9e64199dbafb03c04c021bb46463fe075d1a7fe31160c33607885c59c6732980c2693c160ac30569657e82b484afaeb%
af279c7c72c4f442724d875c49a3586993517d57ead88477e7a04859b37445ab6c69b362eba064d03914fff15ffc11978a384f6e1f2657b6%
6ad676e9d67669d574ead474e8d474e954b72bd5b4e13fd5f22b6ce0e6c703202d226f98f0a97e687e89c164cc2fafd0e90808260284c9a0%
2396eceee977f3885c25bb41f17581d85e6f00240090dae21271fa4bf7e9d296dcded1e6e9d905185efea380f83de82cd8c26cffbac824f5%
b179a5d6414a438ff2977683ba2e5a4d17b1aa8df4a58d54d1aad83628158ce03fe21985da3f10c11f9e446c1fc257b612aa3b14beb4e3ab%
da152adb152adbe42bdbe4cb9a484d3d62c1899cdcf8d5e27abafb829fb60efc7c1c6accdf350983415f595941aacdc545a32db658191d5e%
294dc0890340c4c6ff4c6c6eb9f1d11809ad9d840d36e67b3d1c5c83bd034f449fba187ffee6ed3b4f5fbf7e73ebea5ff109d7f1727abcaa%
26e21149227e71f22959c4af5db215ad0a556df8aa36fc97364279338a3ff10ffcfe102421199a4468e9972f6d24943713ca9b8965cdc4b2%
2642590bbeb449e1731da9b55fecd8696e1e05cf5ba909959d41e91f4f3fcfc92dafa969e968ee1bec9f9c9a5c5ea6ff6322c8f1f1f30c0c%
170e70e2380589bcf2fa14ef58f59ba958494db1c43b5a7fbd22b985a907c7abf8c6111d03e50f0729b98513ed5c492ee1727b83545ca3b4%
dca334dda2940ef8086db421d774102a5af015adf88a167c650ba1ac89da3c20159c0041d23ff11f0c8020715cdc35c5efb3e4b6016ac710%
b57348b16348b16390da36486ee9a3768fc89ebb8be1c001b09eb63fc0d0fdb8b084a6066dbba585838df9dedd36ae07f6781c3ae06db7df%
e7b057a467d069fb83beae5e117a5bf6708ba882354a3cb49ddc8783f8c312c0aea398d58adcb157f432f26f3e49f70a3ba56ce470f47aaa%
5150bcf8cb3c99c75954df337ec7af84dc4bb3bc9c6a78eaa1ca85c7421adba85f3b49755da4af9dc4da0ed2d77672759b4af7a874d83904%
bf0782dfcec10f02b27cc6fbf8fd4f0b7a9d10f43921e07d42c03b56c03b96ff68ac50c06961cf68c02bc72948d15136bebb7d9f3765d37e%
f226f8c6ed7847ffb34ec1e79c7ccfbbf845ec7179e0e477fde8b1e0836ed743a2ce1cf6bce81170cbdbffa6a7ffadc0e35efa16dc18dc16%
077fd343c1806ab2af73f0f1932cc3cd077032063ee7ee1f7e9405f61cd356b550d6d841209a25dd7c1a56d268732f53dcfae8da033e32ef%
2aa4d2f2a5d30ba5d30ba4d30b65d20ae53f5489b9474190acb307e2bff6fb7d202c9e4cda6c6572d040c3ca80b663939695a1a695a186c5%
567d6b224e77dd6ae205cff0c663c7bf39fabd37dabf5948439e5fb9ded9fbd9cbcc33d792f536db981ff20f7af63e60d3be3e77ef8fce5e%
ee863b9ddda312132e1f3b7fc7f2585c7a60c8a5edbba555769cf9d21e955d264032d3c829aaebe8d151b550a19af676f4783fcd045b1dab%
3e7fe91f18e6e0269aec3a1a53d5beebe11b613b2f92aab191adb3da265bb58db65a9b6d350d776918eed2dabc5b9ab009c2928eb88623f8%
0ff840405e43cfe6d9cb1c18865760f8070c8fc3f028da3a8527de3d6868df7928c8497aa3382719f051697b03d6496fcadf7778a8b94e5d%
d7dcd4ec80a4342db9b1efcae1e0fd32ba549d5d78057d5159fde8d80b170b6b1cd24b6ffa47aa4b6b59845f8a78531953f05573bb2bb7df%
e97730dcb2b0543cb750c982adde15f3a86f6b6f688661b8b5b5d3d8cc61f3f1cb26f9355c867b5515b7245db83b353935bacce89c59f836%
bbd43e393f06c3a1a7ae4190a4933b9a7ff779433c642c970204addbbddf678941ff32b5f46962e9d38ff95a3aac63eb9a64e660ba5e1300%
2941519acbb5e797ea7b54ed034e281ac003dd21097701903fec15d3ba404f3ee46d45de383439535e5e0d3865683493c7154d3b5f16ff15%
1ab759d9c833f5edcdf2c6e80f5f5caebc10206d13381a2d1c78669d67b4c0e13060b0d7ddefc4e8e8685d1d3285ceb68e35783d8cf2360c%
0f01c32103c0dacd46fbfaa6e60a27163f8ccdbe1b99295b823de2ae23fc770ffbc91f6e12073f85534011807549e76ecdc3f0a7eff3350b%
f0db8e4171bce1935deef2424a0048ed8ab814f3a9fef8bb2adbc46493d524b8301786e1f1c101fadc046bacbfcad9d58466bac44052407d%
7dcb96adbb4f9eb99c9753507e32419dbcc5f549eed7d11fefdbfb0372ca0f5e7a66ec1ab733e0dcfea86b11b75ebd286b9c81e1bc371f14%
c806879dfcfd834f72f32984869e5252df0e8034f72a250084fda22e552fc27903e36f07c6cbe6991e27ae439094138a7fb7832fc44dc2f2%
9131bc24809593256cec9f98ad9a5e6e60c2766117a544355feff303405c94b83922a734b5be332ca73c24bb4c4ec9d28fa4ffd8def181bd%
c35553dbd37adb68aba9a712eff4f5f67ff8500cc370556d23753de9a4be89898cbab88675407671d1b7414464e819f9d0375a3bbbd44f67%
7d87e19189c9daa6d6df45517cfcd5f8846b97afdc3f7335d9d52b0a00110e7e0ac0e285e48c1f36f47d1899ccec19fd38b3e2167b198224%
8eb8210282dd7e6f143f09f010307c44c0299ffaaeb41f86a3de56e31ca257ad539315d10040866ab437e25d65cfe4cce76f43a1b995ae8f%
deaa3a44112d7c68f6813a87c2ed8e5fbd9c5db4c0643e7b9e2e23afe71710ebe51bbb56540d0029c041143674f04ecdbf53d1b284a6bc25%
98b90433e71848a6cbaef88adfb4dbffe2e3b4faeef605f851eee7840719fea7ae079fba7aeb611a00c2587e0ae022015e65cffbb9853f66%
33ba878ba6975d632ea3fcffe5bf5c442c2f097013b1022400c4432ea424d7f52906dfd43f992228ad0f802c0032ea164ea16f2b3e762199%
b76174fc69fdb777fd3faa26667b96577ae82be3737383c3a3bfcb8090e0b873e76fe5e5150120ba465ad7f6f47dd70759a1396579edbd8b%
30cc448b07060cf72dac24147f8d2aa8d1daedafb471b79299139e6629afba7d9dfcc6b4eaf677e575182e05c04dc0f0226daf49c8d5bcd1%
d9ccee91a2e965d4fee22e9e11287ffc50fc44c04d00fc2400a4d4ed8f1925bed08cbcaf13938c3371e55ea30c80944df8f9a882eab3f995%
d368efbf0cb31658f42598c136e387ca5abc8e75e4ede7d9cddd8d732be71ea55d7c929efcae1400c95592ba81691fc3f32a82b34b8272ca%
239fbc39fff2fde3cae69b85153681f1526a168ee7fe8afbd478afb8f6736955f7f0f7cda6fbfdcedcac67c255bd23327206002b87e52703%
80a3da06a4768f65f78c144c2eba455f86203197a3e13ff9cf4540f8c38d077c44809516d5dab5f1ec0b9de87bdab1c97ab10f7845350058%
afb6c329f6d357bff4fc7b95f52d3f26e7592c261a6c1930dc35bf90f0a93ee87589baa53741770fc5c4758df446799aa508c90870e0b0fc%
64e7db6991f95f82734a42f3aa8e3cc891d3df037829d8d54a80431e60640187ac0ccdca3aea9a67d27d7d2b4fda1687fcfe89bcfec9a6d9%
158b9d4e004870085000c0ad53b7bef1f55b6eef58c1c4821bc29ff5ce9e28fe83be103701cb47003c04c04b021cb2abe437e99f48d18979%
a0733245d52b11c34b005c72fc22eaae775f47bcad3a965614965d7621afec7e41f9b3eac62bef3e6f750d93d5b6f6fc2be36471cbbd822f%
f94515df86c7fd22930010461f2da9bfdf3fb6a4d12ff3736a7de79d9a4edfcc529d03615c6bd401c061f9898043964f485952c3c6c6258a%
a666ee73e66ed93c2bb777ac787c2938f22c00eb3904a880439e4bc22034ab2c7f78a2607ce170d40508927441fbafdd0ede10b702721f1e%
02627f2e05ae352adaa1b775e21ee9253c97357703481096a2ed740bcafa1c9459129c55129253e69a9c8bd3de057814012f196064005616%
60e4d5b6b9b9df4c8b4cce39127555544e1fc3834738c9a9c0b756fdf09527fe7915f72a9b9759cc8ac1efa9ed032773cb4c3ce338f9c81c%
22da17333f9ead682c9f98be7dedc13647fff245d6cdca56f7e7c5b79e66030e59c4aabc44c0afe870f5d583c6dec8a27aed03a168ff1589%
faaf37c48d47f0f31200371139991bafea754e2bfa1e2df4fa1a8a09c22b0e9c30c13038bb3834afe258c6e773853517ca1add9fbd53dde1%
c9c1a788e0e752e012a20141354e210d35132779bce15eb710259d9d48fc01328a5b0f1d7d941b945d722caba4bc6f0486e125167386058f%
b2e0e2eac694d2da27f5bd1fbbfa079657eede4c9652b33a92fa79c3c9c706f1a9afcbea44443500a73c0689a2b29b832ec614355addcd93%
31738720396777b6ff7a413c6cfba31f240bc892f686a9075c520fbb29617404b1bf001900699ab54b486ea96ffae7a48fb5230b0b399d7d%
97abdb3ceea753cd8f60572b6bfa5cc41d3c63147a2d7b7022223cd12df68ac5a14000c400979c90944e485649d8bbca80cce2a0ec922f83%
4817b6c0622ec04c16d28bb1ea47262656561661787e71494dd544d2ea98f1d56ce5903b29650d869b7601208915540440866c1770f44591%
fea9a732669e1024e7ea7e1cc5ef03f1e0b1fc48fc47f0f3910190c299b86a855c25b89ee696d4075c38c08bc7f013adc2cef9bffa189c53%
762ce353eb7744039f5859ee9e5f2c1ff911999aaf11f7dcf6425a41ebb7c2feb16b17ef6e3f14ea71f21ae20282880b9037ed0eccfc1c94%
5d129a5371a5b8beb27f648ec59c65316618f45916631186919f4c24b25555d6ae93d0a6ba9d96f5ba92f8bedacb3b0200318ed58a004849%
18ecdf1c7387167c43cec21bb53f8affa017c44340223f9b3f48b09211d5b4d50ebb254035073c0a805701f0130190d6b6f78a2cf8129455%
e29bfef94649c3120ccfc3ac2598c56ec182523fde2e6e64c0f0c8fce2f0e088baee2ee798ab805316c34f02581c8e66e17e3f3324af3c20%
ab24b7b5a76b626a706e7e0166cdc2cc391899c81cfa8541476e161b7b815b84a6e09ae8f1a4f0faed1400d6635721fc594334d33c964471%
8c92dfe10b41324e1ee1bfec8fe2e743fd979f0c38e5046437eb44dce55aab02b864012f1e702b70085275f7fab9dc490f4123b96fc6e757%
0dddcb303ccb62ce30e9cb30dc3f35d73f33b708c30b68e1ba678fb78a8d37ff7a1ae056001869055debd0b7951105354139658159259fbe%
21d2fafc2ffc733f67c1a4235504ebe2d5642c465a80b2ddea464e5e711597001101c6a3c0b956593bf092f4e68342041308e07ed53fde08%
7f0450ff654f819bc021a4aa15715b506133e29bbc04c0430240da2afc424c49536066b15fc6a7db150db9adbd9503a38b300b7934cc5880%
998b306b96c59ca623192dd0ff94d0c683abe40d00070e5d3e09292553e7db69c16f2a62df55dd2c6dc86bed9966d011e4ac5ff861e60293%
c9ee3f73de1428ab6f03c2ea0eee616262480245ccc825a7e19d28aa6689c5e2202e22bbfed97d10e53fc21f3c0215f91001179ee67b61bd%
ee6e002451bf26002e059ed54afb13ef87e695076595046695348d4d2ec3ac6926e397f518b330739ec59c652034de67e7216c7870bdae3d%
005218012292d62d5c7d9ebe0fca2a3d965e92dbda3f30333b343b37c766ce1f53586621ef81febd08595c5c7af922d37e8fbbb2ba99849c%
1ebfb00a00d2ca8e9172666e58ac34c445727245ed7fd01be225a0f6c723f6475601b1b6e2a1e3f296a8fac1fb13ff1ad90d1b0f45046414%
0766979f7c5f7de27d45f5f0f715184639c062039887993328fe924fe5ab717a229a363fedcf815ba760e0ffba30b2a0ee4c7143e2c7bae2%
a1ef305a0bcd229ecb9861d2e7503acdb290a0c460307ecb7473f3f357af254b486b0220b84edd72bda123162b0571918eb806ffb43f2f1a%
7fd8fce165bbb0849c8527d5310ac1cf47c420339252d9ee7ca2a22310893f25670b6a5a2726dfb6f7b4ff98584431fcc3862ce6125a2345%
469d05401883641605e4ce404ad9d8c1e96eba4dc4c50d5b1d3477ba5c4e7b5b5456b382468065166b9a499f8599332ce6120b61118bc9a2%
d3192c266b7161e9437ef1f198246b3b0f2ddd9d5afa7612b2fa10469e8ddffe802f821ff1915ffc41a38d888635cd370970c9a3f6272247%
0eb90d87c20273cb8373cbbdd33edfad6862c0f00c83f1a70ffec48f1260696979e72e378091c1f01310ef1324cb528c379a1d5eb396faea%
d6991321816425034747372b3b67ebbd474b2b6a60189e62205398859129fcb4ffdf452ed6cb57392ab41d1084777243eb67071f943fecf8%
434066812cb71c3f4e5f27f81aa790321240d8a90d23c3c94334728d0bcc2c0dc945dcf07175db3483b980baed9ff65f602221a8bbbbc7d8%
04c93e180122070f1e00e1500fbba5cea7c6865b775b5beb68186cdeb039ccf7b00a9972393e4e45c3f44b43d3120c4ffd5a8579167385c9%
64c12c98c562329874543345df660e9a993b4390021b3f527fb2f9cf87ff350522e0c17308291984dd5825bf0970c8218ce2a388924ced4f%
dd0dcdad0cc82cf17afdf972497d45ff5879df304addbf2fc1321a45d3d2df88cb6803202926ae94fee49af1c62dea2a341a4d2febd1e96d%
5b8d8fba1c31dea87fffe615799cd2b1a3478d4dec5adabb19c82aac4c33e9530cfa247d658abe32475f5946d0336084510833cf25dd8520%
c95ff5c31ff667f3878f08d0725af5e0f1d50a4648fd8391155530f27ff931aaa0ee584669445ef9f94f7561b9e52935ad638b8b932bcbd3%
8c9569067d864947bfac4c3319d374fa322ac90e0c0ca9695be1c4142f87ee919120bdbe137e2adc75ed6ac93b57cfe8686dc0c9697a1c3e%
62ba7d9fc3ae5ddbccacddbcc297617801adcce17fa18eb2969610d138feec2d143fdbfefe7fe04791f3a16ce725620528c84f0e3941312d%
87c447e1795f7cd23e5dfc5cfb6d666e1925e7e032fd3b9df18f97cbbf39fa4b11457af986163e218a9d10cd44dd20f97aac1a49c3d46cb7%
0e4dff51bc8fd946c3a9f6973eee4eb90fa31cf7d91b6d36c360c50a4baa6618f4faf6ae3705a5d76e3f098d4a723b1a1e1a9df4bea46a8e%
be82062738e1fc1d089270720bfb59fffff45fd24ff0bfa780825fb55ecbe35e7644419d5f7a71786ec5a7aefe65446b667cfa54919870fd%
c4a94bcf5ebd7995f9ee4d7e715d5be7e3573976fb7c683a96ce9ee1e96f8b5660b8a5b95d58c6405e7b8fac8c9a91b6ee262d5d7834c5da%
6cebc9886396db77de08d871c0622b0012ca2a1b3dbca364e40c2464f4e4895b4424f5704413da86bd4696ee7b1cfc8ccd0eae97d420500c%
8ffa9f681f18397be11e044938bb47fd23fef09391caf3277e3685902970aca21eb9f438b2a0f642514d7e47dfe0cc1cdbbadfbef5c79eb8%
181d7bd1cbfbb82acd5c9eb0455bdf564a760359c92c2c3c2139e5b58b5b2891624c5135b1b6f71095d2f179f0569c6802808488b4b6923c%
49905ff654f03e35552dc0a7b273e3b6a766b4e98a0fcb30acae697e2a39fb6dcb70c5f054fd3cb38309f7c3f077189e80e1b6d1c9dbc9af%
b69a3a884b6a8b4ae943580a5b7fb33be0f5077e143c3b912175972c5ec7f6e8839c88dcca6f53b37484992c3a1a12fe032de98ca525644d%
0687c6e87fd0696585515058eaed17a3a56bb55e6e130fa2e448ee088c774bf920a1b0495340f2a67fd02413868b5fb0bc35e1faa2c945ba%
02c988a2b7cb272231b7a0b4636c6a1486fb60b86e8e5139bedcb2040fa17369eb1fb6b3f7862079670fc47f771d60d70f945f96c7fffcf0%
1300074e9c62e2fdf4c39592c679266319adb816917d1e4872410a15160b6630fee66533730b4b0ce6cce2d29f73e9ecec39e21a0a80f056%
d7c8d30d43fe87dc609f2df09b07c8f4df3f5d76d584ebf2a79758b2840d008860801800129238ed7d0ede8f9e65f48c8d4fc170c3cc4afd%
cc4af73c12131211fe4bb9a2ef5ff638fafdac7ff8d0ccf53b0a21594c6abbcfa9984f8d27f22a06e7176a47c77b10fefc1c83d3b39ddfc7%
a79696471716dfb776967deb6f1afe5ed2377cbda62d3abd3036bff24a75fbbbf681f18505b4d747decb88af5757b7703e53d565667364e8%
8001f3e925260c330b9e33dd34e0dafca945060ebf0100490e3e0292b5b138004401105b2fa379e74e0a0cc3b3cbf4aef1a9f2f1598750e4%
9db5135aff9f8cbf0a7113901e994b1e60a401b7dc3f1219b7bccbf5e751efaa82338a63f32a42b24b4ebeab7ed3d65735309ad9f22de643%
455c51cda9c2aae0576fc33e9487bf2f8f7857ea919265e4799c5b584d94b275d7e95beecfdf9f2eacf9f2637a1e5da6d7aff384a4f44f7e%
acd7b4f7cb3456879f5f60c030a3f005dd85067f7d3fb9c09096d5dd74244a587603225c0890b00264ac0019a9a0806842e2adeaf1d99b5f%
3b9ff6feb0f54d8020b9e8b86bc8fe81caaf585e44ffe197d45d4735e3115147def8fcaa227604249ca9683ffebe26a6a83eb6b02e34b7c2%
3fa32434af2220a3e8d8d31c73df38319289a29183ebd514ed5d9ec48dbb8565f50058033052004872f2e2d7e1f4c846076de3eebcacac87%
61b8adb54b445a2beacd676d9758779c02fc281ec15ff082e9ac097f793bb5c8105b4fdbea73d6eee45dc029f7cb13f118011206299e1576%
9e7b9cd235faac6d509e660b7128157dac6233c1d2d615e22088514db53dcf1a9d7c48b6f2426a067e02e092e75ba7b22330c1f9fa7363f7%
6833ef93416945a1591fddefa412f46db88494509cd2581e258025008003404c40429bba275442cb8e779d3ab29a401483d040c6e84848fd%
e878d4f1440c3f29fa7db96960920410ff7ee1f81c0ccf7d485bde435b2ec91d9e5f1297d412dbe9b7efde1b517943843fbff88c41741819%
e9ad2e7ee9e5267b022088b8c5ccf9776d343038a2a1670d61f1004b1056b410a698215ce243e520a47b92416410200530384149ad757843%
0e44a693065c781e111aafb82ee05301026a3ce206521b0ee847dcdc94f44a2ffea97ad82daba00bb6bb3d578bd00010e359a528a5b54774%
8b1b97b8ae7df4a503e79201107d72d473018647debefeb15d79b630b37f7165bdb4ae5af8f503777305456988bac54ea94826226379a97c%
a2ba3c22fa1024274b32696ee9fc73ffd2cccc5c7ce24d3cc50cc212004616c34de4142063d8d722ad3d5254239d2c973c2ac8a0fec54794%
d6b6d3758b75bf91eafe20d7e2d2cb4de7520d4e3f323fffece89382fb5fbfb52db3c661b8be6b20f2c4253e01e22a450b5ad85f22068748%
fad647aea40020b9d1c0a61786a70a7307b629d53d4fcee9fdb1465247cedc5d56c71a60e550d987849601640e0125c0ad0471520585d43c%
7c62868646ff7c8fcf4207bbe549cb786bbae330a72015e246da16ce5564549afe5542f3117ee538344770ca61f989ca9adbfc424e3dcdf9%
58ddffbd759e593dbed43acfec5e81eb67985fa6e91d2b681551dba840345ea3b99f576a1369a39df3ade700288811cdae360e35a43d9bb2%
50c9bf7ff7d89b7a8175aaa8642dc77e0ae2bfecc4c4ab8c2318c7c5df18181af973cbdf9f3bf4d81bead83fab6b1a9c3d42d7acd7446b51%
02968f7d1ffc4f8d910f6d9679f1ec4a1515a9c438b909fa1b6c6edc7a3233bf30bcc2aa9b5eee5b664e31e0e9e595cef1c9e6f9e592ba96%
f588a22ee77ce779604621e022af57308ea8ea4ebbffa066abb693f9beb56453c08947b426c4e0540c1f09e22563f814d5742c6fdf4b9d9b%
9bfbbdcff03fdbadc79ec5efff0e0c8d9c4eb82647da8ce125433c442c1f725b7415883f9b628460040c3f018972dc44b6c36aebd9f4a33b%
f74666e76a86c7333b061f357ebb5edd56343e97fc241d0029519291ce6e1fac80a29094dea1a4147de303ab78f10083031c380c3f895390%
8ae12541bc24ac00d5c8cc313bb7f0f76e3774c3c47fbfcf10dda6c8626fab40dacfb9b9e494349d8db6587e0ac48bf4921c0214a4a3e426%
fc6c8dd98d3f0f11cb4fe6448426317d03db91a999d4b6febfeabb1f36f63c6aec79dad2fba0b1a77576c9d6d61900112c168708fbfc140c%
b7020032c8b502648e556ce464eed5ca76fbbc8b4bbefc4b6efccf0fa407fdb5d9f2dffe8df5a1a078a7bd07b79012c447063c240e01d4a3%
797f16dba87687c88f1cab140110b7f48879d935f2a4a9f745dbe08bf6c10775dde13915eecf3fbdca29e440043132c270542bc00a523890%
e5c3433c440161d523eee1f50d6dff0ce07f79fc6dfa8dcdedeede9142e2344469e42172b053e4cf96018d18fc48efc321a6edfdacf0694b%
ff99825a97c7ef8d129e6846dd2304dd7a5edeb8c3dc01913405285801367222e0a3084b6987849ffdd6d3ffc76e0a06fc7f6efcb36b9c38%
7d4596b405f0211e81e527213a27bbeae643a78095d7703f75e4f17bada87bca117735a2eee9c73c5489f82b38a3ecc1c39758ac34e72ab6%
2b294a296c3c79e6fac8d8d89f3b6ce1ff6be3f78e23549959b89ffc4a5dc70ac34741630589731515c34f46e881c18969db6fb9f04a3fee%
91cec9649d53290609cf7463eeab1f3eaea66b0d7122e427a9985dbdfe786666f6bf0d2cffc7c79fcca4d3e9d9b985c6db0f6305a8102f05%
9d85229697c0b75e5b2bf89a4ee46dadf09beafe17152cbd04a4374018598091d3d0b57dfc34637171f1ff3df2ffc235ca2b6bf73b06f20b%
ab417c54c04381b889184165ac902a76b51a864f09003ce026199a3864e716325081e56f9cfcff35fe368bf68eee88e80bda1bf69054cd49%
cadb088aa60445338aaac5be4321f945157f6e77ffdf0c2cecf13f00cb35b187}

\expandafter\def\csname modelimg@openbmb\endcsname{%
78daed9acd6f124114c08782f5efe1ab8d26deda548ffa07145a68a5168c7aeab9276a3df80f18937e785013f5628c9eecc1a889a5b264a9%
4d593016a82950b6659765979967b6bb500f7e4c864dc3969dfc8e30fbe325fb78efcd5c8a626f08bc93d83b4918f085702002771f82b1f8%
a63694aea04ccdc555105765c0c35551415b28cb00d086ff2f6f88b09977fdfdd3703369eeb6296b282bbad28cf25dff7849d2fd09853f6b%
e44ffd23104b6263b794ac21bece1cfcae7fa2784c1bff4962a1ffa6a45ae21fdf73fc1dffc1f54f141bd4fed817622730857d53105bfa2d%
ff646a1eaee2666598ab20414918f1a7c89ffe690844d80946c9680ce61f98bb6d35dba8a0b9841662c523b45005123f15caf86fa4e0cd47%
fcf61323ef3ee3d71f702667ee2661fca2ae3cadb79e1d2a6c3c3f549ed494eda6060014e1b7661102189b58b230d6834f43f7b9ffc6aa50%
e0ce73cf6c1921dd48e1c547b0bc064bab8c245760791d574573dbc7b5e66cf1f84ea9719b9578a9b1506e50fadf5f87d15b30320b81283b%
c119e00be6b66325151d803bafa282d60bb4feabe08f40701afbc38c04a6f44231dbf1bf9a3f423bd2c58c9ef07b81d23fb9a207d01feea5%
58c5be10f079f30d1f17449453dc3d54da068ebfe3eff853e61fbd5a63adf44e7e3b74f3cf8420a21d6998abb8d33d411bff351899d313b8%
3fc24e60e6d47facd842fbe0de5550aec58ea052fabfda80f0229e5fc6734b8cc492fad7cb55b31259dc6f5cd9ad5f13c40956c673e28dc2%
116dfd635101444e4a200cfdb508d1c58875152fa10363c8ef41360fdb0546be7d87ac00e58a29ae62c2c95a4ad6b6fe86a49ac8ea1f3ff0%
55d6be48ea81d6a6acff837a4a0166fc61128c42bcd37fa5e536e2ebbde0e1ebe807dc2b4bd4fdaf31826344afcdf4f961b77fd7102f0e71%
55172b1732357dfe60f4ef54f343d297f3c38633ff71fc1dff01787fed9d3fedfeff95dfc3b6ae1f6c5ebfe1735f3f1bfdcbcbf7b8f7fe25%
6e75ff723d2f0e48ff68fbfedd99ff38fe8ebfcde787f63dbfb0fbf951df9edf9dfbf3d33e3fbfb6fbfd01bbdfdfb0fbfd19fbdf5f72e63f%
8eff20fbdbfcfeb0cdef6f5f9eb1f4febc7cd6f7e77f01e6631adb}

\makeatletter
\newcommand{\modelgroup}[2]{%
  \specialrule{\lightrulewidth}{\aboverulesep}{0pt}%
  \rowcolor[gray]{0.935}\multicolumn{#1}{@{}c@{}}{%
    \raisebox{0pt}[\dimexpr\ht\@arstrutbox+\belowrulesep/2\relax]%
                  [\dimexpr\dp\@arstrutbox+\belowrulesep/2\relax]{\textit{#2}}} \\}
\makeatother
\newcommand{\oursbottomrule}{%
  \noalign{{\color{ourscyan}\hrule height\aboverulesep}}%
  \specialrule{\heavyrulewidth}{0pt}{\belowbottomsep}}

\title{From Pixels to Sounds --\\Towards Native Omni-Modal Understanding}
\newcommand{\paperauthors}{Ningning Wang, Zhiyuan Han, Wenwen Tong, Hewei Guo, Haiwen Diao, Jiahao Wang, Lewei Lu, Ziwei Liu, Beier Zhu, Xun Yang}

\newcommand{\bylineauthor}[2]{\mbox{#1\textsuperscript{#2}}}
\newcommand{\paperbyline}{%
  \bylineauthor{Ningning Wang}{1,2},\quad
  \bylineauthor{Zhiyuan Han}{1,2},\quad
  \bylineauthor{Wenwen Tong}{2},\quad
  \bylineauthor{Hewei Guo}{2},\quad
  \bylineauthor{Haiwen Diao}{3},\\[2pt]
  \bylineauthor{Jiahao Wang}{2},\quad
  \bylineauthor{Lewei Lu}{2},\quad
  \bylineauthor{Ziwei Liu}{3},\quad
  \bylineauthor{Beier Zhu}{1},\quad
  \bylineauthor{Xun Yang}{1}}
\newcommand{\paperinstitutions}{%
  \vphantom{gy}%
  \textsuperscript{1}USTC\quad
  \textsuperscript{2}SenseTime Research\quad
  \textsuperscript{3}NTU}
\author{\protect\paperbyline}
\affiliation{\protect\paperinstitutions}

\checkdata[Website]{\protect\url{https://beierlab.github.io/NEO-Omni}}
\checkdata[Core Contributor]{Ningning Wang, Zhiyuan Han;\quad\checkdataformat[Project Lead]{Wenwen Tong}}
\checkdata[Co-corresponding authors]{Lewei Lu, Beier Zhu, Xun Yang}

\patchcmd{\mymaketitle}{\vskip 6mm \authorlist}{\vskip 3.5mm \authorlist}{}{}
\patchcmd{\mymaketitle}{\vskip 6mm}{\vskip 3.5mm}{}{}
\patchcmd{\mymaketitle}{\vskip 3mm \contributionlist}{\contributionlist}{}{}
\patchcmd{\mymaketitle}{\abstractlist\par\vskip 3mm}{\abstractlist\par\vskip 0.7mm}{}{}
\patchcmd{\mymaketitle}{\tcbset{top=6mm}}{\tcbset{top=2.5mm}}{}{}
\patchcmd{\mymaketitle}{\tcbset{bottom=6mm}}{\tcbset{bottom=1.14mm}}{}{}

\hypersetup{
  pdftitle={From Pixels to Sounds \textendash\ Towards Native Omni-Modal Understanding},
  pdfauthor={\paperauthors}
}
\abstract{
Omni-modal understanding requires jointly modeling modality-specific information and cross-modal relationships. While existing models typically rely on separate modality encoders, how to capture fine-grained temporal and semantic relationships within a native architecture remains underexplored. We introduce \textbf{NEO-Omni}, a native omni-modal model that enables cross-modal interactions to emerge directly from audio, visual, and textual tokens within a unified \textit{encoder-free} backbone. We further interleave audio and video tokens in temporal order and extend Native RoPE to align them on a shared timeline. With an estimated 81B additional training tokens, NEO-Omni develops auditory perception from scratch through a progressive training recipe, advancing from speech-text alignment to general audio understanding and audio-visual reasoning. We evaluate NEO-Omni at two scales, 2B and 9B, across diverse multimodal tasks. NEO-Omni-9B outperforms the encoder-free Gemma 4 12B Unified on all 10 audio and audio-video understanding benchmarks by an average of 9.58 points. Even the compact NEO-Omni-2B surpasses it on 8 of 10 benchmarks, including all 6 audio-video benchmarks. NEO-Omni-9B also remains competitive with similarly sized encoder-based dense models, highlighting the potential of native omni-modal modeling.
}

\begin{document}
\maketitle
\begingroup
\setlength{\intextsep}{0pt}
\vspace{-5mm}
\begin{figure}[!htbp]
    \centering
    \includegraphics[width=0.8\linewidth]{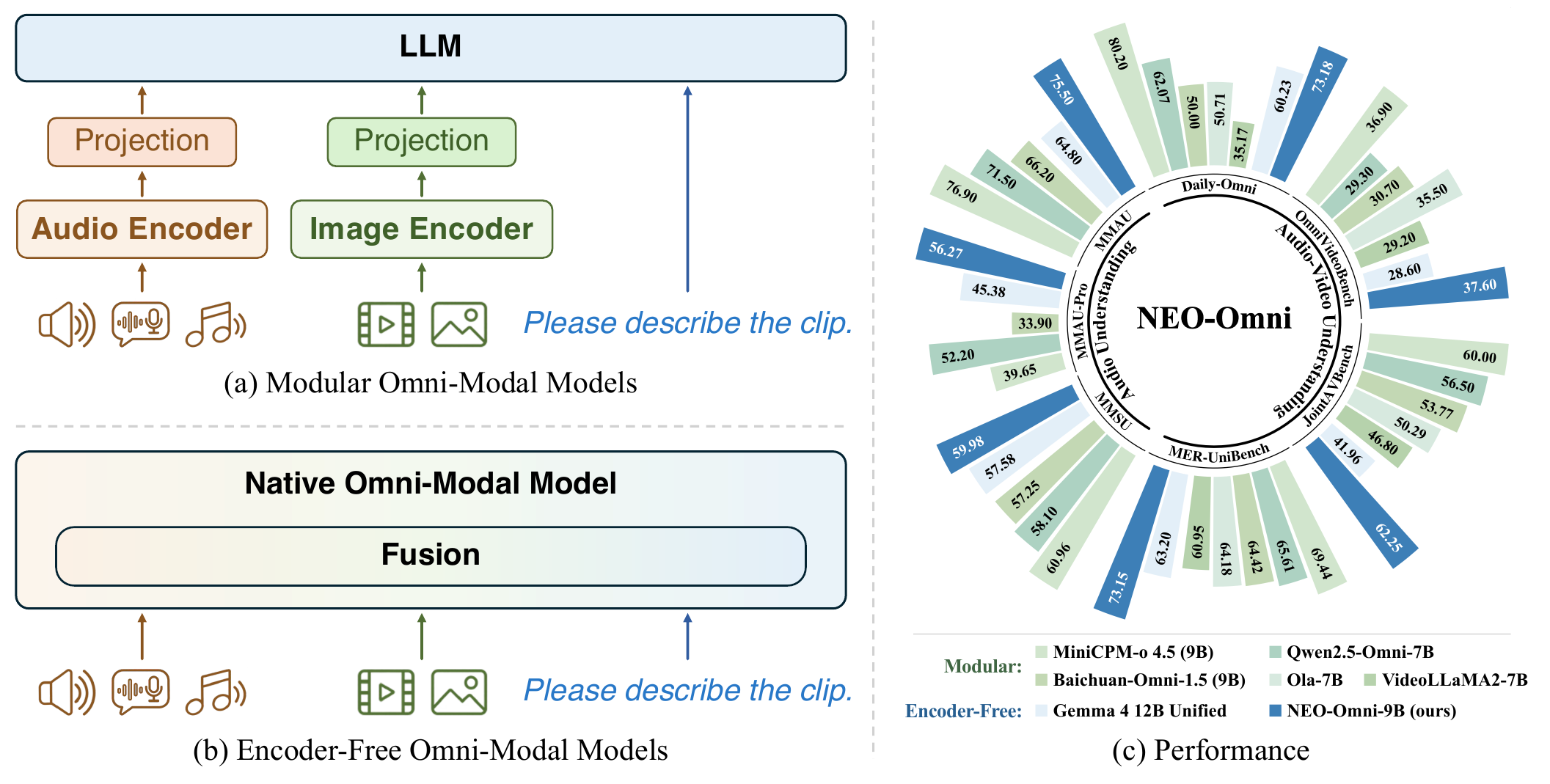}
    \caption{\textbf{Modular and encoder-free omni-modal models.} (a) Modular models connect separate audio and visual encoders to an LLM via projection layers. (b) NEO-Omni jointly processes audio, visual, and textual tokens in a monolithic backbone. (c) Performance of similarly sized dense models on three audio and four audio-video benchmarks.}
    \label{fig:teaser}
\end{figure}
\endgroup

\section{Introduction}
\label{sec:intro}

A central question in omni-modal modeling is how to effectively integrate audio, vision, and language within a single model. As illustrated in Figure~\ref{fig:teaser}(a), existing omni-modal models commonly rely on separately \emph{pretrained} audio and visual encoders, followed by projection layers that map their representations into the language model's embedding space~\cite{fu2024vita,li2025baichuan,xu2025qwen25omni,xu2025qwen3omni,qwenteam2026qwen35omni,cui2026minicpmo}. This modular design offers a straightforward way to extend language models to new modalities by leveraging the perceptual capabilities of {pretrained} encoders. Despite its strong empirical performance, this encode-then-project paradigm may discard modality-specific information before cross-modal interactions begin and introduce inductive biases inherited from {pretrained} encoders~\cite{diao2026neo,diao2026neoov}.

Recent work has explored how cross-modal supervision can shape perceptual representations. For example, Kimi K3~\cite{kimiteam2026kimik3} trains its vision encoder \textit{from scratch} alongside its language backbone during pretraining. In parallel, \emph{encoder-free} research has progressed from native vision-language models such as EVE and NEO~\cite{diao2024eve,diao2026neo} to speech-language modeling with Mel-LLM~\cite{fan2026melllm}. More recently, Gemma 4 12B Unified and the Inkling family~\cite{gemmateam2026gemma4,thinkingmachines2026inkling} have extended {encoder-free} modeling to audio, vision, and language, opening a path toward native omni-modal understanding.

Despite these advances, the design of native omni-modal architectures remains relatively underexplored. In the absence of specialized modality encoders, a unified backbone must learn both modality-specific representations and cross-modal interactions. This presents a fundamental architectural challenge, as different modalities exhibit distinct structural properties and require different forms of perceptual processing. For instance, audio signals exhibit fine-grained temporal dynamics, while video additionally encompasses spatial structures and temporal dependencies. Understanding audio-visual events further requires capturing the semantic and temporal relationships between these modalities~\cite{zhou2026dailyomni,chao2026jointavbench,li2026omnivideobench,kim2025avhbench,fu2025videomme}. How to accommodate such heterogeneous modalities within a unified architecture while preserving their individual characteristics and facilitating their interactions remains an open question.

Building upon NEO and NEO-ov~\cite{diao2026neo,diao2026neoov}, we introduce \textbf{NEO-Omni}, a native omni-modal model that unifies audio, vision, and language within a single encoder-free backbone (Figure~\ref{fig:teaser}(b)). Lightweight modality-specific embedding layers map audio, visual, and textual inputs into a shared token space, allowing the backbone to learn perceptual representations and cross-modal interactions jointly. To accommodate the distinct structures of these modalities, we extend the native multimodal primitives of NEO-ov to audio and audio-visual inputs. Specifically, we interleave each video frame with its corresponding audio segment and extend Native RoPE to align both streams on a shared timeline while preserving the spatial structure of each frame. To develop NEO-Omni's auditory perception from scratch, we progressively train the model on an estimated 80.81B additional tokens, beginning with speech-text alignment and advancing to general audio understanding and audio-visual reasoning.

We evaluate NEO-Omni at two scales, 2B and 9B, across a diverse range of multimodal benchmarks. Across the 10 audio and audio-video understanding benchmarks in Tables~\ref{tab:audio-understanding} and~\ref{tab:audio-video-understanding}, NEO-Omni-9B and NEO-Omni-2B outperform the larger encoder-free Gemma 4 12B Unified~\cite{gemmateam2026gemma4} on 10 and 8 benchmarks, with average gains of 9.58 and 6.86 points, respectively. Both variants surpass it on all 6 audio-video benchmarks. Figure~\ref{fig:teaser}(c) compares NEO-Omni-9B with similarly sized dense models on 7 representative benchmarks. NEO-Omni-9B outperforms Qwen2.5-Omni-7B~\cite{xu2025qwen25omni} on all 10 benchmarks and achieves an average score of 59.70, compared with 59.98 for MiniCPM-o 4.5~\cite{cui2026minicpmo}. On the 6 audio-video benchmarks, NEO-Omni-9B surpasses the substantially larger Qwen3-Omni-30B-A3B~\cite{xu2025qwen3omni} on 4 and leads by 1.08 points on average (58.08 vs.\ 57.00).

\noindent\textbf{Contributions.} We introduce NEO-Omni, an architecture that unifies audio, vision, and language in a single encoder-free backbone. We extend Native RoPE to align audio and video on a shared timeline and develop a progressive training strategy for learning auditory perception and audio-visual reasoning.

\begin{figure}[t]
    \centering
    \includegraphics[width=\linewidth]{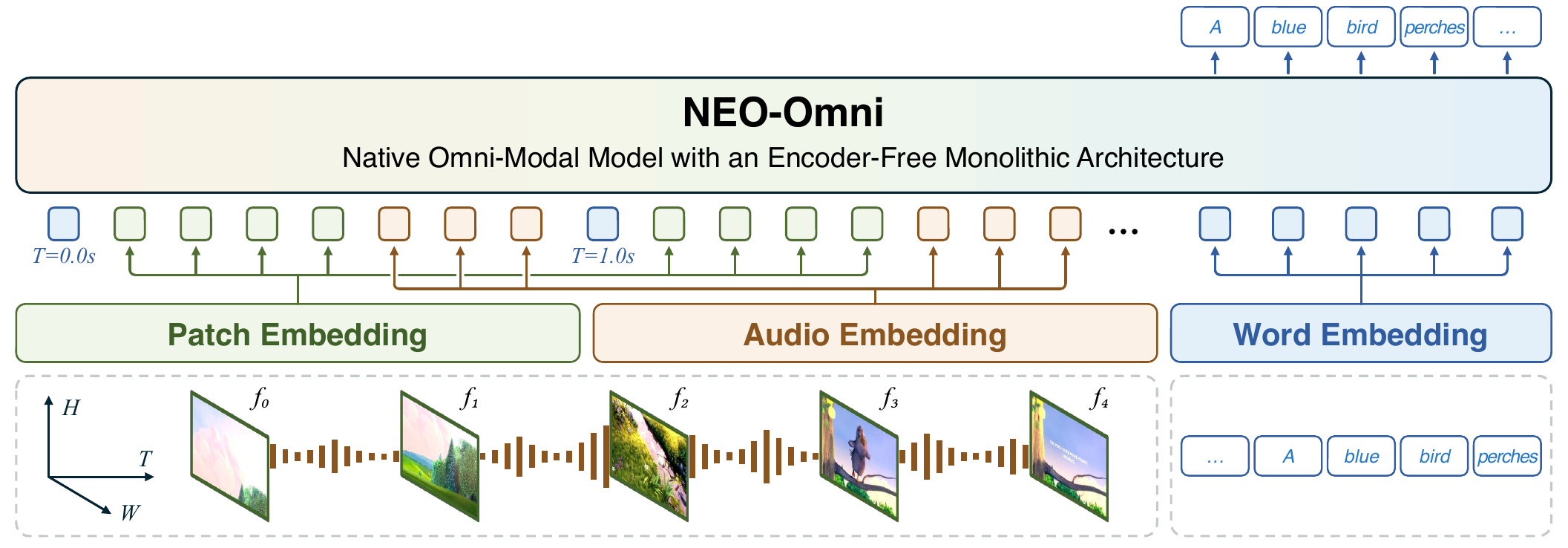}
    \caption{\textbf{Overview of NEO-Omni}, a native omni-modal model with an encoder-free monolithic architecture. Lightweight audio, patch, and word embedding layers map audio, visual, and textual inputs into a shared token space. Audio and video tokens are interleaved in temporal order and aligned on a shared absolute timeline through Native RoPE. The unified backbone jointly processes these tokens and generates text autoregressively.}
    \label{fig:overview}
\end{figure}

\section{Method}

\subsection{Model architecture}
As shown in Figure~\ref{fig:overview}, NEO-Omni comprises lightweight audio, patch, and word embedding layers and a unified encoder-free backbone. The backbone is built from stacked native multimodal primitives and organized into a pre-buffer and a post-LLM for omni-modal understanding and autoregressive text generation.

\begin{figure}[t]
    \centering
    \includegraphics[width=1.0\linewidth]{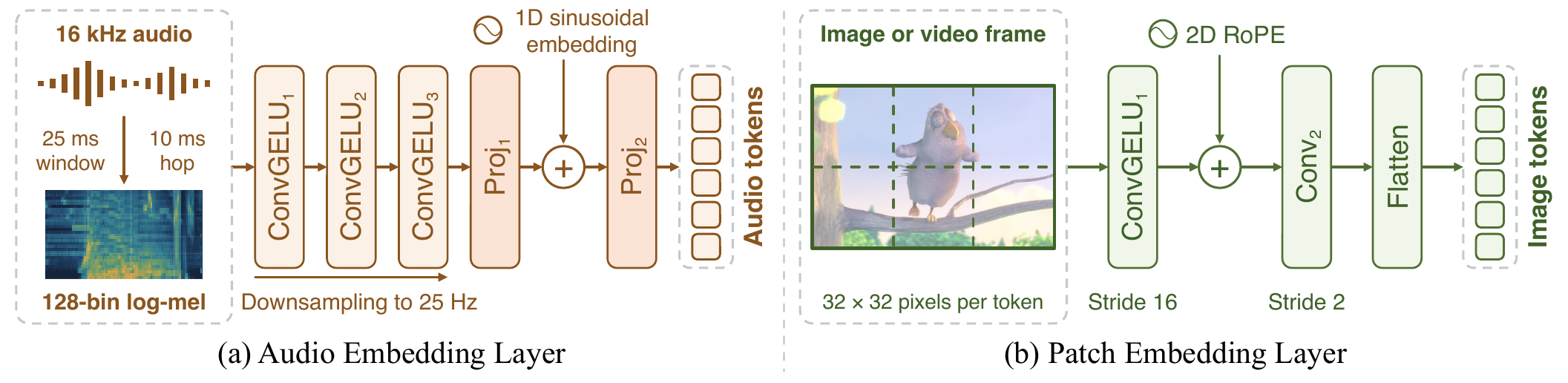}
    \caption{\textbf{Embedding layers in NEO-Omni.} Each ConvGELU block applies a 2D convolution followed by a GELU activation. (a) The audio embedding layer converts log-mel features into approximately 25 audio tokens per second. (b) The patch embedding layer produces one image token per $32 \times 32$ pixel region.}
    \label{fig:embedding-layer}
\end{figure}

\noindent\textbf{Audio embedding.} We resample the audio waveform to 16 kHz and extract 128-dimensional log-mel filterbank features $\mathbf{F}$ using a 25 ms window and a 10 ms hop. As shown in Figure~\ref{fig:embedding-layer}(a), the audio embedding layer uses three ConvGELU blocks, each consisting of a 2D convolution followed by a GELU activation. These blocks reduce the temporal rate to approximately 25 Hz. We then flatten the frequency and channel dimensions, apply the first projection, and add a sinusoidal temporal embedding. A second projection maps the features to the backbone dimension:
\begin{equation}
\mathbf{x}_{a} = \mathrm{Proj}_{2}\!\left(\mathrm{Proj}_{1}\!\left(\mathrm{Flatten}(\mathrm{ConvGELU}_{1:3}(\mathbf{F}))\right) + \mathbf{P}_{a}\right),
\end{equation}
where $\mathbf{P}_{a}$ is the 1D sinusoidal embedding, and $\mathbf{x}_{a}\in\mathbb{R}^{N_a\times d}$ contains $N_a$ audio tokens of dimension $d$.

\noindent\textbf{Patch embedding.} As shown in Figure~\ref{fig:embedding-layer}(b), an image or video frame $\mathbf{I}$ is converted into visual tokens with two convolutional layers and two-dimensional rotary position embedding~\cite{diao2026neo,diao2026neoov}:
\begin{equation}
\mathbf{x}_{v}=\mathrm{Conv}_{2}\!\left(\mathrm{ConvGELU}_{1}(\mathbf{I}) + \mathbf{P}_{v}\right),
\end{equation}
where $\mathbf{P}_{v}$ denotes 2D RoPE embeddings, and the flattened sequence $\mathbf{x}_{v}\in\mathbb{R}^{N_v\times d}$ contains $N_v$ visual tokens of dimension $d$. The two convolutions have strides of 16 and 2, respectively, yielding one token per $32\times32$ image region.

\noindent\textbf{Word embedding.} The text input $T$ is converted into text token embeddings using the original LLM tokenizer:
\begin{equation}
\mathbf{x}_{t} = \mathrm{Tokenizer}(T),
\end{equation}
where $\mathbf{x}_{t}\in\mathbb{R}^{N_t\times d}$ contains $N_t$ text tokens of dimension $d$.

\begin{figure}[t]
    \centering
    \input{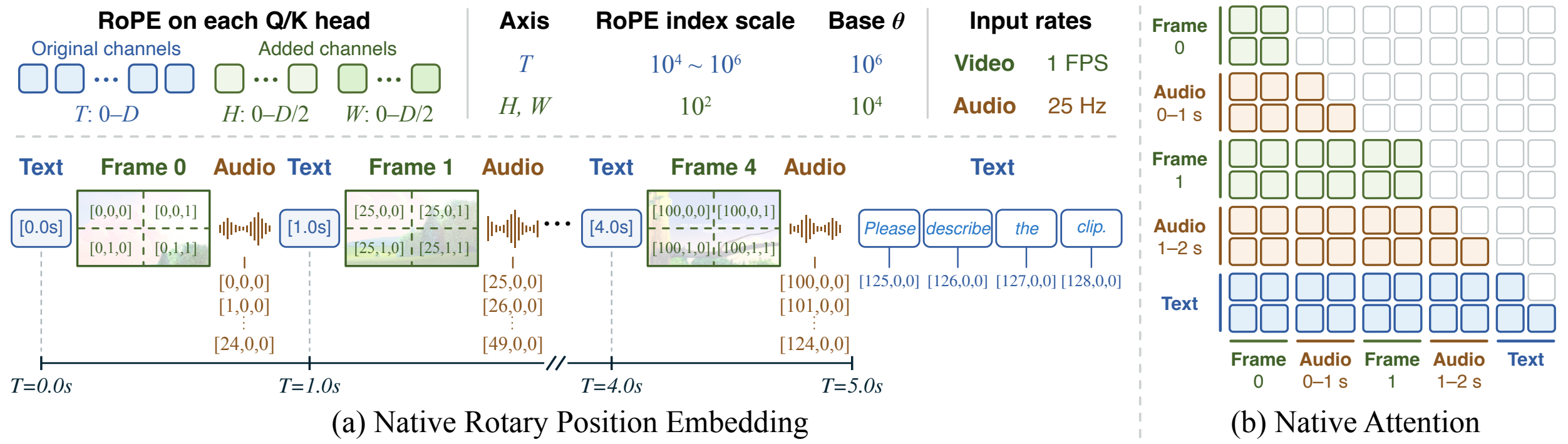}
    \caption{\textbf{Native RoPE and native attention in NEO-Omni.} (a) Native RoPE rotates queries and keys so their dot products encode content and relative position. In each head, $t$ controls the rotation of the original $D$ channels, while $h$ and $w$ each control a separate group of $D/2$ added channels. Each frame shares $t$ with its segment's first audio token. (b) Colored cells show which keys (columns) each query (row) can attend to. Attention is bidirectional within each image or video frame and causal elsewhere.}
    \label{fig:rope}
\end{figure}

\noindent\textbf{Unified omni-modal serialization.} NEO-Omni supports text, image, video, audio, and audio-video inputs:

\noindent\textit{(1) Audio-only input.} A global textual prefix $\mathbf{p}_{a}$ describes the duration, token count, and audio token rate. The audio token count scales with duration, and the tokens are grouped into $K$ successive segments of up to one second, each preceded by a textual timestamp and enclosed by audio boundary tokens:
\begin{equation}
\mathbf{X}_{a}=[\mathbf{p}_{a},\,[\tau_1]:\mediatoken{<audio>}\,\mathbf{x}_{a,1}\,\mediatoken{</audio>},\,\ldots,\,[\tau_K]:\mediatoken{<audio>}\,\mathbf{x}_{a,K}\,\mediatoken{</audio>},\,\mathbf{x}_{t}],
\end{equation}
where $\mathbf{x}_{a,k}$ denotes the token sequence of the $k$-th audio segment, $\tau_k$ is its starting timestamp, and $\mathbf{x}_{t}$ denotes the text token sequence. The final segment may be shorter than one second.

\noindent\textit{(2) Video-only input.} Following NEO-ov~\cite{diao2026neoov}, we represent a video as a temporally ordered sequence of timestamped frames. Given $K$ sampled frames with timestamps $\tau_1,\ldots,\tau_K$, the video input is serialized as
\begin{equation}
\mathbf{X}_{v}=[\mathbf{p}_{v},\,[\tau_1]:\mediatoken{<img>}\,\mathbf{x}_{v,1}\,\mediatoken{</img>},\,\ldots,\,[\tau_K]:\mediatoken{<img>}\,\mathbf{x}_{v,K}\,\mediatoken{</img>},\,\mathbf{x}_{t}],
\end{equation}
where $\mathbf{p}_{v}$ denotes the video-specific textual prefix and $\mathbf{x}_{v,k}$ denotes the visual token sequence of the $k$-th frame. A single image corresponds to the special case $K=1$ with the video-specific prefix and timestamp omitted.

\noindent\textit{(3) Audio-video input.} A global textual prefix $\mathbf{p}_{av}$ describes the time range, sampled frame count, audio token count, and sampling rates of both streams. As shown in Figure~\ref{fig:rope}(a), to facilitate temporal alignment between audio and video, we interleave each frame with the audio segment that starts at its timestamp:
\begin{equation}
\begin{aligned}
\mathbf{X}_{av}=[\mathbf{p}_{av},\,&[\tau_1]:\mediatoken{<img>}\,\mathbf{x}_{v,1}\,\mediatoken{</img>}\,\mediatoken{<audio>}\,\mathbf{x}_{a,1}\,\mediatoken{</audio>},\,\ldots,\\
&[\tau_K]:\mediatoken{<img>}\,\mathbf{x}_{v,K}\,\mediatoken{</img>}\,\mediatoken{<audio>}\,\mathbf{x}_{a,K}\,\mediatoken{</audio>},\,\mathbf{x}_{t}].
\end{aligned}
\end{equation}

\noindent\textbf{Native rotary position embedding.} As illustrated in Figure~\ref{fig:rope}(a), each token is assigned a three-dimensional position index $(t,h,w)$. For text tokens, $t$ follows their sequential order. For audio and video tokens, $t$ encodes absolute time at a resolution of 40~ms, with each video frame sharing the temporal index of the first audio token in its corresponding segment. Visual tokens within the same image or video frame share $t$ but have distinct spatial coordinates $(h,w)$, whereas audio and text tokens use $h=w=0$.

Following NEO and NEO-ov~\cite{diao2026neo,diao2026neoov}, we expand the query and key vectors in each LLM attention head from $D$ to $2D$ dimensions. Native RoPE uses $t$ to rotate the original $D$ dimensions. We split the added $D$ dimensions equally between height and width, with $h$ and $w$ controlling rotation in $D/2$ dimensions each.

\begin{samepage}
\noindent\textbf{Native attention.} As shown in Figure~\ref{fig:rope}(b), NEO-Omni adopts causal attention across the serialized sequence, with bidirectional attention within each image or video frame. For a query token at position $i$ and a key token at position $j$, the binary attention mask is defined as
\begin{equation}
\mathcal{M}_{ij} =
\begin{cases}
1, & j \leq i,\\
1, & j > i \text{ within the same image or frame},\\
0, & \text{otherwise}.
\end{cases}
\end{equation}
\end{samepage}

\subsection{Training procedure}
\begin{figure}[t]
    \centering
    \includegraphics[width=\linewidth]{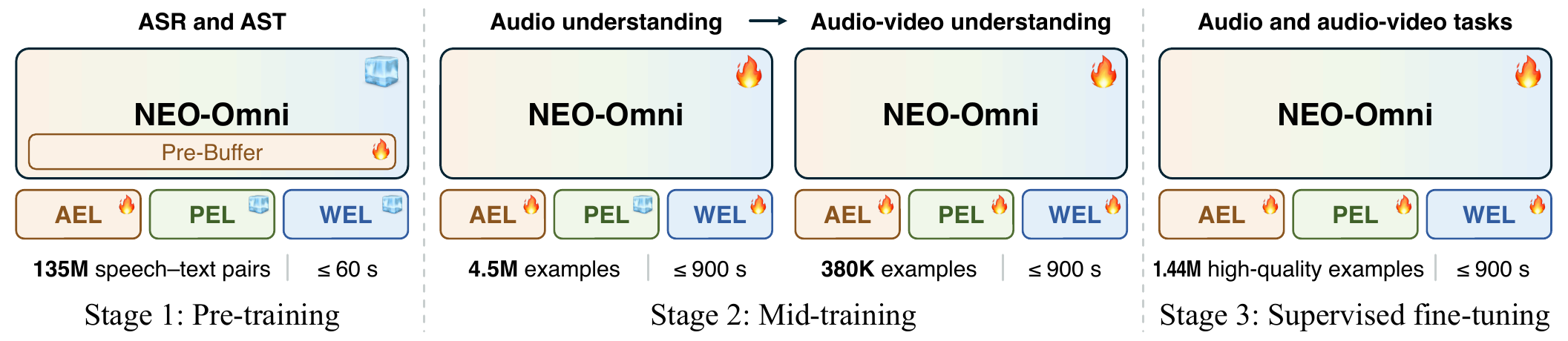}
    \caption{\textbf{Overview of the three-stage training recipe of NEO-Omni.} (1) Pre-training establishes basic speech understanding using large-scale speech-text data. (2) Mid-training first develops general audio understanding and then extends to audio-video understanding. (3) Supervised fine-tuning enhances omni-modal understanding and instruction following using high-quality data.}
    \label{fig:training}
\end{figure}

NEO-Omni is trained progressively through pre-training, mid-training, and supervised fine-tuning. We summarize the data composition and trainable modules below (see Appendices~\ref{sec:appendix-training-data} and~\ref{sec:appendix-training-hyperparameters} for details).

\noindent\textbf{Stage 1: Pre-training.} This stage establishes basic speech understanding and speech-to-text generation. We use approximately 135M automatic speech recognition (ASR) and automatic speech translation (AST) examples, totaling 320K hours, with durations of up to 60 seconds per example. Major datasets include LibriSpeech~\cite{panayotov2015librispeech} and WenetSpeech~\cite{zhang2022wenetspeech} for ASR, and GigaST~\cite{ye2023gigast} and CoVoST~\cite{wang2020covost,wang2021covost2} for AST. We also mix in 3M image-text, text-only, and video-text examples. We train only the audio embedding layer and the pre-buffer.

\noindent\textbf{Stage 2: Mid-training.} (1) We first develop general audio understanding using 4.5M examples totaling approximately 18K hours, with durations of up to 900 seconds per example. Speech, environmental sounds, and music account for 59\%, 18\%, and 23\% of the data, respectively, while captioning, question answering, and classification account for 50\%, 40\%, and 10\%, respectively. Representative datasets include Clotho-AQA~\cite{lipping2022clothoaqa}, AudioCaps~\cite{kim2019audiocaps}, and MusicQA~\cite{liu2024mullama}. We also mix in 400K image-text, text-only, and video-text examples. During this stage, the audio embedding layer, word embedding layer, pre-buffer, and post-LLM are optimized. (2) We then extend training to audio-visual understanding with 380K audio-video examples totaling approximately 16K hours, with durations of up to 900 seconds per example. Representative datasets include FineVideo~\cite{farre2024finevideo}, AVQA~\cite{yang2022avqa}, and MUSIC-AVQA~\cite{li2022musicavqa}. Captioning and question answering account for 10\% and 90\% of the data, respectively. Video inputs contain up to 256 sampled frames. We further mix in 130K image-text, text-only, and video-text examples, and optimize all model parameters.

\noindent\textbf{Stage 3: Supervised fine-tuning.} Finally, we refine the model on 1.44M high-quality audio and audio-visual understanding examples totaling approximately 10K hours, with durations of up to 900 seconds per example, including 100K image-text, text-only, and video-text examples. All model parameters are optimized during this stage.

\section{Experiments}

\subsection{Implementation details}
We train NEO-Omni on four nodes, each equipped with eight 80 GB GPUs. We use the AdamW optimizer~\cite{loshchilov2019adamw}. During multimodal training, we apply cosine learning-rate decay with a warm-up ratio of 0.03. During pre-training, the peak learning rates for the audio embedding layer and pre-buffer are $5\times10^{-4}$ and $8\times10^{-5}$, respectively. For both mid-training and supervised fine-tuning, the peak learning rate is $5\times10^{-5}$. The 2B and 9B variants use Qwen3-1.7B and Qwen3-8B~\cite{yang2025qwen3} as their language backbones, respectively. We inherit pretrained weights from NEO-ov~\cite{diao2026neoov} for all modules except the audio embedding layer, which is randomly initialized. The pre-buffer consists of 12 layers in the 2B model and 6 layers in the 9B model. The native RoPE base frequencies $\theta_T$, $\theta_H$, and $\theta_W$ are set to $10^6$, $10^4$, and $10^4$, respectively. See Appendix~\ref{sec:appendix-model-configuration} for model configuration and Appendix~\ref{sec:appendix-training-hyperparameters} for training hyperparameters.
\subsection{Main results}
We evaluate NEO-Omni on audio understanding, audio-video understanding, and automatic speech recognition (ASR) benchmarks. We compare both variants with leading modular and encoder-free omni-modal and audio-language models. We compute the average score across the 4 audio and 6 audio-video benchmarks by weighting each benchmark equally. See Appendix~\ref{sec:appendix-evaluation-details} for evaluation details and Appendix~\ref{sec:subset-results} for subset results and additional vision-to-text and text-to-text evaluations.

\noindent\textbf{Audio understanding.} Table~\ref{tab:audio-understanding} reports results for audio perception and reasoning on MMAU~\cite{sakshi2025mmau}, MMAU-Pro~\cite{kumar2026mmaupro}, and MMAR~\cite{ma2025mmar}, and for spoken-language understanding on MMSU~\cite{wang2025mmsu}.
\begin{table}[t]
\centering
\caption{\textbf{Comparison with existing omni-modal and audio models on audio understanding benchmarks.} Size excludes speech-decoder parameters. Best and second-best results within each model group are in \textbf{bold} and \underline{underlined}, respectively. $^{\dagger}$ marks results reproduced by us.}
\label{tab:audio-understanding}
\definecolor{ourscyan}{RGB}{232,248,248}
\setlength{\tabcolsep}{0pt}
\fontsize{8}{10}\selectfont
\begin{tabular}{@{}p{0.29\linewidth}>{\centering\arraybackslash}p{0.060\linewidth}%
  *{4}{>{\centering\arraybackslash}p{0.1625\linewidth}}@{}}
\toprule
& & \multicolumn{4}{c}{\textbf{Audio understanding}} \\
\cmidrule(lr){3-6}
\textbf{Model} & \textbf{Size} & \textbf{MMAU} & \textbf{MMAU-Pro} & \textbf{MMAR} & \textbf{MMSU} \\
\modelgroup{6}{Modular omni models}
\modelicon{nvidia}Nemotron 3 Nano Omni 30B-A3B~\cite{nvidia2026nemotron3nanoomni} & 33B & \textbf{77.60} & \underline{60.16}$^{\dagger}$ & \underline{60.70} & \underline{62.60} \\
\modelicon{qwen}Qwen3-Omni-30B-A3B~\cite{xu2025qwen3omni} & 32B & \underline{77.50} & \textbf{61.22} & \textbf{66.40} & \textbf{69.00} \\
\modelicon{openbmb}MiniCPM-o 4.5~\cite{cui2026minicpmo} & 9B & 76.90 & 39.65 & 55.75 & 60.96 \\
\modelicon{nvidia}OmniVinci-9B~\cite{ye2026omnivinci} & 9B & 73.10 & 31.16$^{\dagger}$ & 58.40 & 61.30$^{\dagger}$ \\
\modelicon{qwen}Qwen2.5-Omni-7B~\cite{xu2025qwen25omni} & 9B & 71.50 & 52.20 & 56.70 & 58.10 \\
\modelicon{qwen}Qwen2.5-Omni-3B~\cite{xu2025qwen25omni} & 5B & 69.40 & 46.10 & 53.80 & 56.83 \\
\modelicon{baichuan}Baichuan-Omni-1.5~\cite{li2025baichuan} & 9B & 66.20 & 33.90 & 40.70 & 57.25 \\
\modelgroup{6}{Modular audio models}
\modelicon{kimi}Kimi-Audio-7B~\cite{kimiteam2025kimiaudio} & 9B & 68.20 & 46.60 & 48.00 & 59.78 \\
\modelicon{xiaomi}MiMo-Audio-7B~\cite{xiaomi2025mimoaudio} & 8B & \textbf{74.90} & \textbf{53.35} & \textbf{63.60} & \textbf{61.70} \\
\modelicon{stepfun}Step-Audio 2 mini~\cite{wu2025stepaudio2} & 8B & 72.73 & 47.91 & 55.80 & 57.18 \\
\modelicon{nvidia}Audio Flamingo 3~\cite{ghosh2025audioflamingo3} & 8B & \underline{73.30} & \underline{51.70} & \underline{58.50} & \underline{61.40} \\
\modelgroup{6}{Encoder-free models}
\modelicon{gemma}Gemma 4 12B Unified$^{\dagger}$~\cite{gemmateam2026gemma4} & 12B & 64.80 & 45.38 & \underline{55.40} & \underline{57.58} \\
\modelicon{card}CARD$^{\dagger}$~\cite{kolluri2026card} & 4B & 52.80 & 39.19 & 38.20 & 41.54 \\
\rowcolor{ourscyan}\modelicon{sensenova}NEO-Omni-2B (ours) & 2B & \underline{73.40} & \underline{52.08} & 52.80 & 54.38 \\
\rowcolor{ourscyan}\modelicon{sensenova}NEO-Omni-9B (ours) & 9B & \textbf{75.50} & \textbf{56.27} & \textbf{56.80} & \textbf{59.98} \\
\oursbottomrule
\end{tabular}
\end{table}

\noindent\textit{Comparison with encoder-free models.} NEO-Omni-9B outperforms the larger Gemma 4 12B Unified~\cite{gemmateam2026gemma4} on all 4 benchmarks, with gains of 10.70 and 10.89 points on MMAU and MMAU-Pro, respectively. The compact NEO-Omni-2B also surpasses Gemma 4 12B Unified on MMAU and MMAU-Pro, achieving scores of 73.40 and 52.08, respectively. These comparisons highlight the competitiveness of compact native models against larger encoder-free counterparts.

\noindent\textit{Comparison with modular models.} NEO-Omni-9B achieves 75.50 on MMAU, exceeding MiMo-Audio-7B~\cite{xiaomi2025mimoaudio} (74.90) and approaching MiniCPM-o 4.5~\cite{cui2026minicpmo} (76.90) and the larger Qwen3-Omni-30B-A3B~\cite{xu2025qwen3omni} (77.50). On MMAU-Pro, it scores 56.27, surpassing MiniCPM-o 4.5 and MiMo-Audio-7B by 16.62 and 2.92 points, respectively. It also outperforms Qwen2.5-Omni-7B~\cite{xu2025qwen25omni} and Step-Audio 2 mini~\cite{wu2025stepaudio2} on all 4 benchmarks. These results demonstrate that native omni-modal models can compete with leading modular systems in audio perception and reasoning without a separate pretrained audio encoder.

\noindent\textbf{Audio-video understanding benchmarks.} Table~\ref{tab:audio-video-understanding} reports results for audio-video understanding on Daily-Omni~\cite{zhou2026dailyomni}, Video-Holmes~\cite{cheng2025videoholmes}, WorldSense~\cite{hong2025worldsense}, JointAVBench~\cite{chao2026jointavbench}, and OmniVideoBench~\cite{li2026omnivideobench}, and for multimodal emotion understanding on MER-UniBench~\cite{lian2025affectgpt}.
\begin{table}[t]
\centering
\caption{\textbf{Comparison with existing omni-modal models on audio-video understanding benchmarks.}}
\label{tab:audio-video-understanding}
\definecolor{ourscyan}{RGB}{232,248,248}
\setlength{\tabcolsep}{0pt}
\fontsize{8}{10}\selectfont
\begin{tabular}{@{}p{0.29\linewidth}>{\centering\arraybackslash}p{0.060\linewidth}%
  *{4}{>{\centering\arraybackslash}p{0.100\linewidth}}%
  *{2}{>{\centering\arraybackslash}p{0.125\linewidth}}@{}}
\toprule
& & \multicolumn{6}{c}{\textbf{Audio-video understanding}} \\
\cmidrule(lr){3-8}
\textbf{Model} & \textbf{Size} & \textbf{\shortstack{Daily-\\Omni}} & \textbf{\shortstack{Video\\Holmes}} & \textbf{\shortstack{World\\Sense}} & \textbf{\shortstack{JointAV\\Bench}} & \textbf{\shortstack{OmniVideo\\Bench}} & \textbf{\shortstack{MER-\\UniBench$^{\dagger}$}} \\
\modelgroup{8}{Modular omni models}
\modelicon{nvidia}Nemotron 3 Nano Omni 30B-A3B~\cite{nvidia2026nemotron3nanoomni} & 33B & \underline{74.52} & \underline{55.20}$^{\dagger}$ & \underline{55.20} & \textbf{65.79}$^{\dagger}$ & \underline{42.20} & 66.73 \\
\modelicon{qwen}Qwen3-Omni-30B-A3B~\cite{xu2025qwen3omni} & 32B & 71.85 & 50.40 & 54.00 & 53.10 & \textbf{43.90} & \underline{68.74} \\
\modelicon{openbmb}MiniCPM-o 4.5~\cite{cui2026minicpmo} & 9B & \textbf{80.20} & \textbf{64.30} & \textbf{55.70} & \underline{60.00} & 36.90 & \textbf{69.44} \\
\modelicon{nvidia}OmniVinci-9B~\cite{ye2026omnivinci} & 9B & 66.50 & 43.70 & 48.23 & 58.71$^{\dagger}$ & 32.10 & 68.61 \\
\modelicon{bytedance}video-SALMONN 2+ (7B)~\cite{tang2025videosalmonn2} & 9B & 71.80 & 46.90 & 50.90 & 46.70 & 37.40 & 60.53 \\
\modelicon{qwen}Qwen2.5-Omni-7B~\cite{xu2025qwen25omni} & 9B & 62.07 & 39.10 & 45.40 & 56.50 & 29.30 & 65.61 \\
\modelicon{qwen}Qwen2.5-Omni-3B~\cite{xu2025qwen25omni} & 5B & 60.23 & 34.60 & 46.40 & 54.78$^{\dagger}$ & 32.90 & 63.95 \\
\modelicon{baichuan}Baichuan-Omni-1.5~\cite{li2025baichuan} & 9B & 50.00 & 40.94$^{\dagger}$ & 42.50 & 53.77$^{\dagger}$ & 30.70 & 64.42 \\
\modelicon{ola}Ola-7B~\cite{liu2025ola} & 9B & 50.71 & 40.10 & 44.07 & 50.29 & 35.50 & 64.18 \\
\modelicon{videollama}VideoLLaMA2-7B~\cite{cheng2024videollama2} & 9B & 35.17 & 35.20 & 25.40 & 46.80 & 29.20 & 60.95 \\
\modelgroup{8}{Encoder-free omni models}
\modelicon{gemma}Gemma 4 12B Unified$^{\dagger}$~\cite{gemmateam2026gemma4} & 12B & 60.23 & 44.42 & 39.66 & 41.96 & 28.60 & 63.20 \\
\rowcolor{ourscyan}\modelicon{sensenova}NEO-Omni-2B (ours) & 2B & \underline{70.68} & \underline{56.23} & \underline{45.62} & \underline{56.89} & \underline{36.20} & \underline{71.57} \\
\rowcolor{ourscyan}\modelicon{sensenova}NEO-Omni-9B (ours) & 9B & \textbf{73.18} & \textbf{56.61} & \textbf{45.68} & \textbf{62.25} & \textbf{37.60} & \textbf{73.15} \\
\oursbottomrule
\end{tabular}
\end{table}

\noindent\textit{Comparison with encoder-free models.} Both NEO-Omni-2B and NEO-Omni-9B outperform Gemma 4 12B Unified~\cite{gemmateam2026gemma4} on all 6 benchmarks despite their smaller model sizes. NEO-Omni-9B achieves gains of 12.95, 20.29, and 9.00 points on Daily-Omni, JointAVBench, and OmniVideoBench, respectively. The compact 2B variant also delivers improvements of 11.81 and 14.93 points on Video-Holmes and JointAVBench, respectively, demonstrating that strong audio-video understanding can emerge within a compact native backbone.

\noindent\textit{Comparison with modular models.} On MER-UniBench, NEO-Omni-9B and NEO-Omni-2B rank first and second among the models in Table~\ref{tab:audio-video-understanding}, scoring 73.15 and 71.57, respectively. They surpass MiniCPM-o 4.5~\cite{cui2026minicpmo}, the strongest modular baseline on this benchmark, by 3.71 and 2.13 points, respectively. NEO-Omni-9B also surpasses MiniCPM-o 4.5 on JointAVBench (62.25 vs.\ 60.00) and OmniVideoBench (37.60 vs.\ 36.90). Compared with the larger Qwen3-Omni-30B-A3B~\cite{xu2025qwen3omni}, NEO-Omni-9B performs better on 4 of the 6 benchmarks, with gains of 1.33, 6.21, 9.15, and 4.41 points on Daily-Omni, Video-Holmes, JointAVBench, and MER-UniBench, respectively. The 2B variant also surpasses Qwen3-Omni-30B-A3B on the latter 3 by 5.83, 3.79, and 2.83 points, respectively. Both variants outperform Qwen2.5-Omni-7B~\cite{xu2025qwen25omni} on all 6 benchmarks. These results highlight the competitiveness of native omni-modal models against leading modular systems, including those with substantially more total parameters.

\begin{table}[t]
\centering
\caption{\textbf{Comparison with existing omni-modal and audio models on ASR benchmarks.} Results are reported as WER (\%) for LibriSpeech and FLEURS English, and CER (\%) for WenetSpeech and FLEURS Chinese; lower is better.}
\label{tab:asr}
\definecolor{ourscyan}{RGB}{232,248,248}
\setlength{\tabcolsep}{0pt}
\fontsize{8}{10}\selectfont
\begin{tabular}{@{}p{0.29\linewidth}>{\centering\arraybackslash}p{0.074\linewidth}%
  *{6}{>{\centering\arraybackslash}p{0.106\linewidth}}@{}}
\toprule
& & \multicolumn{2}{c}{\textbf{LibriSpeech}} & \multicolumn{2}{c}{\textbf{WenetSpeech}} & \multicolumn{2}{c}{\textbf{FLEURS}} \\
\cmidrule(lr){3-4}\cmidrule(lr){5-6}\cmidrule(lr){7-8}
\textbf{Model} & \textbf{Size} & \textbf{test-clean} & \textbf{test-other} & \textbf{test net} & \textbf{test meeting} & \textbf{Chinese test} & \textbf{English test} \\
\modelgroup{8}{Modular omni models}
\modelicon{nvidia}Nemotron 3 Nano Omni 30B-A3B~\cite{nvidia2026nemotron3nanoomni} & 33B & 1.6 & 3.0 & 126.3$^{\dagger}$ & 165.4$^{\dagger}$ & 142.9$^{\dagger}$ & \underline{3.4}$^{\dagger}$ \\
\modelicon{qwen}Qwen3-Omni-30B-A3B~\cite{xu2025qwen3omni} & 32B & \textbf{1.2} & \textbf{2.5} & \textbf{5.0}$^{\dagger}$ & \underline{6.5}$^{\dagger}$ & 5.4$^{\dagger}$ & \textbf{2.7} \\
\modelicon{openbmb}MiniCPM-o 4.5~\cite{cui2026minicpmo} & 9B & \underline{1.4} & \underline{2.8} & \underline{5.9} & \textbf{5.7} & 4.3$^{\dagger}$ & 4.2$^{\dagger}$ \\
\modelicon{qwen}Qwen2.5-Omni-7B~\cite{xu2025qwen25omni} & 9B & 1.8 & 3.4 & \underline{5.9} & 7.7 & \textbf{3.0} & 4.1 \\
\modelicon{qwen}Qwen2.5-Omni-3B~\cite{xu2025qwen25omni} & 5B & 2.2 & 4.5 & 6.3 & 8.1 & \underline{3.2} & 5.4 \\
\modelgroup{8}{Modular audio models}
\modelicon{kimi}Kimi-Audio-7B~\cite{kimiteam2025kimiaudio} & 9B & \textbf{1.3} & \textbf{2.4} & \underline{5.7}$^{\dagger}$ & \underline{6.3}$^{\dagger}$ & \underline{5.4}$^{\dagger}$ & \underline{4.4} \\
\modelicon{xiaomi}MiMo-Audio-7B~\cite{xiaomi2025mimoaudio} & 8B & 3.5 & 16.8$^{\dagger}$ & 58.8$^{\dagger}$ & 11.2$^{\dagger}$ & 17.9$^{\dagger}$ & 4.8$^{\dagger}$ \\
\modelicon{stepfun}Step-Audio 2 mini~\cite{wu2025stepaudio2} & 8B & \textbf{1.3} & \underline{2.9} & \textbf{4.8} & \textbf{4.9} & \textbf{2.5} & \textbf{3.1} \\
\modelicon{nvidia}Audio Flamingo 3~\cite{ghosh2025audioflamingo3} & 8B & \underline{1.6} & 3.1 & 46.2$^{\dagger}$ & 78.7$^{\dagger}$ & 28.3$^{\dagger}$ & 4.8$^{\dagger}$ \\
\modelgroup{8}{Encoder-free omni models}
\modelicon{gemma}Gemma 4 12B Unified$^{\dagger}$~\cite{gemmateam2026gemma4} & 12B & \underline{4.3} & \textbf{8.4} & 107.4 & 150.6 & 56.0 & \textbf{5.7} \\
\rowcolor{ourscyan}\modelicon{sensenova}NEO-Omni-2B (ours) & 2B & 6.1 & 17.0 & \underline{30.8} & \underline{34.1} & \underline{41.9} & 21.4 \\
\rowcolor{ourscyan}\modelicon{sensenova}NEO-Omni-9B (ours) & 9B & \textbf{4.1} & \underline{13.1} & \textbf{21.5} & \textbf{23.9} & \textbf{12.2} & \underline{16.6} \\
\oursbottomrule
\end{tabular}
\end{table}

\noindent\textbf{ASR benchmarks.} Table~\ref{tab:asr} reports results on LibriSpeech test-clean and test-other~\cite{panayotov2015librispeech}, WenetSpeech test net and test meeting~\cite{zhang2022wenetspeech}, and FLEURS (Chinese and English)~\cite{conneau2023fleurs}.

Both NEO-Omni variants achieve lower CER than Gemma 4 12B Unified on the 3 Chinese test sets. On the English test sets, both variants have higher WER, except on LibriSpeech test-clean, where NEO-Omni-9B achieves a slightly lower WER than Gemma 4 12B Unified (4.1\% vs.\ 4.3\%). A substantial gap remains between the evaluated encoder-free models and the strongest modular models in speech recognition.

\FloatBarrier
\subsection{Ablation studies}
\begin{figure}[t]
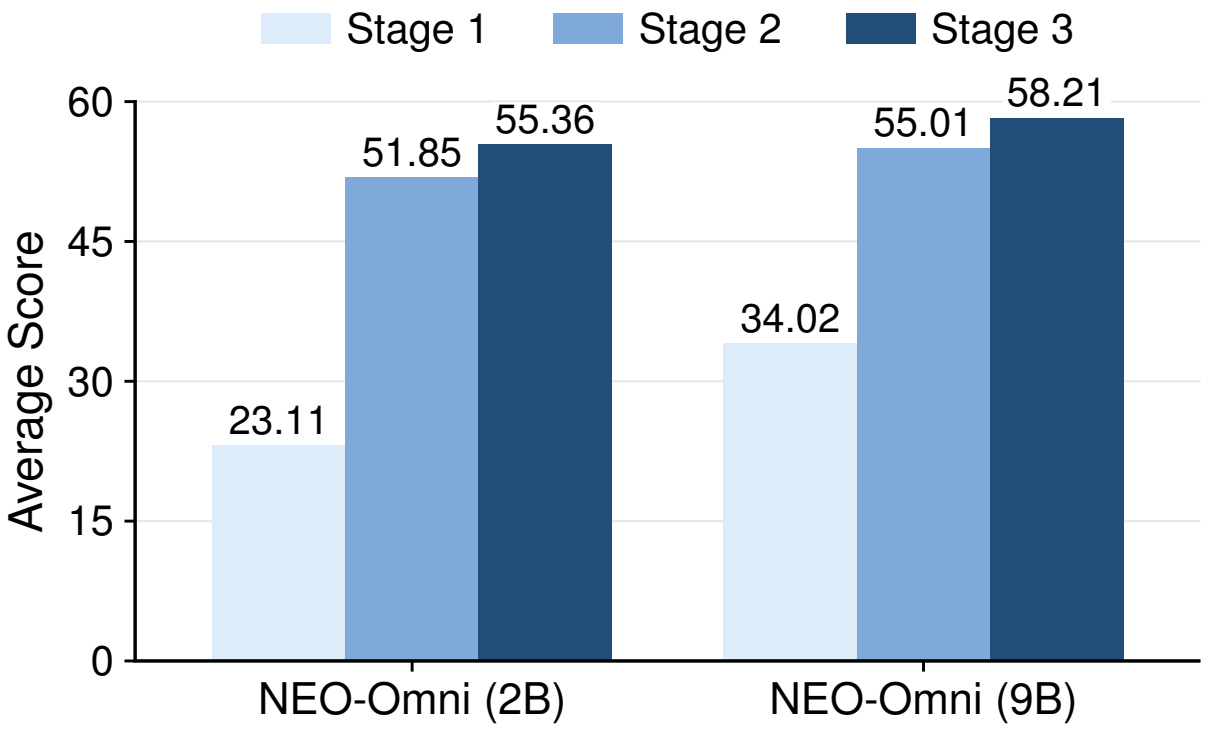

    \input{fig/score_bars}%
    \centering
    \begin{minipage}[t]{0.48\linewidth}
        \centering
        \captionsetup{type=figure,justification=justified}
        \neoTrainingBars
        \caption{\textbf{Performance across training stages.} Each bar shows the mean score of NEO-Omni-2B or NEO-Omni-9B across 9 audio and audio-video understanding benchmarks.}
        \label{fig:ablation}
    \end{minipage}\hfill
    \begin{minipage}[t]{0.48\linewidth}
        \centering
        \captionsetup{type=figure,justification=justified}
        \input{A_fig/native_vs_encoder}
    \end{minipage}
\end{figure}

\noindent\textbf{Performance improvements across stages.} Figure~\ref{fig:ablation} shows the average score across a fixed set of 9 audio and audio-video understanding benchmarks for the 2B and 9B variants of NEO-Omni. Both variants improve consistently across stages. The largest gains occur during mid-training, with average scores increasing by 28.74 and 20.99 points for the 2B and 9B variants, respectively. The final models achieve average scores of 55.36 and 58.21, a further improvement of 3.51 and 3.20 points over their respective mid-training checkpoints. These results suggest that the progressive training recipe effectively strengthens audio and audio-video understanding across model scales.

\noindent\textbf{Native pre-buffer versus encoder-based modeling.} Starting from NEO-ov-2B~\cite{diao2026neoov}, we compare our native pre-buffer design with an encoder-based alternative that uses the Whisper large-v3 encoder architecture and a projection layer, both initialized from scratch. As shown in Figure~\ref{fig:native-vs-encoder}, the native design outperforms the encoder-based alternative on all 3 audio understanding and audio-video understanding benchmarks, with gains of 4.70, 9.28, and 4.54 points on MMAU, Daily-Omni, and WorldSense, respectively.

\begin{table}[!ht]
\centering
\caption{\textbf{Effect of test-time video sampling on audio-video understanding.} Each setting specifies the sampling rate (FPS) and maximum frame count, with 1/256 as the default. The highest accuracy (\%) for each model on each benchmark is in \textbf{bold}.}
\label{tab:video-sampling}
\setlength{\tabcolsep}{0pt}
\fontsize{8}{10}\selectfont
\begin{tabular}{@{}p{0.16\linewidth}*{12}{>{\centering\arraybackslash}p{0.07\linewidth}}@{}}
\toprule
& \multicolumn{4}{c}{\textbf{Daily-Omni}} & \multicolumn{4}{c}{\textbf{WorldSense}} & \multicolumn{4}{c}{\textbf{JointAVBench}} \\
\cmidrule(lr){2-5}\cmidrule(lr){6-9}\cmidrule(lr){10-13}
\textbf{Model} & \textbf{0.5/128} & \textbf{1/256} & \textbf{2/256} & \textbf{2/512}
  & \textbf{0.5/128} & \textbf{1/256} & \textbf{2/256} & \textbf{2/512}
  & \textbf{0.5/128} & \textbf{1/256} & \textbf{2/256} & \textbf{2/512} \\
\midrule
\modelicon{sensenova}NEO-Omni-2B & 67.34 & 70.68 & \textbf{72.01} & \textbf{72.01}
  & 44.29 & 45.62 & \textbf{45.90} & \textbf{45.90}
  & 55.94 & 56.89 & \textbf{57.20} & 56.82 \\
\modelicon{sensenova}NEO-Omni-9B & 70.68 & 73.18 & \textbf{73.68} & \textbf{73.68}
  & 45.59 & 45.68 & 45.46 & \textbf{45.90}
  & 61.20 & 62.25 & \textbf{62.67} & 62.32 \\
\bottomrule
\end{tabular}
\end{table}

\noindent\textbf{Test-time video sampling.} Table~\ref{tab:video-sampling} compares 4 sampling settings on Daily-Omni, WorldSense, and JointAVBench. Reducing the sampling rate from 1 to 0.5 FPS and the frame limit from 256 to 128 lowers accuracy on all 3 benchmarks for both variants. With the frame limit fixed at 256, increasing the sampling rate from 1 to 2 FPS improves average accuracy by 0.65 and 0.23 points for the 2B and 9B variants, respectively. At 2 FPS, raising the limit to 512 frames yields no consistent gains.

\FloatBarrier
\section{Related work}

\noindent\textbf{Modular multimodal models.} A common approach to omni-modal understanding is to connect separate \emph{pretrained} audio and visual encoders to a shared language backbone~\cite{li2025baichuan,cui2026minicpmo}. Video-LLaMA~\cite{zhang2023videollama} and VITA~\cite{fu2024vita} use modality-specific Q-Formers and MLPs, respectively, to map encoder outputs into the backbone's embedding space. Several models interleave the projected audio and visual tokens in temporal order and leave fusion to the backbone~\cite{sun2025videosalmonno1,longcat2025omni,ye2026omnivinci,ghosh2026avflamingo}. In video-SALMONN~\cite{sun2024videosalmonn}, a shared multi-resolution Q-Former fuses the two streams before they reach the backbone. During pretraining, Qwen3-VL~\cite{bai2025qwen3vl} and the Qwen-Omni family~\cite{xu2025qwen25omni,xu2025qwen3omni,qwenteam2026qwen35omni} first align their encoders with a frozen language backbone and then jointly optimize all components. InternVL3~\cite{zhu2025internvl3} and Kimi K3~\cite{kimiteam2026kimik3} both adopt \emph{native multimodal pretraining} while retaining a dedicated vision encoder. InternVL3 initializes this encoder with pretrained weights, whereas Kimi K3 trains it from scratch alongside its language backbone. Even when trained jointly, separate encoders may discard fine-grained cues before cross-modal fusion.

\noindent\textbf{Encoder-free multimodal models.}  EVE and HoVLE~\cite{diao2024eve,tao2025hovle} embed image patches and words for joint processing, while EVEv2 and Mono-InternVL~\cite{diao2025evev2,luo2025monointernvl,luo2025monointernvl15} introduce vision-specific parameters within the backbone. NEO~\cite{diao2026neo} introduces native attention and rotary position embeddings for images and text. NEO-ov~\cite{diao2026neoov} extends these primitives to multiple images and videos. In parallel, Mel-LLM~\cite{fan2026melllm} projects Mel spectrogram patches directly into a language model for speech understanding, while CARD~\cite{kolluri2026card} uses distillation to enable audio captioning without an audio encoder at inference. Gemma 4 12B Unified and the Inkling family~\cite{gemmateam2026gemma4,thinkingmachines2026inkling} bring audio, vision, and text into a shared backbone. A key challenge is to relate sounds to visual events while preserving fine-grained audio timing and the spatial structure of each frame. NEO-Omni interleaves each frame with its corresponding audio segment. Its extension of Native RoPE places both streams on a shared timeline and preserves the two-dimensional coordinates of visual patches.

\section{Conclusion}

We introduce NEO-Omni, a native omni-modal model that unifies audio, vision, and language within a single monolithic backbone. With lightweight modality embeddings and shared native multimodal primitives, NEO-Omni jointly learns representations and cross-modal interactions without separate pretrained audio or visual encoders. We extend Native RoPE to audio and audio-video inputs and combine absolute temporal indexing with time-interleaved serialization to align sound and visual content on a shared timeline. Extensive experiments demonstrate that NEO-Omni achieves strong performance on audio and audio-video understanding. NEO-Omni outperforms existing encoder-free baselines while remaining competitive with larger, leading modular models. Our work highlights a promising path toward native, unified, and general-purpose omni-modal understanding.

\clearpage
\beginappendix
\section{Additional implementation details}
\label{sec:additional-implementation-details}

\subsection{Model configuration}
\label{sec:appendix-model-configuration}

\noindent\textbf{Audio embedding layer.} The audio embedding layer uses three 2D convolutions with $3\times3$ kernels, padding of 1, and 480 output channels per layer. The strides are $(2,2)$, $(2,2)$, and $(2,1)$ in (frequency, time) order. Flattening the channel and frequency dimensions yields 7680 features per time step, which $\mathrm{Proj}_{1}$ maps to 1280 dimensions. After adding the sinusoidal positional embedding, $\mathrm{Proj}_{2}$ applies a two-layer projection of dimensions $1280\rightarrow1280\rightarrow d$ with GELU between the layers. Here, $d=2048$ and $d=4096$ for NEO-Omni-2B and NEO-Omni-9B, respectively.

\subsection{Training data}
\label{sec:appendix-training-data}

\begin{figure}[t]
    \centering
    \includegraphics[width=\linewidth]{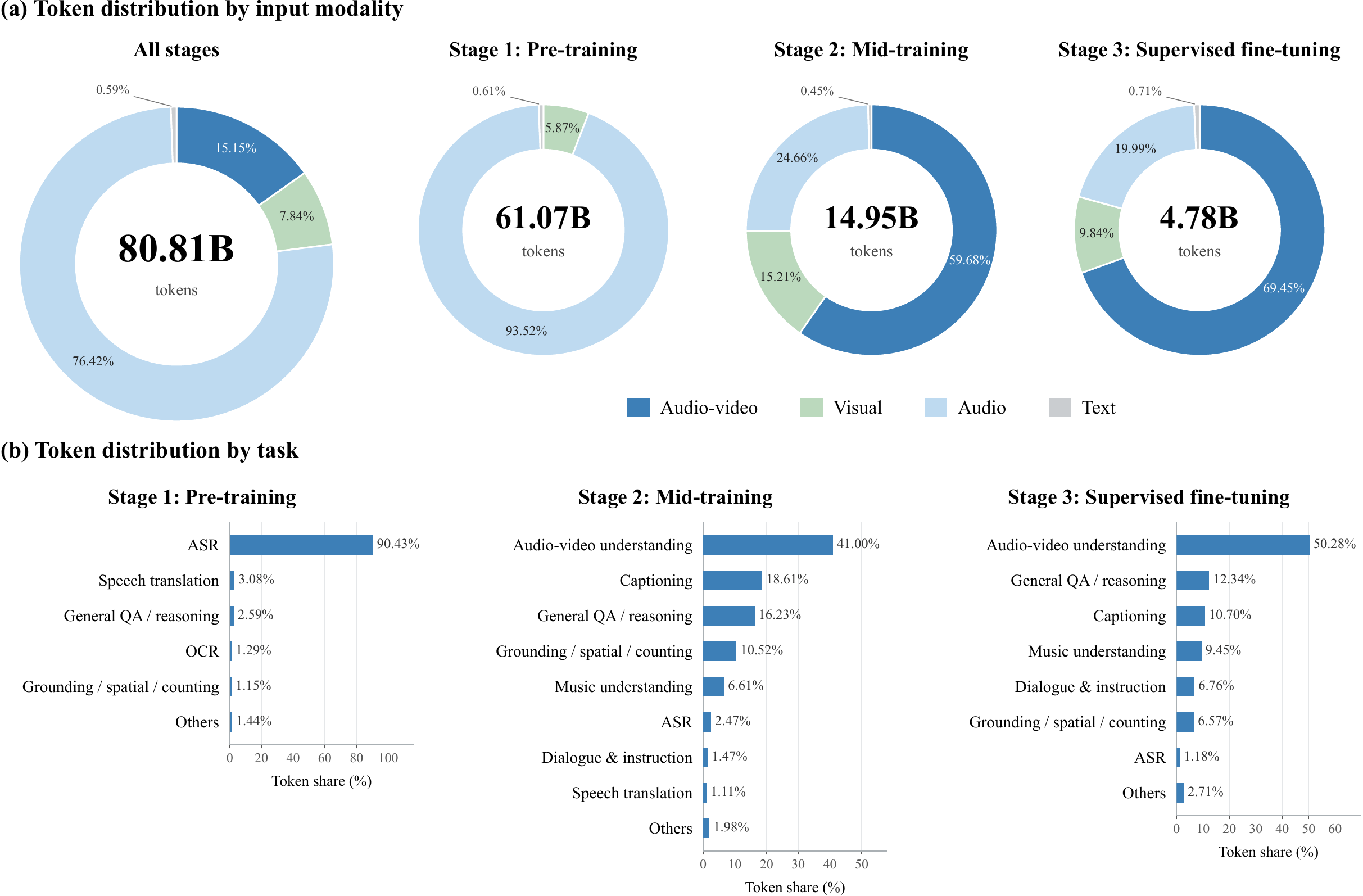}
    \caption{\textbf{Training data composition of NEO-Omni.}}
    \label{fig:training-data}
\end{figure}

Figure~\ref{fig:training-data} summarizes the modality and task distributions of our training data. Across the three stages, the complete data mixtures comprise 146,133,928 examples and an estimated 80.81B tokens. We estimate the full sequence length of each example, including the input media, text instructions, and response, and count each example once regardless of repeated sampling during training.

\noindent\textbf{Pre-training stage.} We use approximately 135M ASR and AST examples to establish acoustic-to-linguistic alignment. ASR provides transcription supervision for learning speech representations, while AST introduces cross-lingual semantic supervision. These tasks account for 90.43\% and 3.08\% of the estimated tokens in this stage, respectively. Alongside speech data, we mix approximately 3M image-text, video-text, and text-only examples to help preserve the visual and linguistic capabilities inherited from NEO-ov~\cite{diao2026neoov} while the pre-buffer adapts to audio inputs. These auxiliary examples cover question answering, OCR, spatial grounding, and textual understanding. Visual and text-only inputs contribute 5.87\% and 0.61\% of the stage's tokens, respectively, within a total of approximately 61.07B tokens.

\noindent\textbf{Mid-training stage.} We first expand general audio understanding using 4.5M examples covering speech, environmental sounds, and music through captioning, question answering, and classification. ASR and AST examples remain in the mixture to maintain basic speech capabilities as task coverage expands. We then introduce approximately 380K audio-video examples to develop joint understanding of sounds and visual events, including their temporal correspondence. Audio-only examples continue to be included during audio-video training, together with auxiliary visual and textual data.

The complete mid-training mixture contains approximately 14.95B tokens. By primary task, audio-video understanding, captioning, and general QA and reasoning account for 41.00\%, 18.61\%, and 16.23\% of these tokens, respectively. Additional tasks include grounding and spatial understanding, counting, music understanding, and dialogue and instruction following. At the input-modality level, audio-video examples constitute 5.50\% of the records and contribute 59.68\% of the tokens.

\noindent\textbf{Supervised fine-tuning stage.} We construct a mixture of 1,441,656 instruction examples to refine audio and audio-video understanding, reasoning, and instruction following. The mixture contains approximately 4.78B tokens. Audio-video, visual, audio, and text-only inputs account for 69.45\%, 9.84\%, 19.99\%, and 0.71\% of the tokens, respectively. By primary task, audio-video understanding accounts for 50.28\% of the tokens, followed by general QA and reasoning (12.34\%) and captioning (10.70\%). We also include music understanding, dialogue and instruction following, spatial reasoning, and speech recognition. Tasks that individually account for less than 1\% of the tokens, including tool use and emotion classification, are grouped under \emph{Others}.

\subsection{Training hyperparameters}
\label{sec:appendix-training-hyperparameters}

\begin{table}[t]
\centering
\caption{\textbf{Training hyperparameters across the three training stages.} lr denotes learning rate.}
\label{tab:training-hyperparameters}
\small
\setlength{\tabcolsep}{4pt}
\renewcommand{\arraystretch}{1.14}
\makeatletter
\renewcommand{\multirowsetup}{\let\strut\@arstrut}
\makeatother
\setlength{\aboverulesep}{0pt}
\setlength{\belowrulesep}{0pt}
\begin{tabular}{l|c|w{c}{65pt}|w{c}{65pt}|c}
\toprule
\multirow{3}{*}{\textbf{Hyperparameter}}
& \multirow[c]{3}{*}{\begin{tabular}[c]{@{}c@{}}\textbf{Stage 1}\\\textbf{Pre-training}\end{tabular}}
& \multicolumn{2}{c|}{\textbf{Stage 2}}
& \multirow[c]{3}{*}{\begin{tabular}[c]{@{}c@{}}\textbf{Stage 3}\\\textbf{Supervised fine-tuning}\end{tabular}} \\
& & \multicolumn{2}{c|}{\textbf{Mid-training}} & \\
\cline{3-4}
& & Audio & Audio-video & \\
\midrule
Max. seq. length (2B) & 81,920 & \multicolumn{3}{c}{69,632} \\
Max. seq. length (9B) & 69,632 & \multicolumn{3}{c}{49,152} \\
\midrule
\multirow{2}{*}{Peak lr}
& Audio embedding layer: $5\times10^{-4}$
& \multicolumn{3}{c}{\multirow{2}{*}{$5\times10^{-5}$}} \\
& pre-buffer: $8\times10^{-5}$ & \multicolumn{3}{c}{} \\
\midrule
\multirow{2}{*}{Min lr}
& Audio embedding layer: $2.5\times10^{-4}$
& \multicolumn{2}{c|}{\multirow{2}{*}{$5\times10^{-6}$}} & \multirow{2}{*}{$5\times10^{-7}$} \\
& pre-buffer: $4\times10^{-5}$ & \multicolumn{2}{c|}{} & \\
\midrule
Weight decay & \multicolumn{4}{c}{0.01} \\
\midrule
Warm-up ratio & \multicolumn{4}{c}{3\%} \\
\midrule
\multirow{2}{*}{Max. video frames}
& \multirow{2}{*}{128} & \multirow{2}{*}{--} & 128 (80\%) & 128 (25\%) \\
& & & 256 (20\%) & 256 (75\%) \\
\midrule
\multirow{2}{*}{Trainable modules}
& Audio embedding layer, & All except patch & \multicolumn{2}{c}{\multirow{2}{*}{All}} \\
& pre-buffer & embedding layer & \multicolumn{2}{c}{} \\
\bottomrule
\end{tabular}
\end{table}

Table~\ref{tab:training-hyperparameters} summarizes the training hyperparameters for NEO-Omni-2B and NEO-Omni-9B. We use dynamic packing for input examples to improve token utilization. During pre-training, separate learning rates are used for the randomly initialized audio embedding layer and the pretrained pre-buffer to accommodate their different initialization states.

We mix video frame-count limits to balance temporal coverage and computational cost. Audio-video mid-training places greater weight on the lower frame limit, whereas supervised fine-tuning increases the proportion of examples with the higher limit to support more detailed temporal modeling.

\subsection{Evaluation details}
\label{sec:appendix-evaluation-details}

For NEO-Omni, we use greedy decoding with \texttt{repetition\_penalty} set to 1.0 on audio understanding and audio-video understanding benchmarks. For ASR benchmarks, we use greedy decoding with \texttt{repetition\_penalty} set to 1.05. During audio-video evaluation, we set \texttt{fps} to 1 by default and sample at most 256 frames per input. We use Qwen2.5-7B-Instruct~\cite{yang2024qwen25} as the judge for MER-UniBench.

We report our own reproduced results for Gemma 4 12B Unified~\cite{gemmateam2026gemma4} and CARD~\cite{kolluri2026card}, prioritizing the inference settings recommended in their official releases. Gemma 4 12B Unified is evaluated in non-thinking mode.

\section{Detailed benchmark results}
\label{sec:subset-results}

\begingroup
\setlength{\intextsep}{6pt}
\renewcommand{\arraystretch}{1.04}
\begin{table}[!ht]
\centering
\caption{\textbf{NEO-Omni results by subset on audio understanding benchmarks.} We group MMAU and MMAR by audio domain, MMAU-Pro by scoring protocol, and MMSU by ability. Mix covers the 335 MMAR questions spanning multiple domains.}
\label{tab:audio-subsets}
\setlength{\tabcolsep}{0pt}
\fontsize{8}{10}\selectfont
\begin{tabular}{@{}p{0.16\linewidth}*{3}{>{\centering\arraybackslash}p{0.060\linewidth}}%
  *{2}{>{\centering\arraybackslash}p{0.075\linewidth}}%
  >{\centering\arraybackslash}p{0.094\linewidth}%
  *{4}{>{\centering\arraybackslash}p{0.060\linewidth}}%
  *{2}{>{\centering\arraybackslash}p{0.088\linewidth}}@{}}
\toprule
& \multicolumn{3}{c}{\textbf{MMAU}} & \multicolumn{3}{c}{\textbf{MMAU-Pro}} & \multicolumn{4}{c}{\textbf{MMAR}} & \multicolumn{2}{c}{\textbf{MMSU}} \\
\cmidrule(lr){2-4}\cmidrule(lr){5-7}\cmidrule(lr){8-11}\cmidrule(lr){12-13}
\textbf{Model} & \textbf{Sound} & \textbf{Music} & \textbf{Speech}
  & \textbf{\shortstack{Closed-\\ended}} & \textbf{\shortstack{Open-\\ended}} & \textbf{\shortstack{Instruction\\following}}
  & \textbf{Speech} & \textbf{Music} & \textbf{Sound} & \textbf{Mix}
  & \textbf{Perception} & \textbf{Reasoning} \\
\midrule
\modelicon{sensenova}NEO-Omni-2B & \textbf{81.38} & \textbf{71.56} & \underline{67.27}
  & \underline{50.87} & \underline{61.80} & \underline{45.98}
  & \underline{56.80} & \underline{48.54} & \underline{48.48} & \underline{54.03}
  & \underline{41.98} & \underline{67.60} \\
\modelicon{sensenova}NEO-Omni-9B & \underline{80.78} & \textbf{71.56} & \textbf{74.17}
  & \textbf{55.23} & \textbf{64.76} & \textbf{50.57}
  & \textbf{57.48} & \textbf{49.03} & \textbf{60.00} & \textbf{59.40}
  & \textbf{47.17} & \textbf{73.64} \\
\bottomrule
\end{tabular}
\end{table}

\begin{table}[!ht]
\centering
\caption{\textbf{NEO-Omni results by subset on audio-video understanding benchmarks.} Daily-Omni covers audio-video event alignment, event sequencing, comparison, context understanding, inference, and reasoning. JointAVBench groups questions by scene type, and OmniVideoBench groups videos by duration in minutes.}
\label{tab:audio-video-subsets}
\setlength{\tabcolsep}{0pt}
\fontsize{8}{10}\selectfont
\begin{tabular}{@{}p{0.155\linewidth}*{13}{>{\centering\arraybackslash}p{0.065\linewidth}}@{}}
\toprule
& \multicolumn{6}{c}{\textbf{Daily-Omni}} & \multicolumn{3}{c}{\textbf{JointAVBench}} & \multicolumn{4}{c}{\textbf{OmniVideoBench}} \\
\cmidrule(lr){2-7}\cmidrule(lr){8-10}\cmidrule(lr){11-14}
\textbf{Model} & \textbf{Align.} & \textbf{Seq.} & \textbf{Comp.} & \textbf{Context} & \textbf{Infer.} & \textbf{Reason.}
  & \textbf{Single} & \textbf{Multi} & \textbf{Full}
  & \boldmath$<1$ & \boldmath$[1,5)$ & \boldmath$[5,10]$ & \boldmath$>10$ \\
\midrule
\modelicon{sensenova}NEO-Omni-2B & \underline{66.39} & \underline{67.32} & \textbf{80.15} & \underline{68.39} & \underline{77.92} & \underline{71.43}
  & \underline{58.55} & \underline{47.28} & \underline{64.71}
  & \textbf{47.27} & \underline{35.76} & \textbf{35.81} & \underline{30.15} \\
\modelicon{sensenova}NEO-Omni-9B & \textbf{71.43} & \textbf{69.61} & \textbf{80.15} & \textbf{68.91} & \textbf{81.17} & \textbf{74.29}
  & \textbf{63.15} & \textbf{56.61} & \textbf{67.16}
  & \underline{46.67} & \textbf{38.95} & \textbf{35.81} & \textbf{31.68} \\
\bottomrule
\end{tabular}
\end{table}

\begin{table}[!ht]
\centering
\caption{\textbf{NEO-Omni results by subset on MER-UniBench.} Mean is the unweighted average of the nine subset scores.}
\label{tab:mer-unibench-subsets}
\setlength{\tabcolsep}{0pt}
\fontsize{8}{10}\selectfont
\begin{tabular}{@{}p{0.16\linewidth}>{\centering\arraybackslash}p{0.11\linewidth}%
  *{3}{>{\centering\arraybackslash}p{0.075\linewidth}}%
  >{\centering\arraybackslash}p{0.105\linewidth}%
  *{5}{>{\centering\arraybackslash}p{0.08\linewidth}}@{}}
\toprule
& \multicolumn{1}{c}{\textbf{Fine (EW-F1)}}
  & \multicolumn{4}{c}{\textbf{Basic emotion (hit rate)}}
  & \multicolumn{4}{c}{\textbf{Sentiment analysis (weighted F1)}} & \\
\cmidrule(lr){2-2}\cmidrule(lr){3-6}\cmidrule(lr){7-10}
\textbf{Model} & \textbf{OV-MERD+} & \textbf{MER23} & \textbf{MER24} & \textbf{MELD} & \textbf{IEMOCAP}
  & \textbf{MOSI} & \textbf{MOSEI} & \textbf{SIMS} & \textbf{SIMSv2} & \textbf{Mean} \\
\midrule
\modelicon{sensenova}NEO-Omni-2B & \underline{55.74}
  & \textbf{79.41} & \textbf{84.29} & \textbf{68.39} & \textbf{65.18}
  & \underline{78.62} & \underline{59.89} & \underline{76.71} & \underline{75.91} & \underline{71.57} \\
\modelicon{sensenova}NEO-Omni-9B & \textbf{56.93}
  & \underline{75.10} & \underline{79.72} & \underline{56.27} & \underline{62.80}
  & \textbf{80.43} & \textbf{81.35} & \textbf{84.76} & \textbf{80.99} & \textbf{73.15} \\
\bottomrule
\end{tabular}
\end{table}

\noindent\textbf{Vision and text benchmarks.} Table~\ref{tab:vision-and-text} reports results for vision-to-text on ChartQA~\cite{masry2022chartqa}, TextVQA~\cite{singh2019textvqa}, Video-MME~\cite{fu2025videomme}, and AI2D~\cite{kembhavi2016ai2d}, and text-to-text on \mbox{MMLU-Redux}~\cite{gema2025mmluredux}, GSM8K~\cite{cobbe2021gsm8k}, and GPQA-Diamond (GPQA-D)~\cite{rein2023gpqa}.
\begin{table}[!ht]
\centering
\caption{\textbf{Comparison of vision-language and omni-modal models on vision-to-text and text-to-text benchmarks.}}
\label{tab:vision-and-text}
\definecolor{ourscyan}{RGB}{232,248,248}
\setlength{\tabcolsep}{0pt}
\fontsize{8}{10}\selectfont
\begin{tabular}{@{}p{0.25\linewidth}>{\centering\arraybackslash}p{0.06\linewidth}%
  *{2}{>{\centering\arraybackslash}p{0.10\linewidth}}%
  >{\centering\arraybackslash}p{0.12\linewidth}%
  >{\centering\arraybackslash}p{0.065\linewidth}%
  >{\centering\arraybackslash}p{0.135\linewidth}%
  *{2}{>{\centering\arraybackslash}p{0.085\linewidth}}@{}}
\toprule
& & \multicolumn{4}{c}{\textbf{Vision-to-text}} & \multicolumn{3}{c}{\textbf{Text-to-text}} \\
\cmidrule(lr){3-6}\cmidrule(lr){7-9}
\textbf{Model} & \textbf{Size} & \textbf{ChartQA} & \textbf{TextVQA} & \textbf{\mbox{Video-MME}} & \textbf{AI2D} & \textbf{\mbox{MMLU-Redux}} & \textbf{GSM8K} & \textbf{\mbox{GPQA-D}} \\
\modelgroup{9}{Modular models}
\modelicon{qwen}Qwen3-Omni-30B-A3B~\cite{xu2025qwen3omni} & 32B & 86.8 & 84.1 & \underline{70.5} & 85.2 & \textbf{86.6} & \textbf{98.0} & \textbf{65.3} \\
\modelicon{openbmb}MiniCPM-o 4.5~\cite{cui2026minicpmo} & 9B & - & 83.8 & 70.4 & \textbf{87.6} & 72.5 & \underline{94.5} & - \\
\modelicon{qwen}Qwen2.5-Omni-7B~\cite{xu2025qwen25omni} & 9B & 85.3 & \underline{84.4} & 64.3 & 83.2 & 71.0 & 88.7 & 31.8 \\
\modelicon{qwen}Qwen2.5-Omni-3B~\cite{xu2025qwen25omni} & 5B & 82.8 & 79.8 & 62.0 & 79.5 & 60.9 & 82.6 & 24.5 \\
\modelicon{qwen}Qwen3-VL-8B~\cite{bai2025qwen3vl} & 9B & \textbf{89.6} & 82.9 & \textbf{71.4} & \underline{85.7} & \underline{84.9} & 94.0 & \underline{42.7} \\
\modelicon{qwen}Qwen2.5-VL-7B~\cite{bai2025qwen25vl} & 8B & \underline{87.3} & \textbf{84.9} & 65.1 & 83.9 & - & 78.3 & 26.3 \\
\modelgroup{9}{Encoder-free models}
\modelicon{gemma}Gemma 4 12B Unified$^{\dagger}$~\cite{gemmateam2026gemma4} & 12B & 53.0 & 67.9 & 56.0 & \textbf{86.7} & \textbf{86.9} & \textbf{96.3} & \textbf{78.8} \\
\modelicon{sensenova}NEO-ov-2B~\cite{diao2026neoov} & 2B & 83.1 & \underline{77.3} & \underline{60.4} & 81.4 & 64.8$^{\dagger}$ & 85.8$^{\dagger}$ & 27.8$^{\dagger}$ \\
\modelicon{sensenova}NEO-ov-9B~\cite{diao2026neoov} & 9B & \textbf{86.2} & \textbf{78.5} & \textbf{67.4} & \underline{85.4} & \underline{83.2}$^{\dagger}$ & \underline{95.8}$^{\dagger}$ & \underline{50.0}$^{\dagger}$ \\
\rowcolor{ourscyan}\modelicon{sensenova}NEO-Omni-2B (ours) & 2B & 75.7 & 73.4 & 56.7 & 78.3 & 59.9 & 86.7 & 28.3 \\
\rowcolor{ourscyan}\modelicon{sensenova}NEO-Omni-9B (ours) & 9B & \underline{83.7} & 73.3 & 57.9 & 81.5 & 80.7 & 94.0 & 39.4 \\
\oursbottomrule
\end{tabular}
\end{table}

\endgroup

On vision-to-text tasks, both NEO-Omni variants outperform Gemma 4 12B Unified on ChartQA, TextVQA, and Video-MME but score lower on AI2D. Both also trail Gemma 4 12B Unified on MMLU-Redux, GSM8K, and GPQA-D. Compared with NEO-ov~\cite{diao2026neoov} at the same scale, both variants score lower on the 4 visual benchmarks. On GSM8K and GPQA-D, NEO-Omni-2B slightly outperforms NEO-ov-2B, whereas NEO-Omni-9B falls short of NEO-ov-9B.

\end{document}